\documentclass{article}
\usepackage{microtype}
\usepackage{graphicx}
\usepackage{booktabs}
\usepackage[hyperfootnotes=false,bookmarksdepth=2]{hyperref}
\let\CRcontentsline\addcontentsline
\usepackage[preprint]{icml2026}
\let\addcontentsline\CRcontentsline
\usepackage{amsmath}
\usepackage{amssymb}
\usepackage{mathtools}
\usepackage[capitalize,noabbrev]{cleveref}
\usepackage{amsthm}
\usepackage{enumitem}
\usepackage{xcolor}

\usepackage{needspace}   
\usepackage{bm}
\usepackage{multirow}
\usepackage{makecell}
\usepackage{tabularx}
\usepackage{array}
\usepackage{pifont}
\usepackage{tikz}
\usetikzlibrary{arrows.meta,positioning,fit,calc,backgrounds,shapes.geometric}
\theoremstyle{plain}
\newtheorem{proposition}{Proposition}
\newtheorem{corollary}{Corollary}
\theoremstyle{definition}
\newtheorem{definition}{Definition}
\theoremstyle{remark}
\newtheorem{remark}{Remark}

\newcommand{\TP}{T_{\mathrm{P}}}
\newcommand{\TM}{T_{\mathrm{M}}}
\newcommand{\TO}{T_{\mathrm{O}}}
\newcommand{\cut}[1]{\llbracket #1 \geq \tfrac12 \rrbracket}

\newcommand{\method}{\textsc{CR-CBM}}
\providecommand{\llbracket}{[\![}
\providecommand{\rrbracket}{]\!]}
\AtBeginDocument{\Urlmuskip=0mu\relax}
\usepackage{placeins}
\definecolor{crink}{HTML}{163957}
\definecolor{crteal}{HTML}{136651}
\definecolor{crrust}{HTML}{95501D}
\hypersetup{colorlinks=true,linkcolor=crink,citecolor=crteal,urlcolor=crink,bookmarksnumbered=true}
\newcommand{\anch}{\textsc{CelebA-Incomplete}}
\newcommand{\shap}{\textsc{Shapes3D}}
\newcommand{\hanss}{\textsc{CLEVR-Hans3}}
\newcommand{\hansl}{\textsc{CLEVR-Hans7}}
\newcommand{\task}[1]{\texttt{cls\_#1}}

\hypersetup{
  pdftitle={Learning the Logical Construction of Concepts: Autonomous, Completely Reducible and Intervenable Hierarchies},
  pdfauthor={Xiang Zhang, Chunning Hou},
  pdfsubject={arXiv Preprint}
}
\makeatletter
\renewcommand{\ICML@preprint}{%
  Author email: Xiang Zhang \textless{}xzhang.algo@gmail.com\textgreater{}. Preprint. Work in progress.%
}
\makeatother

\icmltitlerunning{Learning the Logical Construction of Concepts}

\begin{document}

\twocolumn[
  \icmltitle{Learning the Logical Construction of Concepts:\texorpdfstring{\\}{ }Autonomous, Completely Reducible and Intervenable Hierarchies}
  \begin{icmlauthorlist}
    \icmlauthor{Xiang Zhang}{qhu,qhit}
    \icmlauthor{Chunning Hou}{qhit}
  \end{icmlauthorlist}
  \icmlaffiliation{qhu}{Qinghai University, Xining, China}
  \icmlaffiliation{qhit}{Qinghai Institute of Technology, Xining, China}
  \icmlcorrespondingauthor{Chunning Hou}{houchunning@qhit.edu.cn}
  \icmlkeywords{concept bottleneck models, interpretability, intervention, emergence, reduction, fuzzy logic}
  \vskip 0.3in
]
\printAffiliationsAndNotice{}

\begin{abstract}
Concept bottleneck models (CBMs) make intermediate concept values explicit,
but predicting which concepts hold does not explain how they are constructed
or organised. We introduce the Completely Reducible Concept Bottleneck Model
(CR-CBM), an architecture that learns which intermediate concepts to construct
and how to organise them under a single minimum description length (MDL)
objective. At every depth, it separates individuation from predication, so one
concept can define the individuals that another describes. Every concept and
task readout unfolds into an executable program over a frozen measurement base
$L_0$, with cut-faithful execution and strictly local, retraining-free
interventions. In a geometric benchmark, the reference rules define segments
from endpoints. Without level assignments, CR-CBM constructs segments from
measured points and uses them to define endpoints. When link supervision is
withheld, autonomous level insertion raises five-seed mean test $F_1$ for
endpoints from 58.29\% to 79.35\%. In an eight-level hierarchy, two tasks
share an unlabelled predicate and independent execution reproduces all
judgements across 29 learned definitions. Across five visual benchmarks under
frozen perception, CR-CBM scales to 50-class AwA2 (2.1 conditions per rule;
98.26\% full-intervention accuracy) and attains the lowest distractor
probability shift on CELEBA-INCOMPLETE (0.1184; 0.48\% median flip rate).
Without retraining, deleting one spurious condition on CLEVR-HANS3 raises
five-seed mean OOD accuracy from 67.04\% to 74.09\% (versus 71.79\% for
class-local colour masking), and four object-scoped edits on CLEVR-HANS7 raise
it from 67.94\% to 85.91\% (+17.97 points).
\end{abstract}

\section{Introduction}
\label{sec:intro}

A concept is both a product of learning and a building block for further learning. Once we recognise a tree, we can count trees, compare their sizes, describe their spatial relations, and form abstractions such as a forest. Each new concept enriches the vocabulary in which we can express and organise further knowledge.

\begin{figure*}[t]
\centering
\begin{tikzpicture}[x=1mm,y=1mm,>={Stealth[length=4pt]},
 hd/.style={font=\small\bfseries,text=crink,anchor=west,inner sep=0pt},
 block/.style={draw=crink!50,fill=crink!3,rounded corners=2pt,minimum height=9mm,inner sep=1pt,align=center,font=\small},
 shared/.style={block,draw=crteal!75,fill=crteal!6},
 flow/.style={->,crink,semithick},reuse/.style={->,crteal,semithick},
 tag/.style={font=\footnotesize,align=center,text=crink}]
\node[hd] at (0,43) {A\quad One property, two occurrences};
\node[hd] at (86,43) {B\quad One definition, two readers};
\draw[crink!20] (81,0) -- (81,45);
\node[block,text width=34mm] (cube) at (18,6) {Small cube $a$};
\node[block,text width=34mm] (sphere) at (59,6) {Small sphere $b$};
\node[shared,text width=34mm] (keep) at (18,22) {Keep $\mathrm{metal}(a)$};
\node[block,draw=crrust!75,fill=crrust!5,text=crrust,text width=34mm] (drop) at (59,22) {Delete $\mathrm{metal}(b)$};
\draw[flow] (cube)--(keep);
\draw[flow] (sphere)--(drop);
\draw[crink,semithick] (keep.north)--(18,30)--(59,30)--(drop.north);
\draw[flow] (38.5,30)--(38.5,33.5);
\node[tag] at (38.5,36){The rule tests both witnesses};
\node[shared,text width=37mm] (s) at (105,20) {Predicate $s$\\No tree mask labels};
\node[block,text width=37mm] (h) at (147,20) {House\\Supervised predicate};
\node[block,text width=37mm] (l) at (105,35) {Tree present};
\node[block,text width=37mm] (r) at (147,35) {Tree left of house};
\node[block,text width=79mm,minimum height=7.5mm] (m) at (126,5) {Lower definitions and measurements $L_0$};
\draw[reuse] (s.north)--(l.south);
\draw[reuse,rounded corners=1pt](114,24.5)--(114,27.5)--(139,27.5)--(139,30.5);
\draw[flow](154,24.5)--(154,30.5);
\draw[flow](105,8.75)--(s.south);
\draw[flow](147,8.75)--(h.south);
\end{tikzpicture}
\caption{\textbf{What can be changed and what is shared.} (A) Two clauses in a learned \hansl{} rule test material. Removing the sphere test leaves the cube test in place. (B) Selected dependencies in the geometric hierarchy. Both tasks use the same predicate $s$, named \texttt{triangle} in the export. The name does not specify its definition. Other conditions are omitted.}
\label{fig:overview}
\end{figure*}
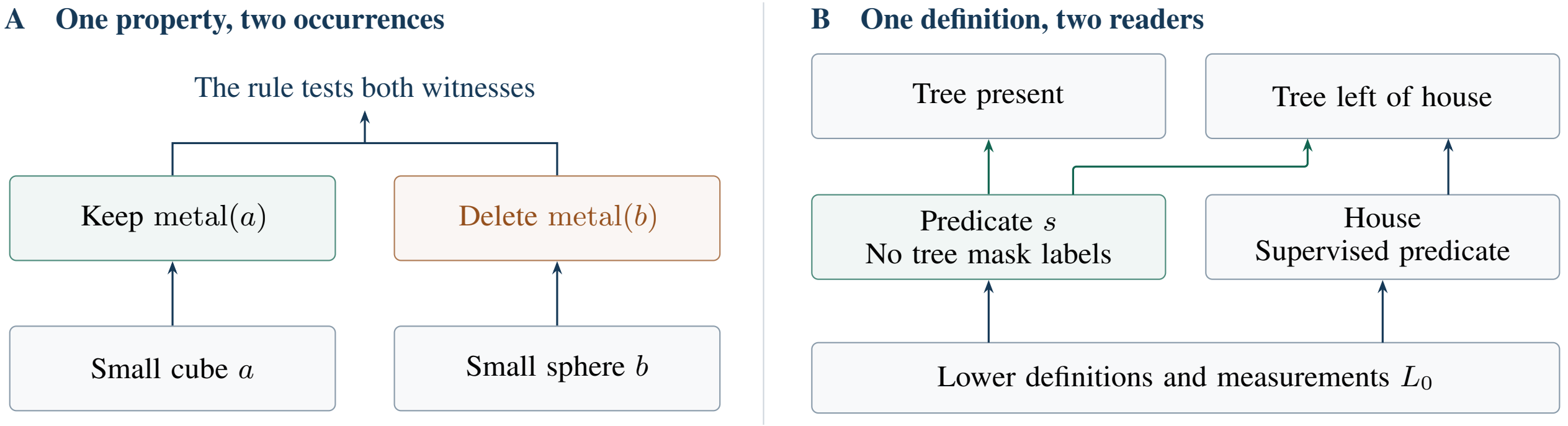

Much of the power of abstraction lies in the details it leaves implicit. Reasoning about a forest need not involve reconsidering every branch and leaf. For an interpretable system, however, the construction of an abstraction must remain accessible whenever its meaning or use is questioned. A learned concept should therefore serve as a primitive in higher-level reasoning while remaining completely reducible to its underlying observations. This principle draws on the tradition of logical construction \citep{russell1914sensedata,carnap1928aufbau} and on the distinction between individuating objects and predicating properties of them (\citealp{frege1884grundlagen,dummett1973frege}; \cref{app:philosophy}).

Concept bottleneck models (CBMs) let users inspect and correct intermediate concept predictions \citep{koh2020cbm,chauhan2023interactive}. Recent extensions enrich concept representations with embeddings and correlations \citep{zarlenga2022cem,vandenhirtz2024scbm}, learn rules \citep{barbiero2023dcr} and hierarchical rule graphs \citep{debot2025hcmr}, discover unannotated concepts \citep{sawada2022cbmauc,hill2026hicem}, and incorporate feedback on explanations \citep{stammer2021right}. The more freedom a model has to form and organise abstractions, the more important it becomes to understand how each is constructed.

{\interlinepenalty=10000\emph{Can a learning system autonomously determine which intermediate concepts to construct and how to organise them, while preserving a complete, executable account of every concept it learns?}\par}

\Needspace{3\baselineskip}
We introduce the \textbf{Completely Reducible Concept Bottleneck Model (\method{})}, a general architecture for learning the logical construction of concepts above a frozen measurement base $L_0$. At every level above $L_0$, a \emph{criterion of identity} forms candidate individuals and a \emph{criterion of application} tests their properties and relations. This separation lets a rule require metal on a cube while dropping the same test on a sphere (\cref{fig:overview}A). Since each rule refers only to lower levels, recursive substitution yields an executable expression over $L_0$ that includes the readout parameters. Separate operators for training and execution reconcile continuous optimisation with cut-faithful logical decisions.

We learn both the vocabulary and its organisation under a common minimum description length (MDL) principle. The learner can retain an unlabelled predicate when the savings across tasks exceed the cost of its definition and references (\cref{fig:overview}B). The same principle guides the learner in bypassing unnecessary dependencies or inserting intermediate levels on demand.

\paragraph{Contributions.}
\begin{itemize}[leftmargin=*,itemsep=3pt,topsep=3pt]
\item \textbf{Complete reducibility.}
We develop a uniform language separating individuation from predication, establish sufficient conditions for semantics-preserving substitution, and characterise the gradient obstruction that motivates separate training and execution operators. Independent execution reproduces all judgements across 29 learned definitions on the 128 validation scenes of an eight-level geometric hierarchy and matches the model's vectorised probabilistic readouts with zero maximum absolute error across 88,395 audited rows on \anch{}, \shap{} and \textsc{AwA2} (\cref{sec:glanguage,sec:read,sec:gsynth_summary,sec:gpublic}).

\item \textbf{Concept emergence.}
We show how tasks jointly induce and reuse explicit unlabelled predicates under MDL. With 512 training scenes and no tree-mask supervision, \method{} learns a predicate shared by tree detection and spatial reasoning. On the out-of-distribution (OOD) development split, the predicate attains $78.75\%$ exact-instance $F_1$ against hidden tree masks. The tree-left-of-house rule answers 308 of 319 applicable queries correctly ($96.55\%$, \cref{sec:glearn,sec:gsynth_summary}).

\item \textbf{Autonomous hierarchy construction.}
We apply our MDL-guided procedure to a flat pool of eight supervised concepts on 48 training scenes. \method{} constructs line segments directly from measurements and uses them to define endpoints, reversing their order in the reference hierarchy. In a separate experiment with link supervision withheld, it inserts an intermediate level and reduces the per-image level objective by $66.2\%$. On real facial attributes (\anch{}, seed 42), replacing the automatically selected three-level schedule with a fixed two-level hierarchy raises distractor flips from $0.43\%$ to $31.93\%$ (\cref{sec:ghier,sec:gsynth_summary,sec:gpublic_ablation}).

\item \textbf{Targeted intervention.}
We show that an intervention at one node of a frozen program can propagate only to its descendants. We distinguish removing a logical condition from masking its input. On \hanss{}, deleting a spurious grey condition improves OOD accuracy in all five runs (mean $67.04\%$ to $74.09\%$). Masking grey in the corresponding one-vs-rest CBM-Joint head lowers accuracy in every run (mean $68.71\%$ to $67.98\%$). On \hansl{}, four object-scoped edits raise mean OOD accuracy from $67.94\%$ to $85.91\%$ across five seeds (\cref{fig:overview}A). Neither intervention requires retraining (\cref{sec:glanguage,sec:gcomplement_leakage}; Appendix~\cref{tab:maskcontrols}).
\end{itemize}

\section{Related Work}
\label{sec:related}

\paragraph{Concept representations and semantic agreement.}
CBMs expose concept predictions for inspection and intervention \citep{koh2020cbm,chauhan2023interactive}. Label-free and post-hoc variants can operate without concept annotations on the target dataset \citep{oikarinen2023labelfree,yuksekgonul2023posthoc}. Extensions use concept embeddings \citep{zarlenga2022cem}, model concept correlations \citep{vandenhirtz2024scbm}, or add unsupervised features \citep{sawada2022cbmauc} or learned vectors for missing concepts \citep{shang2024rescbm}. Concept activations can carry information beyond their labels \citep{mahinpei2021pitfalls,havasi2022leakage}, and different concept assignments can explain the same predictions \citep{bortolotti2025shortcuts}. \method{} avoids continuous concept embeddings and residual vectors. Any unlabelled predicate it introduces is defined in the same reducible language over $L_0$. Following work on interpretability and faithfulness \citep{rudin2019stop,jacovi2020faithful}, we assess separately whether the exported program reproduces the frozen model's judgements and whether its predicates match the intended concepts.

\paragraph{Hierarchical reasoning and revision.}
Hierarchical CBMs organise supervised concepts \citep{sun2024supcbm}, align representations across levels \citep{xie2026hilcbm}, or discover finer concepts by splitting embeddings \citep{hill2026hicem}. DCR constructs rules from concept embeddings \citep{barbiero2023dcr}, while H-CMR learns a dependency graph and uses neural attention to select rules at inference \citep{debot2025hcmr}. \method{} instead learns its level structure and symbolic rules bottom-up from frozen measurements $L_0$. At inference, it executes the exported definitions and readouts without concept embeddings or a neural rule selector. For model revision, NeSy XIL incorporates feedback on explanations during training \citep{stammer2021right}. Editable CBMs use influence functions to approximate parameter updates when removing training examples, concepts or concept labels \citep{hu2025editable}. Without retraining or parameter approximation, \method{} edits individual predicate occurrences directly. In \cref{fig:overview}A, deleting the sphere's material test preserves the cube's test and all readout weights. Joint normalisation can change probabilities even for classes whose scores stay fixed.

\paragraph{Predicate invention and individuation.}
Predicate invention extends the vocabulary of a logic program \citep{muggleton1988invention,stahl1993invention}. Meta-interpretive learning uses higher-order substitutions \citep{muggleton2015mil}, HRI learns rules within a hierarchy of metarules \citep{glanois2022nshri}, and differentiable logic machines can recover explicit first-order rules \citep{zimmer2023dlm}. In vision, $\alpha$ILP induces programs over object-centric facts \citep{shindo2023alphailp}. NeSy-$\pi$ can invent relational predicates over groups formed by a dedicated module, such as lines identified from object positions \citep{sha2025nesypi}. \method{} selects a criterion of identity from a declared grammar and exports it alongside the criterion of application. The identity criterion can retain existing objects, treat a scene as one individual, or construct new individuals. In our geometric experiment with no prescribed target levels, the learner groups neighbouring points into segments and then uses the segments to define endpoints.

\paragraph{Compression and hierarchical structure.}
SUBDUE builds hierarchies by compressing recurring subgraphs \citep{cook1994subdue}. Mistle combines minimum description length (MDL) with predicate invention \citep{jain2021mistle}, and Knorf refactors logic programs using invented predicates \citep{dumancic2021knorf}. DreamCoder alternates program synthesis with library learning \citep{ellis2021dreamcoder}, while Stitch synthesises abstractions that compress a program corpus \citep{bowers2023stitch}. Instead of refactoring finished programs or alternating synthesis with library extraction, \method{} scores candidate predicates jointly with the rules that use them. Its two-part code covers definitions and references, then supervised labels given the program and potentially noisy measurements. Starting from a flat pool of targets, the learner builds dependencies bottom-up. The result can omit levels present in the human reference hierarchy. The learner keeps a proposed level only if a rule uses a new predicate from that level and the joint code for the target level is strictly shorter than the corresponding code without insertion.

\paragraph{Complete reducibility as an invariant.}
Predicate invention and library learning let a program reuse abstractions by name. In \method{}, the same definition that introduces a concept also specifies how to eliminate it by substitution. MDL guides which abstractions to retain. Each frozen definition refers strictly downwards in a finite graph and fixes its identity criteria, quantifier domain sources and variable bindings. Under fixed execution semantics, recursive substitution thus unfolds every concept to $L_0$. The exported readout parameters and decision rule extend this guarantee to the prediction. The vocabulary can grow while complete reducibility to $L_0$ remains invariant.

\section{Method}
\label{sec:gmethod}

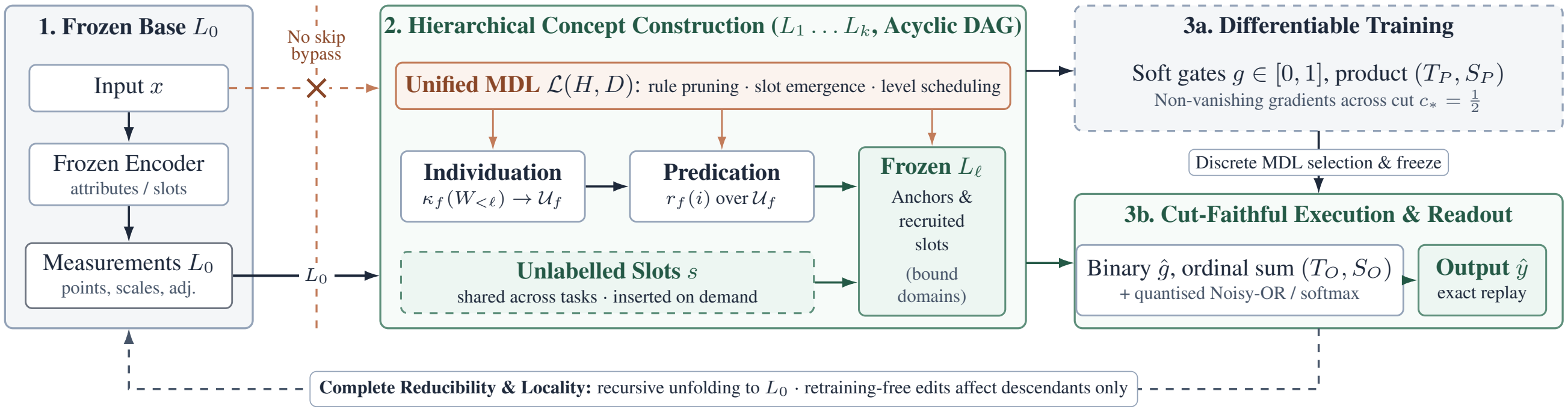
\begin{figure*}[t]
\centering
\definecolor{crInk}{HTML}{1E293B}
\definecolor{crMuted}{HTML}{475569}
\definecolor{crSlateFill}{HTML}{F4F6F8}
\definecolor{crSlateEdge}{HTML}{94A3B8}
\definecolor{crSageFill}{HTML}{EDF6F2}
\definecolor{crSageLight}{HTML}{F7FBF9}
\definecolor{crSageEdge}{HTML}{5E8F7B}
\definecolor{crSageText}{HTML}{245946}
\definecolor{crTerraFill}{HTML}{FBF3EE}
\definecolor{crTerraEdge}{HTML}{C27C5A}
\definecolor{crTerraText}{HTML}{8A4728}

\resizebox{\textwidth}{!}{%
\begin{tikzpicture}[
    font=\small,
    text=crInk,
    arr/.style={-{Latex[length=2.1mm, width=1.4mm]}, line width=0.8pt, draw=crInk},
    sagearr/.style={-{Latex[length=2.1mm, width=1.4mm]}, line width=0.8pt, draw=crSageText},
    dasharr/.style={-{Latex[length=2.1mm, width=1.4mm]}, line width=0.8pt, dashed, draw=crMuted},
    panel/.style={rounded corners=3pt, line width=0.75pt},
    box/.style={rounded corners=2.5pt, draw=crSlateEdge, fill=white, text=crInk, line width=0.65pt, align=center, inner sep=4pt},
    sagebox/.style={rounded corners=2.5pt, draw=crSageEdge, fill=crSageFill, text=crInk, line width=0.7pt, align=center, inner sep=4pt},
    terrabox/.style={rounded corners=2.5pt, draw=crTerraEdge, fill=crTerraFill, text=crInk, line width=0.7pt, align=center, inner sep=3.5pt}
]

\draw[panel, draw=crSlateEdge, fill=crSlateFill] (0.0,0.35) rectangle (3.30,4.65);
\node[font=\footnotesize\bfseries, text=crInk] at (1.65,4.36) {1.\ Frozen Base $L_0$};

\node[box, minimum width=2.65cm, minimum height=0.62cm] (inp) at (1.65,3.55) {Input $x$};
\node[box, minimum width=2.65cm, minimum height=0.82cm] (enc) at (1.65,2.40) {Frozen Encoder\\[-1pt]{\scriptsize\color{crMuted} attributes / slots}};
\node[box, draw=crInk!65, minimum width=2.75cm, minimum height=0.86cm] (l0) at (1.65,1.05) {Measurements $L_0$\\[-1pt]{\scriptsize\color{crMuted} points, scales, adj.}};

\draw[arr] (inp.south) -- (enc.north);
\draw[arr] (enc.south) -- (l0.north);

\draw[dashed, line width=0.75pt, draw=crTerraEdge] (4.15,0.35) -- (4.15,4.65);

\draw[dashed, line width=0.75pt, draw=crTerraEdge, -{Latex[length=1.9mm, width=1.3mm]}] (inp.east) -- (5.00,3.55);
\fill[white] (4.15,3.55) circle (0.17cm);
\draw[draw=crTerraText, line width=1.1pt] (4.03,3.43) -- (4.27,3.67) (4.03,3.67) -- (4.27,3.43);
\node[font=\scriptsize, text=crTerraText, align=center, fill=white, inner sep=1.5pt] at (4.15,4.10) {No skip\\[-1.5pt]bypass};

\draw[arr, line width=0.95pt] (l0.east) -- (5.00,1.05);
\node[font=\scriptsize\bfseries, text=crInk, fill=white, inner sep=2pt] at (4.15,1.05) {$L_0$};

\draw[panel, draw=crSageEdge, fill=crSageLight] (5.00,0.35) rectangle (13.60,4.65);
\node[font=\footnotesize\bfseries, text=crSageText] at (9.30,4.36) {2.\ Hierarchical Concept Construction ($L_1 \dots L_k$, Acyclic DAG)};

\node[terrabox, minimum width=8.05cm, minimum height=0.62cm] (mdl) at (9.30,3.58)
    {\footnotesize\textbf{\color{crTerraText}Unified MDL} $\mathcal{L}(H,D)$: {\scriptsize rule pruning $\cdot$ slot emergence $\cdot$ level scheduling}};

\node[box, minimum width=2.45cm, minimum height=0.94cm] (kappa) at (6.50,2.24)
    {\footnotesize\textbf{Individuation}\\[-1pt]{\scriptsize $\kappa_f(W_{<\ell}) \to \mathcal{U}_f$}};
\node[box, minimum width=2.45cm, minimum height=0.94cm] (rf) at (9.55,2.24)
    {\footnotesize\textbf{Predication}\\[-1pt]{\scriptsize $r_f(i)$ over $\mathcal{U}_f$}};

\node[sagebox, dashed, minimum width=5.50cm, minimum height=0.74cm] (slot) at (8.025,0.96)
    {\footnotesize\textbf{\color{crSageText}Unlabelled Slots $s$}\\[-1pt]{\scriptsize shared across tasks $\cdot$ inserted on demand}};

\node[sagebox, minimum width=1.95cm, minimum height=2.14cm] (lk) at (12.35,1.64)
    {\footnotesize\textbf{\color{crSageText}Frozen $L_\ell$}\\[1pt]{\scriptsize Anchors \&}\\[-1pt]{\scriptsize recruited}\\[-1pt]{\scriptsize slots}\\[1pt]{\scriptsize\color{crMuted}(bound}\\[-1.5pt]{\scriptsize\color{crMuted}domains)}};

\draw[arr] (kappa.east) -- (rf.west);
\draw[sagearr] (rf.east) -- (lk.west |- rf.east);
\draw[sagearr] (slot.east) -- (lk.west |- slot.east);
\draw[-{Latex[length=1.8mm, width=1.2mm]}, line width=0.65pt, draw=crTerraEdge] (kappa.north |- mdl.south) -- (kappa.north);
\draw[-{Latex[length=1.8mm, width=1.2mm]}, line width=0.65pt, draw=crTerraEdge] (rf.north |- mdl.south) -- (rf.north);
\draw[-{Latex[length=1.8mm, width=1.2mm]}, line width=0.65pt, draw=crTerraEdge] (lk.north |- mdl.south) -- (lk.north);

\draw[panel, dashed, draw=crSlateEdge, fill=crSlateFill] (14.25,2.98) rectangle (20.75,4.65);
\node[font=\footnotesize\bfseries, text=crInk] at (17.50,4.36) {3a.\ Differentiable Training};
\node[align=center, font=\footnotesize, text=crInk] at (17.50,3.56)
    {Soft gates $g \in [0,1]$, product $(T_P, S_P)$\\[-0.5pt]{\scriptsize\color{crMuted}Non-vanishing gradients across cut $c_* = \frac{1}{2}$}};

\draw[panel, draw=crSageEdge, fill=crSageLight] (14.25,0.35) rectangle (20.75,2.14);
\node[font=\footnotesize\bfseries, text=crSageText] at (17.50,1.87) {3b.\ Cut-Faithful Execution \& Readout};

\node[box, minimum width=3.95cm, minimum height=0.94cm] (exec) at (16.45,0.99)
    {\footnotesize Binary $\hat{g}$, ordinal sum $(T_O, S_O)$\\[-1pt]{\scriptsize\color{crMuted}+ quantised Noisy-OR / softmax}};
\node[sagebox, minimum width=1.70cm, minimum height=0.94cm] (pred) at (19.68,0.99)
    {\footnotesize\textbf{\color{crSageText}Output $\hat{y}$}\\[-1pt]{\scriptsize exact replay}};

\draw[sagearr] (exec.east) -- (pred.west);

\draw[arr] (13.60,3.78) -- (14.25,3.78);
\draw[sagearr] (13.60,1.22) -- (14.25,1.22);

\draw[arr, line width=0.85pt] (17.50,2.98) -- (17.50,2.14);
\node[rounded corners=2pt, draw=crSlateEdge, fill=white, text=crInk, font=\scriptsize, inner sep=2.5pt]
    at (17.50,2.56) {Discrete MDL selection \& freeze};

\draw[dasharr, line width=0.8pt] (17.50,0.35) -- (17.50,-0.46) -- (1.65,-0.46) -- (1.65,0.35);
\node[rounded corners=2.5pt, draw=crSlateEdge, fill=white, text=crInk, font=\scriptsize, inner sep=3.5pt]
    at (9.575,-0.46) {\textbf{Complete Reducibility \& Locality:} recursive unfolding to $L_0$ $\cdot$ retraining-free edits affect descendants only};

\end{tikzpicture}%
}
\caption{\textbf{Overview of CR-CBM.} (1) All higher-level definitions rest strictly on a frozen measurement base $L_0$, with no black-box skip path from input $x$. (2) Under a unified two-part MDL objective, each concept separates individuation ($\kappa_f$) from predication ($r_f$) in an acyclic hierarchy, autonomously pruning rules, scheduling levels, and recruiting shared unlabelled slots $s$. (3) Continuous optimisation uses soft gates with product operators $(T_P, S_P)$ to avoid gradient obstruction, whereas frozen export executes binary gates with cut-faithful ordinal sums $(T_O, S_O)$ and quantised readouts. Recursive unfolding guarantees complete reducibility to $L_0$ and strict interventional locality.}
\label{fig:architecture}
\end{figure*}

How can a learner extend its vocabulary while keeping each new concept fully defined? We describe the construction and execution of definitions, then show how tasks induce predicates and how the learner organises them into levels (\cref{fig:architecture}). We index levels from the frozen measurement base $L_0$.

\subsection{Logical Construction of Concepts}
\label{sec:glanguage}

A measurement $I$ specifies points or detected objects, typed attributes, available adjacency relations and a carrier for the whole scene. A frozen visual encoder can supply attributes or object slots \citep{locatello2020slot,greff2019iodine}. At level $\ell\geq 1$, let $W_{<\ell}$ comprise $I$ and the individuals, relations and degrees computed below $\ell$. An \emph{anchor} has direct supervision. A \emph{predicate slot} reserves space for a definition without its own labels. Both use the same language.

\paragraph{Individuation and predication.}
A concept $c=\{(\kappa_f,r_f)\}_{f=1}^{m}$ comprises one or more forms. In each form the \emph{criterion of identity} $\kappa_f$ constructs a finite domain of candidates. The \emph{criterion of application} $r_f$ assigns each candidate a membership degree. For a conjunctive form,
\begin{equation}\label{eq:individual-form}
 \mathcal U_f=\kappa_f(W_{<\ell}),\quad
 r_f(i)=\mathop{T}_{j}\bigl(\varphi_{fj}(i)^{g_{fj}}\bigr),
 \quad i\in\mathcal U_f .
\end{equation}
Here $T$ is a conjunction (t-norm; \cref{sec:read}) with neutral element $1$. Each condition $\varphi_{fj}$ takes values in $[0,1]$ and tests membership, compares relative quantities or quantifies over lower individuals. Gates $g_{fj}\in[0,1]$ become binary at export. We set $v^0=1$ even for $v=0$, so $g_{fj}=0$ omits condition $j$. An existential takes the maximum witness degree, or zero for an empty domain. An \emph{at least $k$} test over conditions conjoins the $k$ largest degrees, returning zero if fewer are available.

The learner searches a declared grammar for $\kappa_f$ and exports it with $r_f$. Each form either selects existing candidates (points, the carrier, lower individuals or ordered pairs) or constructs new regions. For a new region, it can chain touching members by transitive closure or start from a seed and collect touching members satisfying a binding. Unary forms identify individuals by their point sets within a scene. Logical forms combine by disjunction on each individual, with absent forms contributing zero (\cref{app:lang_full}). Fixed-domain probabilistic readouts are described in \cref{sec:glearn}.

\paragraph{When a concept supplies new individuals.}
A concept can construct regions that higher levels treat as individuals. In our geometric benchmark (\cref{fig:hierarchy}B; \cref{sec:gsynth_summary}), the learner chains neighbouring points into $\mathrm{segment}_E$ instances. The identity criterion for $\mathrm{end}_E$ then uses each segment as a seed and selects points by distance and direction. Its application clause is empty, so $r_f(i)=1$ for every candidate it constructs. Here individuation alone determines the extension.

\paragraph{Variable binding.}
Bound variables specify which individual each condition concerns. In \cref{fig:overview}B, the relational rule tests distinct maximal objects $a,b$ (regions not strictly inside a larger one; \cref{sec:ghier}) using the learned predicate $s$,
\[
 \exists\, a\ne b:\ s(a)\wedge\mathrm{house}(b)
                    \wedge\mathrm{left}(a,b).
\]
The same $a$ must satisfy $s$ and be to the left of $b$.

\paragraph{Frozen domains and complete reducibility.}
An open domain such as \texttt{all} or \texttt{maximal} could change if a new predicate supplied further regions. At freeze time we bind each such domain to an explicit, versioned list of lower sources (\cref{app:lang_full}). These bindings fix the sources, whose instances vary with the scene.

Every input to a frozen definition is measured or computed at a strictly lower level. If all lower definitions unfold to $L_0$, substituting them into the new definition gives an expression over $L_0$ as well. Induction on the finite graph thus yields an executable expression for every concept and, with the exported readout parameters and decision rule, every prediction. The reduction stops at the measurements supplied by the encoder.

\Needspace{4\baselineskip}
\begin{remark}[Interventional locality and edits]\label{rem:intervention}
Fix $I$ and override a node's output or delete a condition from its rule, keeping all other definitions and parameters fixed. By topological induction, only the edited node and its descendants can change. A shared normaliser can transmit a change to the probability of a class whose score is unchanged. Deleting one condition (\cref{fig:overview}A) sets its gate to zero, so either polarity contributes $1$. Zeroing an input instead feeds $0$ and can affect all its uses.
\end{remark}

\subsection{Faithful Semantics and Differentiable Learning}
\label{sec:read}

Differentiable fuzzy logics use continuous relaxations of Boolean operations \citep{badreddine2022ltn,vankrieken2022fuzzy}. Write $\chi(v)=\mathbf{1}[v\geq c_*]$, where $c_*=\tfrac12$ is the fixed point of $1-x$. We require that cutting a frozen logical conjunction agree with conjoining the cuts of its signed conditions. Four degrees of $0.8$ each pass the cut, yet their product is $0.4096$.

\Needspace{5\baselineskip}
\begin{proposition}[Faithful cuts]\label{prop:commute}
For $x,y\in[0,1]$, $\chi(\max(x,y))=\chi(x)\vee\chi(y)$. Also $\chi(1-x)=\neg\chi(x)$ except at $x=c_*$, where both signed literals pass. For a t-norm $T$,
\[
 \chi(T(x,y))=\chi(x)\wedge\chi(y)\;\forall x,y
 \;\Longleftrightarrow\; T(c_*,c_*)=c_*.
\]
Its dual $S(x,y)=1-T(1-x,1-y)$ commutes with Boolean OR at this cut iff $T(u,v)>c_*$ whenever $u,v>c_*$.
\end{proposition}

\Needspace{4\baselineskip}
\begin{proposition}[Gradient obstruction]\label{prop:min}
If a continuous t-norm $T$ satisfies $T(c_*,c_*)=c_*$, then $T(x,y)=x$ whenever $x\leq c_*\leq y$. For $x<c_*<y$, the partial derivative with respect to $y$ is zero.
\end{proposition}

\noindent\emph{Proof sketch.}
Monotonicity and $T\leq\min$ give the conjunction criterion. Complementing both inputs gives the dual criterion. For \cref{prop:min}, $f(z)=T(z,c_*)$ maps $[0,c_*]$ continuously onto itself. Associativity gives $f(f(z))=f(z)$, so $f$ fixes that interval. Monotonicity then bounds $T(x,y)$ between $T(x,c_*)=x$ and $T(x,1)=x$. This applies the idempotent property of continuous t-norms \citep[Prop.~6.2]{klement2004tnorms} to learning. Full proofs appear in \cref{app:cutproofs}.

\paragraph{Decoupled learning and execution.}
For inputs strictly across the cut, the higher input receives no gradient through the conjunction. During optimisation we use $\TP(x,y)=xy$ and its dual $S_{\mathrm P}(x,y)=x+y-xy$. Their partial derivatives in $x$ are $y$ and $1-y$, respectively. By symmetry both operators have nonzero partials in both arguments on $(0,1)^2$. For execution and discrete scoring we use the ordinal sum of two products and its dual $S_{\mathrm O}$. For $\mathbf v=(v_1,\ldots,v_n)$,
\begin{equation}\label{eq:ordinal}
\TO(\mathbf v)=
\begin{cases}
\tfrac12+\tfrac12\prod_j(2v_j-1) & \min_j v_j\geq\tfrac12,\\
\tfrac12\prod_{j:\,v_j<1/2}(2v_j) & \text{otherwise}.
\end{cases}
\end{equation}
Both $\TO$ and $S_{\mathrm O}$ meet \cref{prop:commute}. For the four inputs above, $\TO=0.5648$.

\Needspace{4\baselineskip}
\begin{remark}[Two faithfulness checks]\label{rem:prob_readout}
For pure logic, we compare frozen cut judgements with the Boolean formula over signed literals. For probabilistic readouts, we compare predictions with independent execution of the full export, including weights and class coupling. Two activations of $0.4$ both fail the cut, yet with $u_0=0$ and $u_1=u_2=\ln 10$ the Noisy-OR in \cref{eq:hazard-link} gives $1-10^{-0.8}\approx0.842$.
\end{remark}

\paragraph{Semantics-preserving substitution.}
What must a replacement preserve? A reader may observe cut instances, continuous degrees, pairs keyed by their endpoints and kinds, or calibrated values and coupled scores. Agreement on a sample cannot establish substitutability. At a fixed interface, $A\sim_{\mathrm{can}}B$ means that the unfolded definitions have identical canonical forms. Write $A\sim_{\mathrm{int}}B$ for equality of kind and all interface observables on every admissible measurement and under matched interventions (\cref{def:equiv}, \cref{app:proofs_formal}).

\Needspace{5\baselineskip}
\begin{proposition}[Compositional congruence]\label{prop:congruence}
For well-typed frozen constructors with matched interfaces and fixed source domains, (a) ${\sim_{\mathrm{can}}}\subseteq{\sim_{\mathrm{int}}}$, (b) both relations are congruences for composition and (c) substituting an equivalent lower definition preserves downstream outputs and responses to matched interventions.
\end{proposition}
Matched interventions change $L_0$ identically or override corresponding interface arguments with the same admissible values. Equivalent definitions can have different internal nodes. An intervention on an unmatched internal node falls outside this guarantee (proof and boundary case in \cref{app:proofs_formal}).

\subsection{Concept Induction and Emergence under MDL}
\label{sec:glearn}

With measurements fixed, let $H$ be a candidate program and $D$ the observed labels of its anchors. We compare programs by their two-part minimum description length (MDL) score \citep{rissanen1978mdl,grunwald2007mdl},
\begin{equation}\label{eq:mdl-core}
 \mathcal L(H,D)=L(H)+L(D\mid H).
\end{equation}
The model code covers identity criteria, shared condition dictionaries, references and fitted coefficients. The data code encodes anchor labels given the program and measurements. A level pays once for a shared entry and separately for references to it. If a slot $s$ costs $b_s$ for its definition and new references and saves $\Delta_{\rm rest}$ elsewhere, then
\[
 \mathcal L_{\rm new}-\mathcal L_{\rm old}=b_s-\Delta_{\rm rest}.
\]
Several rules together can justify a predicate that none could afford alone. We recompute the joint cost because dictionary sharing and class competition couple the readers (\cref{app:mdl_full}).

\paragraph{From examples to discrete rules.}
We search for identity criteria that recover labelled individuals. Positive examples and their witnesses seed an application rule. A negative example still accepted by the rule is a \emph{near miss} and can reveal a missing condition. Soft optimisation refines comparisons and gates, moving the forward gates towards binary values via straight-through mixing (\cref{app:optim}). We score discrete revisions under the execution semantics. One search starts with all retained candidates on, the other with the current discrete reading. Both use greedy deletion, re-entry and exchange checks. The better solution enters joint revision across anchors and slots (\cref{sec:gstart,app:optim}).

\paragraph{Continuous evidence and probabilistic readouts.}
The learner compares threshold tests with direct readings of continuous degrees. For binary targets on measurement points or the whole carrier, a Noisy-OR readout uses nonnegative weights $u_0,u_f$. Write $z_i=\sum_f u_fr_f(i)$ and $U=\sum_f u_f$. The label probability $p_i$ and the activation $\bar\mu_i$ supplied to higher levels are
\begin{equation}\label{eq:hazard-link}
 p_i=1-e^{-(u_0+z_i)},\qquad
 \bar\mu_i=\frac{1-e^{-z_i}}{1-e^{-U}}\quad(U>0).
\end{equation}
The upper level receives a background-free signal with value one at full activation. For $U=0$ we set $\bar\mu_i=0$ and exclude the rejected predicate from open domains. For a declared group of mutually exclusive classes, we use $\mathrm{softmax}(h)$ with $h_c=\sum_f u_{cf}r_{cf}$. The fitted readout weights are quantised on Fisher grids and charged once (\cref{app:prob}).

\paragraph{How unlabelled predicates emerge.}
Suppose $\exists y\,B(x,y)$ still admits a near miss. Refining the body to $B(x,y)\wedge s(y)$ induces constraints on an unlabelled slot. At the cut, for cases decided by this existential alone, each positive case needs at least one old witness satisfying $s$. Every old witness of a negative case decided by that test must fail $s$. These bags of witnesses provide multiple-instance supervision \citep{dietterich1997multiple}. Unit propagation can identify individual examples for constructing $\kappa_s$ and $r_s$. Readers can pool matching proposals and share a definition when the joint code decreases.

A second route targets residual errors. We rank repairs of false acceptances and false rejections by coding gain. A slot adopting criterion $\kappa$ must lie strictly above its dependencies and below the reader. We retain a repair round only if the reader recruits the slot and the level objective decreases. During learning, gradients flow from readers to live slots. At freeze time we retain exactly the slots reachable from anchors through the selected definitions (\cref{sec:gslots}).

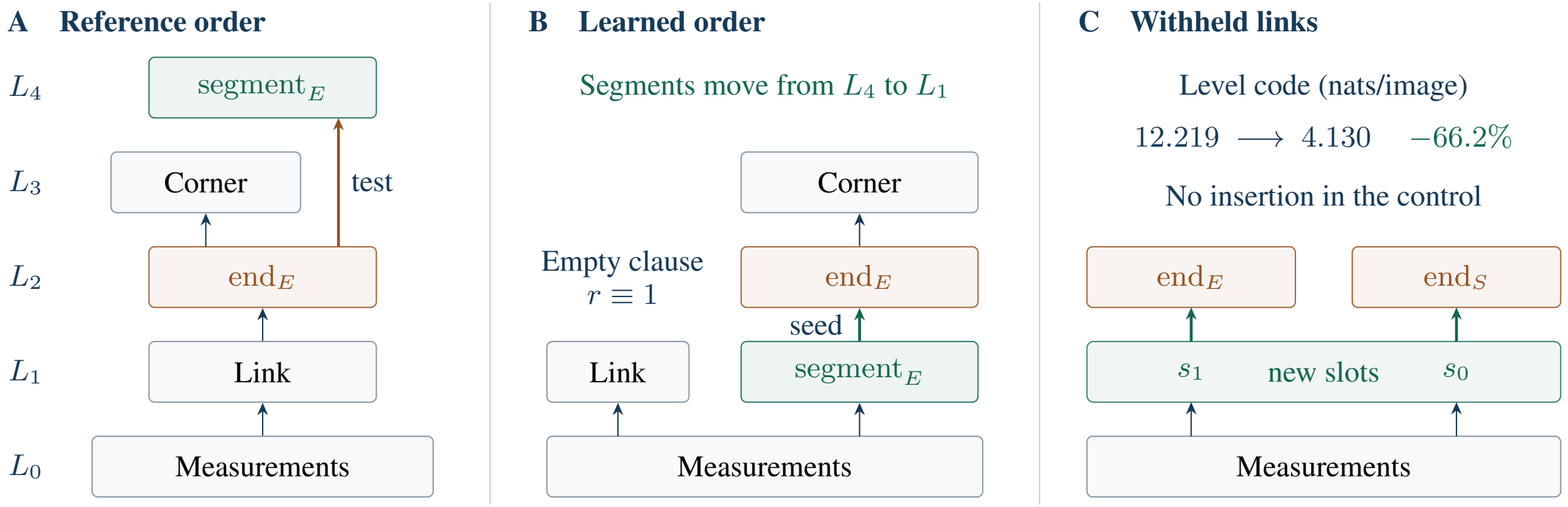
\begin{figure*}[t]
\centering
\begin{tikzpicture}[x=1mm,y=1mm,>={Stealth[length=3.7pt,width=3.2pt]},
 head/.style={font=\small\bfseries,text=crink,anchor=west,inner sep=0pt},
 base/.style={draw=crink!50,fill=crink!3,rounded corners=1.7pt,inner sep=0.9pt,
   minimum height=6.4mm,font=\small,align=center,text=black},
 seg/.style={base,fill=crteal!7,draw=crteal!85,text=crteal},
 ep/.style={base,fill=crrust!6,draw=crrust!85,text=crrust},
 edge/.style={->,crink,thin},
 role/.style={font=\footnotesize,text=crink,inner sep=0pt,align=center},
 focus/.style={->,crteal,line width=.85pt}]
\node[head] at (0,51) {A\quad Reference order};
\node[head] at (55,51) {B\quad Learned order};
\node[head] at (113,51) {C\quad Withheld links};
\draw[crink!23] (51,0)--(51,53) (109,0)--(109,53);
\foreach \lev/\y in {0/4,1/14,2/24,3/34,4/44}{
  \node[role] at (2,\y) {$L_{\lev}$};
}
\node[base,minimum width=36mm] (am) at (27,4) {Measurements};
\node[base,minimum width=24mm] (al) at (27,14) {Link};
\node[ep,minimum width=24mm] (ae) at (27,24) {$\mathrm{end}_E$};
\node[base,minimum width=20mm] (ac) at (21,34) {Corner};
\node[seg,minimum width=24mm] (as) at (27,44) {$\mathrm{segment}_E$};
\draw[edge] (am)--(al);
\draw[edge] (al)--(ae);
\draw[edge] (21,27.2)--(ac.south);
\draw[->,crrust,line width=.85pt] (35,27.2)--(35,40.8);
\node[role,anchor=west] at (36.3,34) {test};
\node[base,minimum width=46mm] (bm) at (80,4) {Measurements};
\node[base,minimum width=15mm] (bl) at (64.5,14) {Link};
\node[seg,minimum width=25mm] (bs) at (90,14) {$\mathrm{segment}_E$};
\node[ep,minimum width=25mm] (be) at (90,24) {$\mathrm{end}_E$};
\node[base,minimum width=25mm] (bc) at (90,34) {Corner};
\draw[edge] (64.5,7.2)--(bl.south);
\draw[edge] (90,7.2)--(bs.south);
\draw[focus] (bs)--(be);
\draw[edge] (be)--(bc);
\node[role] at (65,24) {Empty clause\\$r\equiv 1$};
\node[role,anchor=east] at (88.3,19) {seed};
\node[role,text=crteal] at (80,44) {Segments move from $L_4$ to $L_1$};
\node[base,minimum width=50mm] (cm) at (139,4) {Measurements};
\draw[rounded corners=2pt,fill=crteal!6,draw=crteal!78] (114,10.8) rectangle (164,17.2);
\node[role,text=crteal] at (125,14) {$s_1$};
\node[role,text=crteal] at (153,14) {$s_0$};
\node[role,text=crteal] at (139,14) {new slots};
\node[ep,minimum width=22mm] (ce) at (125,24) {$\mathrm{end}_E$};
\node[ep,minimum width=22mm] (cs) at (153,24) {$\mathrm{end}_S$};
\foreach \xx in {125,153}{
 \draw[edge] (\xx,7.2)--(\xx,10.8);
 \draw[focus] (\xx,17.2)--(\xx,20.8);
}
\node[role] at (139,44) {Level code (nats/image)};
\node[role] at (139,38.8) {$12.219\ \longrightarrow\ 4.130$ \quad\textcolor{crteal}{\textbf{$-66.2\%$}}};
\node[role] at (139,32.6) {No insertion in the control};
\end{tikzpicture}
\caption{\textbf{Reordering concepts and inserting a missing level.} Rows count from the measurement base $L_0$. Arrows show selected dependencies from source to reader.
\textbf{(A)} The reference segment rule tests for an endpoint.
\textbf{(B)} Given eight targets without level assignments (EXP~1), \method{} forms segments at $L_1$. Each $\mathrm{segment}_E$ seeds the identity criterion of $\mathrm{end}_E$ at $L_2$, with no further application test.
\textbf{(C)} A separate fit with only endpoint supervision (EXP~2-POS) recruits two predicates in a new layer. Predicate $s_1$ matched the withheld $\mathrm{link}_E$ on all audited counterfactual worlds. The joint code per training image fell by $66.2\%$. The link-only control (EXP~2-NEG) inserted no level (Appendix~\cref{tab:gauto}).}
\label{fig:hierarchy}
\end{figure*}

\subsection{Autonomous Hierarchy Construction}
\label{sec:ghier}

Given a flat pool of anchors, the learner must decide which targets to learn next and when to create an intermediate level. Both decisions use \cref{eq:mdl-core}. The first compares individual probes on the frozen vocabulary. The second compares complete fits of the target level.

\paragraph{When is a target ready?}
Probe a pending anchor $c$ above levels $0,\ldots,\ell-1$ on the training split. Let $L_{\rm data}$ be its data code, $L_{\rm perf}$ the zero-error reference, $L_{\rm model}$ the cost of its definition and recruited probe slots, and $L_{\rm null}$ the code of a trivial predictor. Suppressing the argument $c$ on the right, define the residual and net gain in nats,
\begin{equation}\label{eq:anchor-gain}
\begin{aligned}
 R(c)&=[L_{\rm data}-L_{\rm perf}]_+,\\
 G(c)&=L_{\rm null}-(L_{\rm data}+L_{\rm model}),
\end{aligned}
\end{equation}
where $[x]_+=\max(0,x)$. Let $\Delta_{\rm ref}$ be the nonnegative marginal cost of one more distinct entry in the anchor's own condition dictionary. For a flat table with $C_{\mathrm{own}}$ possible and $D_{\mathrm{own}}$ active entries, the cost and unexplained fraction are
\begin{equation}\label{eq:anchor-ref}
 \Delta_{\rm ref}(c)=\left[\ln\frac{C_{\mathrm{own}}-D_{\mathrm{own}}}{D_{\mathrm{own}}+1}\right]_+,\;
 u(c)=\frac{R(c)}{L_{\rm null}-L_{\rm perf}}.
\end{equation}
Here $C_{\mathrm{own}}>D_{\mathrm{own}}$ and $L_{\rm null}>L_{\rm perf}$. A full table has zero reference cost. \Cref{app:auto_full} covers the other cases.

An anchor is \emph{ready at the current level} when
\[
 G(c)>0 \quad\text{and}\quad R(c)\leq\Delta_{\rm ref}(c).
\]
Its probe beats the null code and the residual is at most the cost of one additional dictionary entry. This local test, called MDL-completeness in \cref{app:auto_full}, requires no fitted residual threshold.

\paragraph{Bottom-up scheduling.}
Declared class groups form indivisible units. A unit is ready when all members are ready. Its gain is their summed gain. We schedule each round as follows.
\begin{enumerate}[leftmargin=*,itemsep=1pt,topsep=2pt]
\item If any units are ready, select all ready units.
\item Otherwise, among units with positive gain, select all ties for the lowest unexplained score. Use $u(c)$ for singletons and $\sum_{c\in B}R(c)/\sum_{c\in B}L_{\rm null}(c)$ for a group $B$ with positive summed null cost.
\item If no unit has positive gain, select all remaining units.
\end{enumerate}
Selected targets are trained and frozen jointly (\cref{sec:glearn}). Depth is the longest dependency path from $L_0$ and can differ from the scheduling round. In \cref{fig:hierarchy}B, segments move from reference level $L_4$ to learned level $L_1$ and supply individuals for endpoints at $L_2$.

\paragraph{When is a new level needed?}
After initial witness invention, we can try an insertion if some $R(c)>\Delta_{\rm ref}(c)$ and no free unary slot exists at $\ell-1$. During residual repair, a proposed slot requires a free position satisfying $\mathrm{dep}(\kappa)<\ell(s)<\ell$, where $\mathrm{dep}(\kappa)$ is the highest level read by its identity criterion. If $\mathrm{dep}(\kappa)<\ell$ but no such position is free, we can again try insertion.

In both cases we insert a tentative slot layer at $\ell$ and move the pending readers to $\ell+1$. We keep the layer exactly when a reader recruits at least one new slot and $\mathcal L_{\rm with}<\mathcal L_{\rm without}$ for the full target level. Otherwise we restore the original program (\cref{fig:hierarchy}C).

\Needspace{5\baselineskip}
\begin{proposition}[Finite stratification and reducibility]\label{prop:stratification}
Given $m$ scheduling units, terminating per-level fits and bounded insertion rounds, stratification ends in at most $m$ scheduling rounds. The exported graph is acyclic and every frozen concept remains completely reducible to $L_0$.
\end{proposition}
\begin{proof}
Each round removes at least one pending unit. Each rule reads only strictly lower levels. Insertions shift pending readers while preserving frozen definitions and their bound sources. The new slots unfold to $L_0$ by induction on level. Substituting them into the pending readers extends the same guarantee to the new definitions (\cref{sec:glanguage}).
\end{proof}

\paragraph{Scaling to deeper hierarchies.}
We can restrict existential witnesses to maximal proper regions, excluding fragments strictly contained in larger regions. Independently, a stratified dictionary uses a unary prefix for layer distance and names entries within each stratum. Distant definitions remain accessible without enlarging the local naming table (\cref{app:hier_full}).

\section{Experiments}
\label{sec:gexp}

Can a model change the order in which it defines concepts and still expose how each one is computed? We trace the dependencies it learns in geometric scenes, then use the same rule language to locate and edit shortcuts in visual classifiers. Throughout, we evaluate agreement with the frozen computation separately from agreement with the intended concepts and task labels.

\subsection{Autonomous Hierarchies and Shared Concepts}
\label{sec:gsynth_summary}

\paragraph{Reversing a dependency.}
In the reference hierarchy, the segment rule tests for an endpoint. We removed the level assignments of eight supervised concepts and supplied ten colour maps at $L_0$ (EXP~1; \cref{fig:hierarchy}A--B). In this and the two insertion controls we used 48 training and 64 validation scenes of $64\times64$ pixels, with seed 42 (Appendix~\cref{tab:gauto}).

The eight targets occupied three levels above $L_0$, with no additional slot layer. By chaining adjacent points of the same colour, the learner constructed both segment concepts at $L_1$, three levels below their reference position at $L_4$. The rule for $\mathrm{end}_E$ at $L_2$ then used each $\mathrm{segment}_E$ instance as a seed and selected points by distance and direction. Its application clause was empty. The entire dependence on the segment lay in the learned criterion of identity (\cref{sec:glanguage}). Both links, both segments and all three endpoint concepts matched the reference instances in every validation scene ($F_1=1$). At $L_3$, the corner rule drew candidates from the three available endpoint types. With the northward endpoint absent from the pool, precision reached $0.9925$ but recall was $0.7482$ ($F_1=0.8532$). The run recorded no disagreements between the model and the exported computation.

\paragraph{Inserting a missing level.}
With only the two link targets (EXP~2-NEG), the learner inserted no level and recovered both instance sets in all 64 scenes. With only the two endpoint targets (EXP~2-POS), it introduced two unlabelled predicates at $L_1$ (\cref{fig:hierarchy}C). The joint target-level code fell from $12.219$ to $4.130$ nats per training image ($66.2\%$). One predicate, $s_1$, matched the withheld $\mathrm{link}_E$ on every probed counterfactual world. In this fit $\mathrm{end}_E$ starts from points and reads this predicate in a witness test. Thus the two fits for the same endpoint differ in both what they construct and where they use an intermediate concept. The $E$ and $S$ endpoint rules matched all instances in $64/64$ and $62/64$ validation scenes, respectively ($F_1=1$ and $0.9975$). Both insertion controls recorded zero execution disagreements.

We also compared four strategies across three omitted depths and five seeds (60 runs; 2,048 training and 512 validation scenes, with a single locked evaluation pass on the 2,000-scene test split; Appendix~\cref{tab:e22_multidepth}). Negative controls retained no new level ($0/15$). When link supervision was withheld, three of five runs retained a layer and raised mean test $F_1$ from $58.29\%$ to $79.35\%$; when endpoints or segments were withheld, direct definitions already reached $99.52\%$ and $96.31\%$, and none of 13 insertion attempts across those ten runs satisfied both acceptance criteria in \cref{sec:ghier}. All 60 runs recorded zero execution disagreements.

\paragraph{Sharing a predicate across tasks.}
A separate experiment prescribed eight levels ($L_0$--$L_7$) and supplied 25 supervised anchors (seed 42). We trained on 512 quota-sampled scenes and used 128 scenes for selection. We used the first 300 training scenes for identity search, with disjoint 64-scene windows for proposing and selecting initial rules. Four unlabelled predicates entered the program. Three link predicates at $L_1$ support endpoint rules at $L_2$. The fourth, $s$ at $L_5$, serves both tree detection and the relation \emph{tree left of house} at $L_7$ (\cref{fig:overview}B). Neither task supplied tree masks. Independent execution of the 29 exported definitions reproduced all judgements on the 128 selection scenes (Appendix~\cref{tab:gsub}).

The export names $s$ \texttt{triangle} (an arbitrary slot label; \cref{sec:gslots}). We examined its definition and compared its instances with hidden tree masks. It chains maximal regions and applies three comparisons involving brown, green and oriented segments. On 2,000 OOD development scenes with 64 near-miss types absent from training, $s$ attained $78.75\%$ exact-instance $F_1$ and $68.60\%$ pixel IoU. The relational rule answered 308 of 319 applicable queries correctly ($96.55\%$). One correct witness can suffice even when the full set of tree masks is imperfect. Accuracy averaged over the four top-level tasks was $96.81\%$ on this split and $98.67\%$ on the remaining 1,872 validation scenes (Appendix~\cref{tab:gl8gen}). Both splits informed development. For the eight-level chain, the separate 2,000-scene test split remained sealed.

\subsection{Editing a Condition and Masking an Input}
\label{sec:gcomplement_leakage}

Within each visual benchmark, the compared heads use a common frozen perception front end at standard evaluation. We compare task heads on predicted attributes, CBMs \citep{koh2020cbm}, CEM \citep{zarlenga2022cem}, DCR \citep{barbiero2023dcr}, SCBM \citep{vandenhirtz2024scbm} and rule-based adaptations where applicable. CBM-Ind fits its task head on true attributes. Our edits use knowledge of the benchmark confounds.

\paragraph{One property, opposite changes.}
In \hanss{}, class 0 requires a large cube and a large cylinder \citep{stammer2021right}. The cube is grey during training. Across seeds 42--46, \method{} learned the same three rule structures with 15 conditions. The class-0 rule tested the cube's shape, size and colour but omitted the cylinder.

We changed only how class 0 uses grey and kept all weights fixed (\cref{tab:pub_hans3}). Deleting the grey condition from the rule improved OOD accuracy in all five runs, by $6.98$--$7.11$ percentage points (mean $67.04\%\to74.09\%$). Zeroing the grey input to the class-0 head of a one-vs-rest (OvR) CBM-Joint reduced accuracy in all five runs, by $0.44$--$1.02$ points (mean $68.71\%\to67.98\%$). A deleted conjunct contributes the neutral value. A masked channel supplies a value to a learned function. Each change is measured against that model's own unedited predictions.

\begin{table*}[t]
\centering
\caption{\textbf{Changing the use of colour on \hanss{}.} OOD accuracy (\%), mean $\pm$ sample SD over seeds 42--46 with the same frozen Slot Attention measurements. Global channel removal entails retraining. RRR penalises input gradients. Local operations affect class 0. OvR uses separate one-vs-rest heads. Dashes indicate unmeasured combinations.}
\label{tab:pub_hans3}
\footnotesize
\setlength{\tabcolsep}{2.7pt}
\begin{tabular*}{\textwidth}{@{\extracolsep{\fill}}lccclc@{}}
\toprule
& No feedback & \multicolumn{2}{c}{Global feedback} & \multicolumn{2}{c}{Local feedback}\\
\cmidrule(lr){3-4}\cmidrule(l){5-6}
Model & Standard & Grey & All colours & Operation & OOD \\
\midrule
Blackbox / CBM-Joint & $67.64\pm1.14$ & $67.91\pm1.55$ & $69.55\pm0.72$ & --- & ---\\
CBM-Ind$^\ast$ & $68.33\pm2.03$ & $73.38\pm1.61$ & $67.72\pm1.86$ & --- & ---\\
CEM & $65.64\pm1.03$ & $65.96\pm1.53$ & $69.29\pm1.32$ & --- & ---\\
DCR & $67.06\pm1.58$ & $67.56\pm1.66$ & $67.72\pm0.78$ & --- & ---\\
\midrule
H-CMR adaptation & $68.60\pm0.87$ & --- & --- & --- & ---\\
$\alpha$ILP adaptation & $74.39\pm0.05$ & --- & --- & --- & ---\\
NeSy-XIL (RRR) & --- & $67.23\pm1.77$ & $69.01\pm1.10$ & Penalise colours, retrain & $72.97\pm2.72$\\
\midrule
OvR CBM-Joint & $68.71\pm1.59$ & $69.47\pm1.10$ & $69.47\pm0.42$ & Mask grey, no refit & $67.98\pm1.64$\\
 & & & & Mask all colours, no refit & $71.79\pm2.83$\\
 & & & & Refit without grey & $68.88\pm1.78$\\
 & & & & Refit without colours & $77.59\pm1.24$\\
\method{} & $67.04\pm0.05$ & --- & --- & Delete grey, no refit & $74.09\pm0.00$\\
\bottomrule
\end{tabular*}
\par\smallskip
\parbox{\linewidth}{\footnotesize $^\ast$CBM-Ind trains its head on true attributes. H-CMR, $\alpha$ILP (661 clause templates) and NeSy-XIL are frozen-input adaptations. The adaptations and OvR controls break ties by first index. The standard suite and \method{} use seeded tie-breaking. See Appendix~\cref{tab:maskcontrols} for additional local controls and \cref{tab:edits} for single-seed rule replacements.}
\end{table*}

\paragraph{Scope and refitting.}
If only grey is removed, its probability remains recoverable as $1-\sum_{c\ne\mathrm{grey}}p_c$. Removing every colour globally also discards evidence about the blue and yellow spheres in class 2. In CBM-Ind, retraining without grey yielded $73.38\%$ OOD accuracy, compared with $67.72\%$ without any colours. For OvR CBM-Joint, masking all colours in class 0 alone gave $71.79\%$ with fixed weights and $77.59\%$ after refitting that head. Masking grey in class 0 also reduced the mean for OvR CEM ($67.40\%\to65.69\%$) and OvR DCR ($68.39\%\to67.67\%$). With 661 declared clause templates and no edit feedback, the $\alpha$ILP adaptation reached $74.39\%$. Class-local colour penalties in NeSy-XIL reached $72.97\%$ with retraining (\cref{app:matchedcontrols}).

\begin{table}[t]
\centering
\caption{\textbf{Two changes on \hanss{}, seed 46.} Accuracy (\%) on matched splits. Relearning class 0 without colours includes refitting the group weights. The class-1 edit deletes the sphere material condition with no further fit. $F_1$ is macro-averaged.}
\label{tab:edits}
\footnotesize
\setlength{\tabcolsep}{2pt}
\begin{tabular*}{\columnwidth}{@{\extracolsep{\fill}}llrrr@{}}
\toprule
Class 0 & Class 1 & ID & OOD & OOD $F_1$\\
\midrule
Original & Original & 92.89 & 67.07 & 64.22\\
Original & Edited & 91.91 & 69.78 & 66.09\\
Relearned & Original & 88.36 & 80.40 & 80.39\\
Relearned & Edited & 86.84 & 84.31 & 84.52\\
\bottomrule
\end{tabular*}
\end{table}

\paragraph{Relearning a class rule.}
On seed 46, relearning the class-0 rule without colours and refitting the competitive weights gave $80.40\%$ OOD accuracy. The other two rule structures stayed fixed. Deleting the class-1 sphere's material test next raised OOD accuracy to $84.31\%$ (macro-$F_1$ $84.52\%$), at a cost of $6.04$ ID points before rounding relative to the original model (\cref{tab:edits}).

The revised class-0 rule could still accept two large cubes without a cylinder. Replacing a negated sphere test with a cylinder test eliminated 286 false rule activations on these OOD cases under ground-truth attributes. Sixty decisions still went to class 0 through zero-score ties. On predicted attributes, the edit reduced false activations on these cases from 251 to 132 while binary class-0 $F_1$ across the OOD split fell from $0.649$ to $0.624$ (\cref{app:hansdetails}).

\begin{table*}[t]
\centering
\footnotesize
\renewcommand{\arraystretch}{1.07}
\setlength{\tabcolsep}{2pt}
\caption{\textbf{\anch{}, original five runs.} Means and population SD over seeds 42--46. Accuracies and flip rates are percentages. Flip is the percentage of decisions changed by jointly inverting 33 distractors on ground-truth inputs. ProbShift reports the mean maximum change in class probability. Int@100 substitutes all ground-truth attributes. The post-export replay uses a dedicated seed-45 run (\cref{app:pairedguard}). OIS is the Oracle Impurity Score (\cref{app:repro}).}
\label{tab:pub_celeba}
\begin{tabular*}{\textwidth}{@{\extracolsep{\fill}}lcccccc@{}}
\toprule
Method & Flip Mean\,$\downarrow$ & Flip Med.\,$\downarrow$ & ProbShift\,$\downarrow$ & OIS\,$\downarrow$ & Int@100\,$\uparrow$ & ID Acc\,$\uparrow$ \\
\midrule
\textbf{\method{}} & 7.46$\pm$9.48 & \textbf{0.48} & \textbf{0.1184$\pm$0.1047} & 0.2429$\pm$0.0114 & 99.37$\pm$0.23 & 76.44$\pm$0.22 \\
CEM & \textbf{7.22$\pm$4.17} & 6.05 & 0.1811$\pm$0.0071 & 0.6051$\pm$0.0161 & \textbf{99.58$\pm$0.14} & 78.17$\pm$0.16 \\
CBM-Ind & 80.06$\pm$6.94 & 84.35 & 0.6735$\pm$0.0359 & 0.2429$\pm$0.0114 & 97.96$\pm$0.34 & 73.54$\pm$0.16 \\
Blackbox & 75.14$\pm$8.83 & 75.20 & 0.6452$\pm$0.0649 & 0.2429$\pm$0.0114 & 90.60$\pm$1.31 & 77.66$\pm$0.44 \\
CBM-Joint/Seq & 85.58$\pm$1.69 & 85.78 & 0.7006$\pm$0.0225 & 0.2429$\pm$0.0114 & 90.36$\pm$1.03 & 77.76$\pm$0.28 \\
DCR & 76.62$\pm$16.26 & 80.30 & 0.6291$\pm$0.0731 & 0.5976$\pm$0.0184 & 92.30$\pm$2.44 & \textbf{78.43$\pm$0.22} \\
SCBM & 84.96$\pm$2.15 & 86.10 & 0.6974$\pm$0.0598 & 0.3785$\pm$0.0165 & 91.96$\pm$1.63 & 77.91$\pm$0.33 \\
\bottomrule
\end{tabular*}
\end{table*}

\paragraph{Two uses of metal.}
On \hansl{}, all five seeds (42--46) learned seven rules (46--48 conditions) with the same four spurious clauses. The standard intervention removes the grey requirement in class 0 and the cube requirement in class 2. With weights fixed, mean OOD accuracy rose from $67.94\%$ to $78.13\%$ across five seeds ($+8.82$ to $+11.33$ points; mean $+10.18$). These edits leave the class-1 rule untouched.

Across all five seeds we then examined the two material tests in class 1 (\cref{fig:overview}A). Both the small cube and the small sphere had to be metal in every learned rule, although the task requires metal only on the cube. We deleted the sphere's material test and the size restriction on the cyan object in class 2. All four changes together raised mean OOD accuracy to $85.91\%$ ($+17.97$ points; range $85.33\%$--$87.73\%$) without refitting. Class 1 improved from $59.2\%$ to $88.0\%$ on average, while unedited class 5 lost $8.6$ points through competition. This is the joint effect of the four edits (\cref{app:hansdetails}).

Unaided dense baselines averaged $89.79$--$91.48\%$ across five seeds. Masking metal on predicted sphere slots in the class-1 OvR CBM-Joint head changed its mean from $89.99\%$ to $90.21\%$. This control targets one property in one class (Appendix~\cref{tab:maskcontrols}).

\subsection{Distractor Sensitivity, Scaling and Readout Fidelity}
\label{sec:gpublic}

On the attribute benchmarks, ID accuracy uses predicted measurements and Int@100 substitutes all reference attributes. For \method{} and the heads that operate directly on the same frozen attribute vector, the impurity probes describe that vector. We evaluate the learned definitions separately (\cref{app:repro}).

\begin{table*}[t]
\centering
\footnotesize
\renewcommand{\arraystretch}{1.07}
\setlength{\tabcolsep}{2pt}
\caption{\textbf{\shap{} under background shift.} Means and population SD over seeds 42--46. Predictive metrics are percentages. All methods have zero flips under the specified background perturbation and perfect accuracy after full attribute substitution. AUIC is the area under the intervention curve.}
\label{tab:pub_shapes3d}
\begin{tabular*}{\textwidth}{@{\extracolsep{\fill}}lcccccc@{}}
\toprule
Method & OOD Acc\,$\uparrow$ & OOD $F_1$\,$\uparrow$ & Int@100\,$\uparrow$ & AUIC\,$\uparrow$ & OIS\,$\downarrow$ & ID Acc\,$\uparrow$ \\
\midrule
\textbf{\method{}} & 98.85$\pm$0.05 & 98.46$\pm$0.11 & 100.00$\pm$0.00 & 99.69$\pm$0.03 & 0.1183$\pm$0.0003 & 99.45$\pm$0.00 \\
CBM-Ind & 98.69$\pm$0.14 & 98.44$\pm$0.14 & 100.00$\pm$0.00 & 99.80$\pm$0.02 & 0.1183$\pm$0.0003 & 99.60$\pm$0.03 \\
Blackbox & 99.27$\pm$0.10 & 99.09$\pm$0.14 & 100.00$\pm$0.00 & 99.91$\pm$0.03 & 0.1183$\pm$0.0003 & 99.83$\pm$0.05 \\
CBM-Joint/Seq & 99.19$\pm$0.15 & 98.99$\pm$0.20 & 100.00$\pm$0.00 & \textbf{99.93$\pm$0.01} & 0.1183$\pm$0.0003 & 99.83$\pm$0.05 \\
CEM & 99.23$\pm$0.25 & 98.98$\pm$0.34 & 100.00$\pm$0.00 & 99.91$\pm$0.01 & 0.8558$\pm$0.0039 & 99.82$\pm$0.02 \\
DCR & 99.28$\pm$0.09 & 99.12$\pm$0.10 & 100.00$\pm$0.00 & 99.91$\pm$0.02 & 0.8481$\pm$0.0050 & 99.83$\pm$0.05 \\
SCBM & \textbf{99.32$\pm$0.13} & \textbf{99.15$\pm$0.17} & 100.00$\pm$0.00 & 98.98$\pm$0.47 & 0.2484$\pm$0.0546 & 99.83$\pm$0.02 \\
\bottomrule
\end{tabular*}
\end{table*}

\begin{table*}[t]
\centering
\footnotesize
\renewcommand{\arraystretch}{1.07}
\setlength{\tabcolsep}{2pt}
\caption{\textbf{\textsc{AwA2}, 50 species and 85 attributes.} Five-seed means (42--46; population SD for accuracy, Int@100 and AUIC). Across all five seeds, \method{} schedules four learned levels with 53 rules and 111--112 conditions (2.1 conditions per rule on average) and zero recorded mismatches. Predictive metrics are percentages. Full intervention supplies class-level attributes. OIS is probed on the same frozen $L_0$ attribute vector for \method{} and the non-embedding heads (\cref{app:repro}).}
\label{tab:pub_awa2}
\begin{tabular*}{\textwidth}{@{\extracolsep{\fill}}lcccccc@{}}
\toprule
Method & Reducible (Complexity) & ID Acc\,$\uparrow$ & ID $F_1$\,$\uparrow$ & Int@100\,$\uparrow$ & AUIC\,$\uparrow$ & OIS\,$\downarrow$ \\
\midrule
CEM  & No (neural) & 87.65$\pm$0.11 & 87.62 & 92.56$\pm$0.23 & 89.88$\pm$0.11 & 0.7518 \\
DCR  & No (neural) & 86.48$\pm$0.17 & 86.55 & 96.36$\pm$1.07 & 91.35$\pm$0.73 & 0.7603 \\
SCBM  & No (neural) & 87.40$\pm$0.23 & 87.15 & 99.64$\pm$0.71 & \textbf{95.95$\pm$0.50} & 0.4916 \\
CBM-Ind  & No (neural) & \textbf{87.76$\pm$0.06} & \textbf{87.72} & 100.00$\pm$0.00 & 95.69$\pm$0.06 & 0.0981 \\
CBM-Joint/Seq  & No (neural) & 87.58$\pm$0.17 & 87.49 & 100.00$\pm$0.00 & 95.57$\pm$0.16 & 0.0981 \\
Blackbox  & No (neural) & 87.61$\pm$0.26 & 87.47 & 100.00$\pm$0.00 & 95.52$\pm$0.22 & 0.0981 \\
\midrule
\textbf{\method{}} & \textbf{Yes (2.1 conds/rule)} & 83.85$\pm$0.16 & 83.99 & 98.26$\pm$0.21 & 89.69$\pm$0.14 & 0.0981 \\
\bottomrule
\end{tabular*}
\end{table*}

\paragraph{Two sources of distractor sensitivity.}
Seven of the 40 attributes define the eight classes of \anch{} \citep{liu2015celeba}. We jointly invert the other 33 on 4,000 ground-truth attribute vectors. Across the original five runs, \method{} had the smallest mean shift in class probabilities ($0.1184$ versus $0.1811$ for CEM). Its median flip rate was $0.48\%$ versus $6.05\%$ for CEM. Runs at $24.08\%$ and $12.15\%$ raised its mean to $7.46\%$, slightly above CEM's $7.22\%$ (\cref{tab:pub_celeba}). All five runs used ten rules in three learned levels.

\emph{Changing the readout.}
On seed 46 the continuous fit favoured a class-4 form over a class-0 form when both fired alone at full strength ($5.9181>5.8739$). Quantisation reversed their order ($4.9527<5.5199$). We checked candidate encodings against the continuous winners on training responses, their binary cuts and individual form deletions. This guarded encoding reduced flips from 486 to 16 ($12.15\%\to0.40\%$) without changing a rule or adding semantic supervision. The terminal training cost rose by $33.69$ nats and ID accuracy fell from $76.63\%$ to $76.35\%$ (11 fewer correct predictions).

Because the paired readout replay requires exported rule structures, it uses a dedicated seed-45 run on both sides of the five-seed comparison while keeping the original runs in \cref{tab:pub_celeba}. The paired mean fell from $5.72\%$ to $3.37\%$. Seed 46 accounted for the entire reduction (\cref{tab:whyguard}).

\begin{table}[t]
\centering
\caption{\textbf{Same rules, different encoding on \anch{}.} Joint distractor flips out of 4,000. Each row holds the rules fixed. Only seed 46 benefits from changing the readout. Seeds 42--44 are unchanged across all three encodings (17, 19 and 6 flips, respectively; \cref{app:pairedguard}).}
\label{tab:whyguard}
\footnotesize
\begin{tabular*}{\columnwidth}{@{\extracolsep{\fill}}lrrr@{}}
\toprule
Seed & Original & Guarded & Continuous\\
\midrule
45 (dedicated) & 616 & 616 & 616\\
46 & 486 & 16 & 16\\
\bottomrule
\end{tabular*}
\end{table}

\emph{Changing the rules.}
On the dedicated seed-45 run, all three readouts flipped the same 616 decisions. A class-2 rule and an intermediate predicate both used \texttt{Bags\_Under\_Eyes}. Inverting that attribute alone changed 602 decisions. With four diagnostic examples, two labels, pair constraints and an explicit declaration of global irrelevance, a rule edit removed every reference to it. All 4,000 probability vectors then remained identical under this single inversion. Flipping all 33 distractors together still changed $11.50\%$ of decisions (\cref{app:pairedguard}).

\paragraph{How much hierarchy is used?}
On \shap{} \citep{burgess2018shapes3d}, all five runs placed four rules directly above $L_0$. No rule read background colour. All methods passed the background flip check. Mean OOD accuracy was $98.85\%$ for \method{} and $99.32\%$ for SCBM (\cref{tab:pub_shapes3d}).

On \textsc{AwA2} \citep{xian2019awa2}, all five seeds (42--46) scheduled four learned levels with 53 rules and 111--112 conditions (zero recorded mismatches). In every run, only three of the 50 species rules read a learned taxonomic predicate, and all three used the same one, while the other 47 read the 85-attribute base directly. Mean accuracy rose from $83.85\%$ to $98.26\%$ under class-level attribute substitution, compared with $86.48$--$87.76\%$ unaided accuracy for five-seed neural baselines (\cref{tab:pub_awa2}). Thus \method{} scales to 50 classes and 85 attributes while keeping exact reducibility and compact definitions (2.1 conditions per rule on average), trading some unaided accuracy against dense heads for sparsity.

\paragraph{Two replay checks.}
Guarded and continuous readouts agreed on 67,221 of 67,225 validation and ID decisions across all 15 runs of these three benchmarks, counting each example once per seed. All five \shap{} fits and four of five \textsc{AwA2} fits used the full-precision fallback, while the remaining \textsc{AwA2} run (seed 46, quantised tag 12) accounted for all four held-out disagreements. On \shap{} the change from the original encoding reduced mean OOD accuracy from $98.85\%$ to $98.70\%$. Separately, an independent symbolic interpreter reproduced the vectorised guarded probabilities with zero maximum absolute error across 88,395 audited rows, including evaluation inputs and binary attribute patterns (\cref{app:pairedguard}).

\subsection{Ablations and Cross-Domain Diagnostics}
\label{sec:gpublic_ablation}

\paragraph{Changing the schedule.}
On \anch{} (seed 42), fixing two learned levels in place of three selected automatically increased the number of conditions from 22 to 27 and distractor flips from 17 to 1,277 out of 4,000 ($0.43\%\to31.93\%$). ID accuracy rose from $76.08\%$ to $76.68\%$ while Int@100 fell from $99.40\%$ to $97.18\%$. On \shap{} the fixed and learned schedules gave the same reported seed-42 metrics. On \hanss{} (seed 46), both schedules yielded one learned level and 15 conditions. The automatic and fixed runs took 3,305 and 13,891 training seconds, respectively, with edited OOD accuracies of $74.09\%$ and $75.16\%$ (\cref{app:ablate}).

\paragraph{Scoring and search.}
On \shap{} (seed 42), changing the degree representation and score, replacing competition with independent heads, replacing Noisy-OR with Boolean OR, or switching to the balanced objective reduced OOD accuracy by $0.55$--$0.80$ points (Appendix~\cref{tab:pub_ablation_shapes3d}). On \hanss{} (seed 46), removing degree literals and changing the data code reduced edited accuracy from $74.09\%$ to $64.13\%$. Independent heads improved edited accuracy to $76.40\%$ but used 19 conditions instead of 15 and took $5.9$ times as long to train. On \anch{} (seed 42) the corresponding degree and independent-head ablations raised flip rates to $27.78\%$ and $35.83\%$, respectively. These comparisons include the effects of scoring on the rules selected during search.

\paragraph{Intervening on a set of individuals.}
On \textsc{FAIR-MAST} (tokamak disruption prediction over $4\times 4$ temporal windows; \citealp{jackson2024fairmast}), two interventions can cover the same window and yield different decisions. The alert rule requires fewer than nine rampdown regions. Setting all 16 grid points active as distinct individuals violates this condition. Representing the same support as one region satisfies it. In the oversampled fit, the first intervention cleared all 288 existing alerts. The second cleared none and introduced 26 new alerts.

This fit also learned a whole-window predicate $s$ and required $\mathrm{share}(s)\leq 0$ for an alert. Setting $s$ to one therefore cleared all 288 alerts. Under natural class frequencies, fixed and automatic schedules learned the same rule without $s$. The 16-point intervention cleared all 189 alerts in each fit. Window-level OOD $F_1$ was $0.589$ under natural frequencies and $0.642$ with oversampling and modified initialisation (12 channels, seed 42). DCR reached $0.760$ with eight channels and five seeds (\cref{sec:gfairmast}).
\FloatBarrier

\section{Discussion and Limitations}
\label{sec:discussion}

\paragraph{What an edit means.}
The endpoint in \cref{fig:hierarchy}B is determined by how the learner constructs individuals, whereas in \cref{fig:hierarchy}C the same target starts from points and tests an invented predicate. This distinction matters whenever a user revises a definition. On \hanss{}, deleting a condition and masking the corresponding input moved accuracy in opposite directions in all five runs. On \textsc{FAIR-MAST}, covering the same window with sixteen individuals cleared all 288 alerts in the oversampled fit, while one region with identical support cleared none and introduced 26. A reproducible intervention must specify which individuals are formed, which occurrence is changed and which downstream quantities are recomputed.

Exporting the readout alongside the rules lets us locate the source of a failure before revising the graph. On \anch{}, preserving the order of competing responses reduced seed-46 flips from 486 to 16 without changing any rule. In the dedicated seed-45 run the distractor appeared in two definitions, so re-encoding the readout left every flip intact; removing the explicit dependency required additional knowledge of which changes should leave predictions invariant.

\paragraph{Implications for monitoring and embodied systems.}
An operator reviewing an alert could inspect the measurement, the unit counted and the rule that used it. The alert experiment tests the program's response to an override, not whether the corresponding physical intervention would be safe or effective. In an embodied system, learned individuals could support several spatial tasks, just as the same predicate supports tree detection and spatial reasoning here. Tracking an individual through motion would additionally require temporal identity criteria and action-conditioned measurements, which remain open problems.

\paragraph{Design trade-offs.}
A short rule may omit distinctions that matter. On the same thresholded \textsc{FAIR-MAST} inputs the two-condition rule trails a weighted linear model in accuracy (\cref{sec:gfairmast}), and dense heads likewise achieve higher unaided accuracy on \textsc{AwA2} and \hansl{}. The grammar limits which individuals and comparisons are expressible, greedy search can miss shorter joint revisions, and finite-sample MDL need not exclude degenerate cases absent from training. Since data costs sum over observations, increasing measurement resolution can give point labels more weight relative to scene labels. \Cref{prop:congruence} concerns substitution at a fixed interface.\looseness=-1

\paragraph{Scope.}
The flat-pool reordering experiment used eight targets and 48 training scenes, while the 512-scene study prescribed eight levels, varied the search configuration across depths and used a single training budget. Its OOD scenes informed development. The \method{} run on \textsc{FAIR-MAST} uses seed 42, and replay checks cover only the specified inputs and interventions. Complete reduction ends at $L_0$, leaving the visual encoder outside the exported program.

\paragraph{Conclusion.}\label{sec:conclusion}
A learned concept can become a primitive for subsequent reasoning while retaining its own executable definition. In \method{}, the same language supports inventing a predicate, using it to form new individuals and revising one occurrence without changing its other uses. MDL guides how the vocabulary grows and how the hierarchy is organised. Complete reducibility to $L_0$ remains invariant throughout.

\section*{Impact Statement}
Explicit programs can help people audit decisions in healthcare, industry and public infrastructure, though readable rules can also inspire misplaced trust. Bias in a sensor or encoder may persist through a faithful program, and a correction for one group may harm another through shared dependencies. Before deployment, practitioners should audit the measurement process for bias, evaluate edits across affected groups and provide a way to contest decisions.

\pdfbookmark[1]{References}{references}
\bibliography{main}
\bibliographystyle{icml2026}

\clearpage
\appendix
\crefalias{section}{appendix}
\crefalias{subsection}{appendix}
\onecolumn
\raggedbottom
\section*{Guide to the Appendices}
\pdfbookmark[1]{Guide to the Appendices}{guide}
\begingroup
\renewcommand{\arraystretch}{1.12}
\begin{tabularx}{\linewidth}{@{}lXr@{}}
\toprule
& \textbf{Question} & \textbf{Page}\\
\midrule
A & How do the design principles relate to earlier work? & \pageref{app:philosophy}\\
B & When can a reader threshold or substitute a concept? & \pageref{app:proofs}\\
C & Which objects, predicates and comparisons can a rule use? & \pageref{app:method_details}\\
D & What does it cost to describe a rule and its errors? & \pageref{app:mdl_full}\\
E & How do examples and near misses suggest a new predicate? & \pageref{app:induction}\\
F & How does a continuous proposal become a frozen definition? & \pageref{app:optim}\\
G & Which individuals are visible, and when does the learner insert a level? & \pageref{app:hier_full}\\
H & Which parameters complete the probabilistic program? & \pageref{app:prob}\\
I & How were the models trained, compared and audited? & \pageref{app:repro}\\
\bottomrule
\end{tabularx}
\endgroup
\medskip

\section{Conceptual Foundations and Design Principles}
\label{app:philosophy}
The eleven principles below draw on logic, the philosophy of science and cognitive science.

The traditions of \citet{carnap1928aufbau}, \citet{quine1951dogmas} and \citet{goodman1955fact} differ in their views of explanation and revision.
We use their distinctions as prompts for design. Each proposed mechanism remains subject to mathematical analysis and empirical checks.

\Cref{tab:app_philosophy} summarises how each conceptual cue maps onto a concrete architectural invariant and empirical witness.

\begin{table*}[!htbp]
\centering
\caption{\textbf{Conceptual inspirations and their formal architectural counterparts.} Philosophical ideas motivated the structural questions we asked; the examples illustrate how these questions guide the experiments.}
\label{tab:app_philosophy}
\footnotesize
\setlength{\tabcolsep}{4pt}
\begin{tabular}{p{3.4cm}p{3.6cm}p{4.3cm}p{4.4cm}}
\toprule
\textbf{Conceptual inspiration} & \textbf{CBM failure mode diagnosed} & \textbf{Formal mechanism in this paper} & \textbf{Empirical witness} \\
\midrule
Logical construction over inferred entities~\citep{russell1914sensedata,carnap1928aufbau} &
Representation leakage; post-hoc explanations that diverge from execution &
Zero-residual recursive definitions built bottom-up from frozen $L_0$; recursive expansion to the measured inputs &
\textsc{CelebA-Incomplete} (5 seeds): median \texttt{Flip@Irrel} $0.48\%$ (mean $7.46\%$, mean \texttt{ProbShift} $0.1184$), \texttt{Int@100\%} $99.37\pm0.23\%$ (\cref{tab:pub_celeba}) \\
\addlinespace[3pt]
Criterion of identity prior to counting and predication~\citep{frege1884grundlagen,dummett1973frege} &
Pixel/object entanglement; flat attribute masks unable to scope predicates per object &
Strict separation of \emph{identity} (what counts as one individual) and \emph{application} (what holds of it), plus object-scoped quantifiers &
\hansl{} \task{1} improves $28.8$ points on average across five seeds under the joint edits. The sphere loses the metal test and the cube retains it (\cref{sec:gcomplement_leakage}) \\
\addlinespace[3pt]
Explication, projectibility, and simplicity~\citep{carnap1950logical,goodman1955fact} &
Long rules, spurious shortcuts, brittle flat classifiers &
Two-part hierarchical MDL, autonomous level discovery, and reusable emergent slots &
\textsc{Shapes3D} 5-factor ablation (\cref{tab:pub_ablation_shapes3d}) and \textsc{CelebA} \texttt{w/o Auto-Levels} ($75.1\times$ higher flip rate, $+22.7\%$ more conditions) \\
\addlinespace[3pt]
Local revision in a web of belief~\citep{quine1951dogmas} &
Shared-bottleneck concept-deletion dilemma under mutually exclusive concept families &
Explicit acyclic DAG modularity enabling no-retraining rule surgery and class-local concept-family re-induction &
\textsc{CLEVR-Hans3}: class-local re-induction reaches $80.40\%$ OOD on seed~46 (\cref{tab:edits}) \\
\addlinespace[3pt]
Abstraction, near misses, and structural analogy~\citep{locke1690essay,winston1970learning,plotkin1970lgg,gentner1983structure} &
Blind search over huge candidate spaces; overfitting positive-only patterns &
Witness generalisation, contrastive near-miss cuts, and residual slot recruitment &
Synthetic $L_1$--$L_7$: recruitment of \texttt{triangle} (no direct tree labels, \cref{tab:gl8gen}) \\
\bottomrule
\end{tabular}
\end{table*}
\subsection{Principles and their sources}
\label{sec:gprinciples}

The design draws inspiration from a small number of principles.
The following principles summarise those motivations. The scope of each empirical test is given separately in \cref{app:repro}.
\begin{enumerate}[label=\textbf{G\arabic*},leftmargin=*,itemsep=1pt,topsep=2pt]
\item \textbf{Logical construction from a single base.}
Only the measurement is grounded in the data; every level above it is built by the same construction, and a rule of a level reads only the concepts and individuals of the levels below it.
This is the maxim of \citet{russell1914sensedata}, ``wherever possible, logical constructions are to be substituted for inferred entities'', carried out in the manner of the constitution system of \citet{carnap1928aufbau}, in which every concept is defined, level by level, from a common basis.
The difference is that our constructions are learned.
Every definition then unfolds down to the measurement, which is the complete reducibility of \cref{sec:glanguage}.
\item \textbf{Concepts are explications.}
A learned concept is an exact replacement for a vague one, in the sense of \citet[ch.~1]{carnap1950logical}: it is required to be similar to the concept it replaces, exact, fruitful and simple, not identical to it.
In the architecture, similarity is the fit to the truth of an anchor, exactness the reading at the cut, simplicity the length of the definition, and fruitfulness its use by the concepts above it.
A learned concept may therefore be wider than the word it replaces, as the mathematical notion of number includes zero and a segment may have length zero; where the data contain no degenerate cases, the shortest definition does not exclude them (\cref{sec:discussion}).
\item \textbf{A concept is a criterion of identity together with a criterion of application.}
A criterion of identity decides which elements make up one individual, and a criterion of application decides which individuals fall under the concept.
\citet[\S62]{frege1884grundlagen} required a criterion of identity for anything that is to count as an object, \citet{dummett1973frege} articulated the pair of criteria for sortal terms, and the sortal tradition~\citep{geach1962reference,wiggins2001sameness} and developmental studies of individuation~\citep{xu1996metaphysics} attach such criteria to kinds.
The two criteria are learned by different means (\cref{sec:glanguage,sec:glearn}).
\item \textbf{Locality.}
A local binding can form a whole by closure over touching neighbours \citep{rosenfeld1979topology,udupa1996connectedness}.
Class-standard comparisons depend on candidates across the scene. Two-object tests also compare distinct parts of a whole. Both scopes must be explicit in the reading.
\item \textbf{The structure of the measurement belongs to the measurement.}
The measurement is declared with its types: its points, their adjacency and the dual adjacency of complements required by digital topology (for instance, 8-adjacency paired with 4-adjacency, so that both enclosed holes and expected Euler numbers are consistent), the scale type of each attribute~\citep{stevens1946scales} and which attributes share a metric, the edge of its domain, and its carrier, the whole measurement taken as one individual (for images: the grid, 8-adjacency with 4-adjacency for complements, two interval coordinates under one Euclidean metric, and the border).
An operation of the language is generated only where these types admit it: an order where an attribute is ordinal; differences, offsets, spans and within-axis span ratios where it is an interval scale (since a ratio of differences is invariant under affine transformations $x\mapsto ax+b$); and Euclidean distances and comparisons of spans across attributes only where those attributes share a metric.
Nothing else about the data, neither lines nor shapes nor objects, is written into the architecture; such things are concepts of one data set and are learned.
\item \textbf{Magnitudes enter only relatively; counts count individuals.}
A length or an area is on a ratio scale, so that a concept may compare it with another length or with the whole, preserving invariance under changes of unit and refinements of the measurement on the same scene, and never with a fixed number of pixels~\citep{stevens1946scales,krantz1971measurement}.
A count is on an absolute scale and is admitted for a concept whose criterion of identity separates its instances: by \citet[\S54]{frege1884grundlagen}, a concept can serve as the unit of a number only if it delimits what falls under it definitely and admits no arbitrary division of it.
The pixels of a point concept can be divided arbitrarily, since a finer grid has more of them; their number is a length or an area.
What a point concept delimits is its connected pieces, so that a point concept is counted by the number of pieces in which its points touch, and a lower concept enters a rule through a count or through a share according to its dimension in the whole (\cref{sec:gcompare}).
\item \textbf{Faithful reading of membership degrees.}
Logical rules train with products and read with ordinal sums. For continuous and multiclass outputs the export includes the full readout in \cref{app:prob}.
\item \textbf{The shortest definition.}
The two-part description length of the truth and the definition guides structural choices~\citep{rissanen1978mdl,grunwald2007mdl}.
MDL favours removing distinctions whose explanatory gain is too small to justify their cost.
A condition that several concepts of a level share is paid for once.
\item \textbf{Concepts start from their examples or from concepts already formed.}
A concept with examples starts from what its examples have in common, in the manner of abstraction in \citet[II.xi.9]{locke1690essay}, inspired by the least general generalisation of \citet{plotkin1970lgg} and sharpened by near misses~\citep{winston1970learning}; it may also start from the form of a definition that already exists, by analogy~\citep{gentner1983structure} (\cref{sec:gstart}).
\item \textbf{Concepts emerge where their readers need them.}
A slot becomes a concept when a rule that reads it is shorter with it than without it; a new concept is invented where a reader's description cannot tell its examples from its near misses, which is predicate invention in inductive logic programming~\citep{muggleton1988invention,stahl1993invention} (\cref{sec:gslots}).
\item \textbf{Revision along the lines of dependence, until freezing.}
Before freezing, changing a slot may require a new decision by a reader, which may in turn alter the value of the slot. Dependencies between frozen definitions remain acyclic.
This places the holism of \citet[\S6]{quine1951dogmas}, in which a change at one place calls for readjustments elsewhere in the system, inside a construction in which definitions still read only the levels below; the mutual adjustment of rules and cases is that of \citet{goodman1955fact}, later called reflective equilibrium (\cref{sec:glearn}).
\end{enumerate}

\subsection{Interpretation and limitations}
\paragraph{Inspiration rather than transcription.}
Treating philosophical work as a heuristic rather than an orthodoxy allows us to borrow complementary insights even from thinkers who disagreed with one another.
\citet{russell1914sensedata} and \citet{carnap1928aufbau} supplied the motivating ideal of replacing opaque inferred latents with explicit layered constructions from a shared base; in neural CBMs, this cue highlights why dense concept embeddings leak (\texttt{CEM}, \texttt{DCR}) and motivates enforcing exact reducibility ($\text{faith.\ err.}=0$).
Classical foundationalism is brittle when an assumption fails.
Here, \citet{quine1951dogmas}, who critiqued Carnap's sharp analytic/synthetic boundary and viewed knowledge as a web revised locally at its periphery, motivated the complementary engineering requirement: once a hierarchy is explicitly factored into a symbolic DAG, repairing a shortcut should not require modifying sibling concept definitions or retraining the entire network.
In \hanss{} the model can retain the rules of two classes while relearning the third without colour. The joint class coefficients are then refitted (\cref{app:hansdetails}).

\paragraph{Individuation before predication.}
A recurring conceptual cue from \citet{frege1884grundlagen} and \citet{dummett1973frege} is that counting and predication require specifying a \emph{criterion of identity}---what marks out one individual from another.
In machine learning, this distinction suggested separating \emph{how candidate individuals are formed} (\texttt{identify}) from \emph{which properties hold of them} (\texttt{apply}).
On \hansl{}, class 1 requires metal on the cube while the material of the sphere is a confound. Across all five seeds, the four targeted edits preserve the cube condition and remove the sphere condition. The combined intervention changes mean accuracy on this class from $59.2\%$ to $88.0\%$.

\paragraph{Hierarchy as compression, clarity, and causal isolation.}
\citet{carnap1950logical} characterised \emph{explication} by four desiderata---similarity, exactness, fruitfulness, and simplicity---while \citet{goodman1955fact} emphasised that projectible predicates are those entrenched through repeated use across contexts.
In our system reusing intermediate concepts can reduce description length and shorten the definitions a reader must inspect. Higher levels can still choose explicit raw-feature shortcuts.
In the paired runs, \shap{} used one learned level. On \anch{} the fixed schedule increased the condition count by $22.7\%$ and the distractor flip rate by a factor of $75.1$ ($0.43\%\to31.93\%$).

\paragraph{Explicit boundaries of the analogy.}
We equally note where our system departs from the philosophical texts that sparked it.
First, unlike classical phenomenalism, our base layer $L_0$ is an imperfect, learned statistical perception front end (e.g., Slot-Attention or frozen ResNet/CNN probes), not incorrigible sense-data; we handle its continuous uncertainty explicitly via fuzzy degrees, Noisy-OR, and competitive multiclass probability models.
Second, our symbolic definitions are task-conditioned engineering artefacts selected by finite-sample MDL, not claims about human psychology, natural kinds, or a universal epistemology.
We evaluate execution agreement, sensitivity to specified distractors, the effects of targeted edits and predictive accuracy under distribution shift.

\subsection{Semantic equivalence and the acyclicity assumption}
\label{app:discussion_ext}

\paragraph{Words as labels, concepts as semantic equivalence classes.}
We regard a name as a label for a definition. Interchangeability depends on the permitted readers.
\Cref{def:equiv} distinguishes a syntactic sufficient test from universal equality at an observation interface.
The congruence in \cref{prop:congruence} licenses substitution only when that interface is preserved.

\paragraph{Web of belief versus well-founded DAG: the acyclicity trade-off.}
A classic objection in the philosophy of language---associated with semantic holism~\citep{quine1951dogmas} and family resemblance~\citep{wittgenstein1953investigations}---holds that concepts form an interconnected web rather than a rigid tree.
\method{} does not impose a single-parent tree; its dependency structure is a well-founded directed acyclic graph (DAG) grounded in the measurement base.
Lower-triangular visibility (\textbf{G1}) lets any higher concept combine precursors from arbitrary lower levels and share lower concepts across multiple parents, while polythetic overlap is captured by ``at least $r$ of'' thresholds and multi-form disjunctions.
Directed cycles are excluded to guarantee terminating eliminative unfolding $\operatorname{red}(c)$ under negation, well-defined canonical equivalence classes, and unique post-intervention propagation in structural causal models~\citep{pearl2009causality}.

\section{Mathematical Foundations and Proofs}
\label{app:proofs}
\subsection{Preliminaries}
\label{sec:prelim}

This section collects the notions of fuzzy set theory on which the method rests; \citet{klement2000tnorms} give a full account.

\paragraph{Fuzzy sets, cuts and cardinality.}
A fuzzy set $A$ on a finite universe $X$ is given by its membership function $\mu_A\colon X\to[0,1]$~\citep{zadeh1965fuzzy}.
For $\alpha\in(0,1]$, its $\alpha$-cut is the crisp set $\{x:\mu_A(x)\geq\alpha\}$; we write $\cut{\mu}$ for the indicator of the cut at $\tfrac12$.
The fuzzy cardinality of $A$ is $|A|=\sum_{x}\mu_A(x)$, and the subsethood of $A$ in $B$ is $S(A\subseteq B)=|A\cap B|/|A|$ (with $S(\emptyset\subseteq B):=1$), where $\mu_{A\cap B}=\min(\mu_A,\mu_B)$~\citep{kosko1986entropy}.

\paragraph{Negations.}
A strong negation is a continuous, strictly decreasing involution $N$ of $[0,1]$; the standard negation is $N(x)=1-x$.
Every strong negation has the form $N_\varphi(x)=\varphi^{-1}(1-\varphi(x))$ for an order automorphism $\varphi$ of $[0,1]$~\citep{trillas1979negation}.
It therefore has exactly one fixed point, $\varphi^{-1}(\tfrac12)$, which is $\tfrac12$ for the standard negation.

\paragraph{Triangular norms.}
A t-norm is a binary operation $T$ on $[0,1]$ that is commutative, associative and non-decreasing in each argument, with $1$ as its neutral element; by associativity it extends to any number of arguments.
The minimum $\TM(x,y)=\min(x,y)$ and the product $\TP(x,y)=xy$ are t-norms, and every t-norm satisfies $T\leq\TM$.
An element $a$ is idempotent for $T$ if $T(a,a)=a$.
The elements $0$ and $1$ are idempotent for every t-norm, and $\TM$ is the only t-norm for which every element is idempotent.
A continuous t-norm is Archimedean if $T(x,x)<x$ for all $x\in(0,1)$.
The t-conorm dual to $T$ under the standard negation, $S(x,y)=1-T(1-x,1-y)$, is the disjunction that matches $T$.

\paragraph{Ordinal sums.}
Let $\bigl((a_i,b_i)\bigr)_i$ be pairwise disjoint open subintervals of $[0,1]$, $(T_i)_i$ t-norms, and $h_i(x)=(x-a_i)/(b_i-a_i)$.
Their ordinal sum
\begin{equation}
T(x,y)=\begin{cases}h_i^{-1}\bigl(T_i(h_i(x),h_i(y))\bigr) & \text{if } (x,y)\in[a_i,b_i]^2,\\ \min(x,y) & \text{otherwise}\end{cases}
\label{eq:ordinalsum}
\end{equation}
is again a t-norm.
By the representation theorem of \citet{mostert1957semigroups} and \citet{ling1965associative}, a t-norm is continuous if and only if it is an ordinal sum of continuous Archimedean t-norms.
Each of these summands is, up to an order isomorphism, the product or the {\L}ukasiewicz t-norm $\max(0,x+y-1)$~\citep{klement2000tnorms}.
We use the ordinal sum of two products, $\TO=\bigl\langle(0,\tfrac12),\TP\bigr\rangle,\bigl\langle(\tfrac12,1),\TP\bigr\rangle$, whose $n$-ary form is \cref{eq:ordinal}.

\paragraph{Quantifiers and fuzzy connectedness.}
Over a finite set, the existential quantifier is interpreted by the maximum: $\exists x\,\phi(x)$ has the truth $\max_x\mu_\phi(x)$.
A fuzzy relation $r$ on a set of elements assigns a path $e_0,\dots,e_n$ the strength $\min_{j}r(e_{j-1},e_j)$.
The fuzzy connectedness of two elements is the greatest strength of a path that joins them~\citep{rosenfeld1979topology,udupa1996connectedness}, that is, the max--min transitive closure of $r$.

\paragraph{Weights as exponents.}
A condition $c\in[0,1]$ is weighted by raising it to a power $g\in[0,1]$.
Since $c^1=c$ and $c^0=1$, the neutral element of every t-norm, a weight of $0$ removes the condition from a conjunction.
\citet{yager1978unequal} weighted the objectives of a fuzzy decision by their importance in this way.

\paragraph{Minimum description length.}
The minimum description length principle~\citep{rissanen1978mdl,grunwald2007mdl} selects the hypothesis $H$ that minimises the length of a two-part code, $L(H)+L(D\mid H)$, the description of the hypothesis plus that of the data given it.
Here $L(D\mid H)$ is the code length of the truth given the reading of a definition, and $L(H)$ names each condition of the definition among the candidates it was chosen from (\cref{sec:glearn}).

\paragraph{Random cuts.}
A membership function can be read as the probability that a random cut admits an element~\citep{goodman1982randomsets}.
If $\theta$ is a random threshold, $\mu(x)=\Pr(\theta\leq x)$ defines a fuzzy set whose $\alpha$-cuts are the sets $\{x:\,x\geq F_\theta^{-1}(\alpha)\}$, and whose cut at $\tfrac12$ is the set of the $x$ at or above the median of $\theta$.

\paragraph{Scales of measurement.}
A statement about measured values is meaningful if its truth does not change under the transformations that the scale admits~\citep{stevens1946scales,krantz1971measurement}.
A count is on an absolute scale, which admits only the identity, so that ``four corners'' is meaningful as it stands.
A length or an area is on a ratio scale, which admits a change of unit, so that only ratios and comparisons are meaningful: ``as long as'', ``half of the whole''.
On an ordinal scale only the order is meaningful.

\paragraph{Proportional quantifiers.}
Proportional quantifiers compare cardinalities \citep{barwise1981quantifiers}. For the fraction $p$ of $A$ that is $B$, \emph{some} corresponds to $p>0$ and \emph{all} to $p=1$ when $A$ is nonempty.
The usual strict majority requires $p>\tfrac12$. The weak half-cut used for membership in this paper includes equality.

\subsection{Cut commutation and gradients}
\label{app:cutproofs}
\paragraph{Proof of \cref{prop:commute}.}
\begin{proof}
The maximum and negation identities follow immediately.
For the conjunction, suppose that $T(\tfrac12,\tfrac12)=\tfrac12$.
If $x,y\geq\tfrac12$, monotonicity gives $T(x,y)\geq T(\tfrac12,\tfrac12)=\tfrac12$.
If $x<\tfrac12$, then $T(x,y)\leq T(x,1)=x<\tfrac12$, and symmetrically for $y<\tfrac12$.
Conversely, $x=y=\tfrac12$ requires $T(\tfrac12,\tfrac12)\geq\tfrac12$, and since every t-norm satisfies $T\leq\min$, equality holds.
For the dual, let $S(x,y)=1-T(1-x,1-y)$.
Suppose first that $T(u,v)>\tfrac12$ for all $u,v\in(\tfrac12,1]$.
If $x<\tfrac12$ and $y<\tfrac12$, then $1-x,1-y\in(\tfrac12,1]$, so $T(1-x,1-y)>\tfrac12$ and hence $S(x,y)<\tfrac12$.
If $x\ge\tfrac12$ or $y\ge\tfrac12$, then $\min(1-x,1-y)\le\tfrac12$, so $T(1-x,1-y)\le\min(1-x,1-y)\le\tfrac12$ and hence $S(x,y)\ge\tfrac12$; thus $\cut{S(x,y)}=\cut{x}\vee\cut{y}$.
Conversely, if $\cut{S(x,y)}=\cut{x}\vee\cut{y}$ for all $x,y\in[0,1]$, then for any $u,v\in(\tfrac12,1]$, setting $x=1-u<\tfrac12$ and $y=1-v<\tfrac12$ requires $S(x,y)<\tfrac12$, i.e.\ $T(u,v)=1-S(x,y)>\tfrac12$.
When $T$ is continuous, setting $u=v$ and letting $u\downarrow\tfrac12$ yields $T(\tfrac12,\tfrac12)\ge\tfrac12$, and $T\le\min$ forces $T(\tfrac12,\tfrac12)=\tfrac12$.
In particular, $\TO(u,v)=\tfrac12+2(u-\tfrac12)(v-\tfrac12)>\tfrac12$ on $(\tfrac12,1]^2$, so $S_{\mathrm{O}}$ commutes with $\cut{\cdot}$.
\end{proof}

\paragraph{Proof of \cref{prop:min}.}
\begin{proof}
This follows directly from the general idempotent-decomposition property of continuous t-norms \citep[Prop.~6.2]{klement2004tnorms}; for completeness we give the four-line direct argument at $a=\tfrac12$.
The map $z\mapsto T(\tfrac12,z)$ is continuous on $[0,\tfrac12]$, with $T(\tfrac12,0)=0$ and $T(\tfrac12,\tfrac12)=\tfrac12$.
Hence, for every $x\leq\tfrac12$ there is a $z$ with $T(\tfrac12,z)=x$.
By associativity and commutativity, $T(x,\tfrac12)=T(T(\tfrac12,z),\tfrac12)=T(z,T(\tfrac12,\tfrac12))=T(z,\tfrac12)=x$.
Monotonicity then gives $x=T(x,\tfrac12)\leq T(x,y)\leq T(x,1)=x$ for $y\geq\tfrac12$.
\end{proof}

\begin{corollary}[Product contraction]\label{cor:product}
For $n\ge1$ equal inputs $v$, $\TP(v,\ldots,v)=v^n\ge\tfrac12$ iff $v\ge 2^{-1/n}$. This requires about $0.84$ for four inputs and $0.92$ for eight.
\end{corollary}
\begin{corollary}[Satisfied conditions]\label{cor:nograd}
If one input is strictly below the cut, group all inputs below the cut by associativity. Their aggregate is below the cut since $T\leq\min$. By \cref{prop:min}, increasing any other input above the cut has no effect, including a zero right derivative at the boundary.
\end{corollary}

\subsection{Computing the ordinal sum of two products}
\label{app:ordinal}

\paragraph{Closed form and computation.}
For $n$ values $v_j\in[0,1]$, \cref{eq:ordinal} is the ordinal sum $\bigl\langle(0,\tfrac12),\TP\bigr\rangle,\bigl\langle(\tfrac12,1),\TP\bigr\rangle$ applied pairwise; associativity gives the $n$-ary form.
We compute it in log space from $x_j=\log v_j$ (the gate times the log of the condition, using $0^0:=1$ and extended-real arithmetic $\log 0=-\infty$, $\mathrm{softplus}(-\infty)=0$ at boundary values $v_j\in\{0,\tfrac12\}$).
Let $L=\log\tfrac12$, and let $B=\{j:x_j<L\}$ be the set of violated conditions.
\begin{itemize}[leftmargin=*,itemsep=1pt,topsep=2pt]
\item If $B\neq\emptyset$, then $\log\TO=\sum_{j\in B}x_j+(|B|-1)\log2$.
\item Otherwise, $\log\TO=L+\mathrm{softplus}\bigl(\sum_j\log(2e^{x_j}-1)\bigr)$.
\end{itemize}

\paragraph{Checks.}
We drew 20{,}000 random tuples of 1--6 values, many of them exactly $\tfrac12$ or within $10^{-6}$ of it.
The log-space form differs from the pairwise reference by at most $1.7\times10^{-7}$, and reading at $\tfrac12$ agrees with checking the conditions one by one on every tuple.
In checks with degrees strictly within the upper product interval, the partial derivatives are nonzero. With two of four inputs strictly below the cut and positive, only these two have nonzero log-gradients, each of size one.
The minimum passes the gradient to a single input at a unique minimum.
In an earlier initialisation diagnostic (fixed gates $\sigma(-2)\approx0.12$), 33--46 of the 212 own conditions of an $L_5$ (one-based Level~6) individual were violated.
For the satisfied ones, $\sum\log(2v-1)$ lies between $-30$ and $-80$, which quantifies \cref{rem:upper} below.

\begin{remark}[The upper half of a faithful learner]
\label{rem:upper}
In the upper case of \cref{eq:ordinal}, the factor $2v-1$ is close to 0 for a condition that is barely satisfied.
With soft gates, hundreds of weakly active conditions are satisfied at the beginning of training.
The product $\prod(2v-1)$ is then very small, so that $\TO\approx\tfrac12$ and its gradient vanishes until the weak conditions are switched off.
For the upper product this attenuation follows from multiplying factors smaller than one. The minimum avoids this attenuation but leaves every non-minimal input with a zero local gradient at a unique minimum.
\end{remark}
\subsection{Canonical reduction and substitution}
\label{app:proofs_formal}

\begin{definition}[Equivalence relative to a specified interface]\label{def:equiv}
Fix the admissible measurements, interventions and types of observation available to downstream rules. The reduced definition $\operatorname{red}(c)$ is the complete unfolding of $c$ to $L_0$, including identity, application and any required readout parameters. Two labels satisfy $A\sim_{\mathrm{can}}B$ when their deterministic canonical terms are identical at that interface. They satisfy $A\sim_{\mathrm{int}}B$ if on every admissible input they agree in kind and in every observable: cut instances for an instance reader, continuous activations for a degree reader, and keyed pairs and endpoint kinds for a relation reader. The same match must hold under identical admissible changes of $L_0$ and equal overrides of corresponding arguments at the declared interface. This intervention set does not target internal nodes unique to one factorisation. Comparison of full probabilistic programs additionally requires matching the observable calibrated values or coupled class scores.
\end{definition}

For an interface exposing multiple quantities the comparison uses all of them. A predicate that matches only at the cut cannot be substituted in a rule that reads degrees. For example, $v=0.8$ and $\TO(v,v)=0.68$ pass the same cut. Their degrees differ. A normal form for a full probabilistic node retains its calibration parameters, family membership, the association between each form and its weight, and every downstream operation that observes the node.
\paragraph{Deterministic canonical normal form ($\operatorname{canon}_{\mathrm{cut}}$ and $\operatorname{canon}_{\mathrm{deg}}$).}
Because frozen concept definitions form a finite DAG over grounded $L_0$ (G1), the bottom-up unfolding $\operatorname{red}(c)$ terminates uniquely by well-founded induction on topological depth.
The cut normaliser $\operatorname{canon}_{\mathrm{cut}}$ visits the unfolded terms in dependency order. It substitutes canonical tokens for lower references, sorts and deduplicates source sets, complements total Boolean comparisons, and folds compatible single-form point and \texttt{same} references when polarity and context permit. It orders variables in symmetric pair and undirected chain constructors. At the Boolean cut, repeated operands are redundant in ordinary $\TO$ conjunctions and $S_{\mathrm O}$ disjunctions, so this pass may remove such duplicates after sorting. It preserves multiplicity in an \emph{at least $k$} test and never applies this reduction to a degree-sensitive or weighted combination.
The strictly finer pass $\operatorname{canon}_{\mathrm{deg}}$ omits cut-only deduplication and fuzzy inlining, retains impossible forms, and restricts \texttt{same} folding to empty inner applications so exact continuous degrees are preserved.
Both are deterministic bottom-up passes on a finite DAG. Whenever a reader uses continuous evidence, we require preservation of that evidence. A Boolean normal form alone cannot certify such a substitution.

\paragraph{Proof of \cref{prop:congruence}.}
\begin{proof}
For (a), proceed by structural induction. A measurement symbol has a fixed interpretation. The Boolean cut of an ordinary conjunction or disjunction is invariant to operand order and repetition by \cref{prop:commute}. For the opposite polarity we also have $\TO(x,x)\leq\tfrac12$ iff $x\leq\tfrac12$, since the upper product is strictly positive above the cut. The dual statement follows by complementing. Permuting symmetric pair variables or ordering a set of source references preserves the domain. Complementation of a comparison requires a total Boolean atom. An inlining step must preserve the candidate kind, scope, polarity and background. A reader that can expose a degree, including a negated \texttt{relc} reference, uses the finer normal form. This retains the arithmetic of the original rule, including empty or impossible forms where the endpoint kinds matter. Each operation thus preserves the declared observables, proving the inclusion for the fixed interface.

For (b), consider first $\sim_{\mathrm{can}}$.
By bottom-up construction of $\operatorname{canon}$, each constructor $\Phi\in\mathcal{F}$ is reduced purely from its fixed syntactic template and the canonical terms of its referenced lower arguments: cut-read unary references enter through $\operatorname{canon}_{\mathrm{cut}}$ (with resolved ``all'' and ``maximal'' sources mapped to label- and order-invariant sets of canonical source tokens, and ``all'' inside relational quantifiers collapsed uniformly to bare ``all'' matching its partner-scoped semantics), while degree-read references---both relational \texttt{relc} reads and continuous \texttt{deg} literals on unary concepts---enter through $\operatorname{canon}_{\mathrm{deg}}$ (with positive cut-only relational reads permitting the strictly coarser $\operatorname{canon}_{\mathrm{cut}}$).
Replacing each $c_j$ by $c'_j\sim_{\mathrm{can}}c_j$ therefore yields the identical canonical term for $\Phi$.
Consider next $\sim_{\mathrm{int}}$.
By \cref{def:equiv}, $c_j\sim_{\mathrm{int}}c'_j$ means that $c_j$ and $c'_j$ share the same individual kind and, on every admissible measurement configuration $I$, induce identical $\tfrac12$-cut instance sets---and identical continuous membership degrees whenever accessed via \texttt{deg} or \texttt{relc} (with absent relational pairs taking value $0$).
Under lower-triangular acyclicity (G1) and frozen-domain binding (\cref{sec:glanguage}), every constructor $\Phi\in\mathcal{F}$ evaluates on any admissible $I$ as a pure deterministic function of these exact observables of its arguments: (i)~the $\tfrac12$-cut instance sets and point-vs-region kinds of its cut-read unary arguments (with extent deduplication), (ii)~the continuous membership degrees of any unary argument read through a \texttt{deg} literal, and (iii)~the extent-keyed pair membership maps and endpoint kinds of its relational arguments. For probabilistic constructors the same argument uses the full typed evidence interface including the frozen readout parameters. A change to the interface would require a new comparison.
Hence $c_j\sim_{\mathrm{int}}c'_j$ for all $j$ yields identical individual kinds, candidate individuals, membership degrees, and $\tfrac12$-cut judgements for $\Phi(c_1,\dots,c_k)$ and $\Phi(c'_1,\dots,c'_k)$ on every admissible $I$, and therefore identical outputs and interventional effects in every outer constructor context $\Psi\in\mathcal{F}$, establishing $\Phi(c_1,\dots,c_k)\sim_{\mathrm{int}}\Phi(c'_1,\dots,c'_k)$.

For (c), well-definedness of $\overline{\Phi}$ on $\mathcal{C}/\!\sim$ and existence of the canonical surjection $\mathcal{C}/\!\sim_{\mathrm{can}}\twoheadrightarrow\mathcal{C}/\!\sim_{\mathrm{int}}$ follow immediately from (a) and (b).
Under an upstream intervention on the measurement base, $I$ maps to another admissible configuration $I'$ on which $c_j\sim_{\mathrm{int}}c'_j$ still agree; under a matched $\mathrm{do}$-intervention overriding an argument slot to an admissible value $v$, the pure function $\Phi$ receives identical inputs; in both cases the higher-level reading and causal effect are invariant and non-readers are unaffected (\cref{rem:intervention}).
\end{proof}
Three operational boundaries of \cref{prop:congruence} should be stated explicitly.
First, congruence requires freezing: before a level is frozen, an unresolved bare ``all'' or ``maximal'' domain ranges implicitly over whichever lower region concepts exist at evaluation time, so recruiting a new lower slot can alter an open rule; frozen-domain binding (\cref{sec:glanguage}) eliminates this dependence by locking each resolved source to its label-invariant canonical version (a 64-bit prefix of the canonical-form SHA-256 digest checked upon freezing and re-evaluation, while full equivalence verification compares 256-bit digests).
Second, comparing the reduced canonical terms supplies a sufficient test. Operationally, the comparison uses 256-bit SHA-256 digests subject to collision resistance. A finite counterfactual audit can disprove universal equivalence with one differing observation. Agreement on all tested worlds, together with a positive witness, supports an empirical merge heuristic only. Neither this audit nor agreement under an observed label renaming establishes the universal statement for a pair of different terms.
Third, congruence over $\mathcal{C}/\!\sim$ reflects label- and syntax-invariant composition of non-invertible logical constructors, which is distinct from invertible symmetry group actions on the measurement domain itself (\cref{sec:discussion}).

\section{Objects, Rule Language and Comparisons}
\label{app:method_details}
\subsection{Setting}
\label{sec:gsetting}

A data declaration supplies the measurement domain and identifies supervised targets. It can also provide a hierarchy or leave the learner a pool of anchors to order.
The declared measurement may consist of pixels, detected objects or predicted attributes.

The same constructors apply at every depth, subject to the available types and lower sources.

Each rule produces degrees for its candidate individuals. The logical mode uses the half-cut in \cref{sec:read}. Probabilistic readers additionally use the quantities in \cref{app:prob}.
The data of our experiments and their declaration are described in \cref{sec:gdata}.

\subsection{The language of a level}
\label{app:lang_full}

\paragraph{Individuals, regions and parts.}
An individual is a point of the measurement or a region, a set of points.
Within a single measurement at one instant, two candidate instances with identical point set $R_x$ are deduplicated into one individual (\emph{within-scene individual extensionality}); by contrast, equivalence between \emph{concepts} or slots is never decided by finite-sample co-extension, but by complete reduction and interventional equivalence (\cref{def:equiv}).
An individual is a part of a region when its share in the region reaches the cut, that is, when at least half of it lies in the region, and a point's only part is itself.
This is a relation of share, not the transitive relation of part and whole: of the regions $\{1,2\}$, $\{2,3\}$ and $\{3,4\}$ each is a part of the next, and the first and the last are disjoint.
Over the deduplicated active lower proper-region individuals $U$ of a scene, exact proper inclusion $R_y\subsetneq R_x$ further induces the partial order of \emph{maximal individuals} $\operatorname{Max}(U)$---those wholes not strictly absorbed by a larger lower individual---which optionally serves as the default abstract quantifier domain (\cref{sec:ghier}).
The members that a binding joins into a region (the criteria of identity below) are its constituents, and they are a separate matter.
The holes of a region are the components of its complement under the dual adjacency of the measurement that do not reach the edge of the domain; for images this is 4-adjacency, the dual of the 8-adjacency of the regions, so that a closed curve has an inside and an outside~\citep{hales2007jordan}.

\paragraph{General relations.}
The relations of an individual $b$ to an individual $a$ are computed from their regions alone and are not learned: $b$ touches $a$; the share of their common points in the smaller; the share of $b$ inside $a$, in the holes of $a$, and along $a$ (in its closure under the measurement's adjacency, i.e., its 8-neighbourhood on the image grid); the offsets of the centres of their boxes and their Euclidean distance, each over the mean of their spans (or box diagonals for distance), and, for two parts of one whole, over the span of the whole along that axis (or its box diagonal for distance), returning no value when the whole's span is zero so that two parts are related strictly relative to the whole that contains them and never in raw grid units (G6); the logarithm of the ratio of their spans along each axis; the degree to which $a$ lies left of or above $b$, taken over every pair of their points; and their likeness with respect to a family of concepts.

\paragraph{Conditions.}
A rule about an individual $i$ is built from the following conditions, each of which has a negation: the share of $i$'s region that lies in the region of a lower concept $d$ (or of a family of concepts); $i$ is an instance of $d$; $i$ has some concept of a family; $i$ reaches the edge of the domain; the number of the instances of $d$ that are parts of $i$, for a concept $d$ whose individuals are regions, or the number of connected pieces of a point concept $d$ within $i$ (G6); a comparison of two aggregates (the longest and the shortest span of the parts of a kind, or $i$'s own span) by the logarithm of their ratio (G6); some part of $i$, or some individual touching $i$, or some individual related to $i$ by a lower relational concept, satisfies a nested conjunction about it and its relations to $i$; and two different parts of $i$ satisfy a nested conjunction, where the parts may range over all the lower individuals, the points of the measurement included, or optionally over the scene's maximal lower region individuals (\cref{sec:ghier}).
Two further comparisons make a magnitude relative to a reader or to a class of comparison (G6).
Inside a nested conjunction, a quantity of the witness is compared with the same quantity of $i$, and only with $0$ ($\mathrm{vs}_q$).
Among the conditions on $i$ itself, a quantity of $i$ is compared with the largest or the smallest value of the same quantity in a class of comparison, the difference being compared with $0$, or it is placed by its rank in the class, the share of the class with a smaller value, ties counting half, which is compared at the logical points of \cref{sec:gcompare} ($\mathrm{cls}(q,C)$).
The class is either the individuals across the measurement that are candidates of the same concept (an explicit background dependency of the reading under G4) or the instances of a lower concept to which the candidate belongs; an empty class gives the quantity no value (making every positive comparison false and its negation true; \cref{sec:gcompare}).
Inside a nested conjunction and in the body of a relational concept, the degree of a lower relational concept on the pair is a condition of its own.
A quantifier contains a single conjunction and no further quantifier: deeper structure is carried by the levels, and complexity comes from their composition.
Reserved keywords of the language cannot serve as concept names, and both lower-triangular level dependence (G1) and measurement-type admissibility (G5) are checked syntactically on every rule as written, before evaluation and upon freezing, rather than dynamically on a scene where an empty sort leaves a binding unread.

\paragraph{Rules.}
The conditions of a rule are combined by a conjunction, or by ``at least $r$ of them''; a concept may have several forms, combined by a disjunction.
Every condition, quantifier and form carries a gate (\cref{sec:glearn}).

\paragraph{Criteria of identity.}
The candidate individuals of a concept are given by its criterion of identity: the points; the carrier of the measurement (the whole domain taken as one individual, with zero criterion code, yielding a single individual even on a disconnected domain); the instances of a lower concept as they are; the classes of the transitive closure of a binding between touching members (a nested conjunction about two neighbours), the members being the points of the measurement, the instances of a region concept, or all the lower individuals; or one instance for each seed of a lower kind, made of the touching members that a binding takes.
The criterion is searched for, not learned by gradient.
For an anchor, the forms of a criterion are tried from the shortest and ranked first by the number of true instances they find, then by their number of conditions and then by their surplus candidates.
When no single criterion gives all the true instances, the criterion is built in steps, each step searching only among the instances that the earlier steps did not give, so that each form of the concept has its own criterion.
The criteria that tie at a step are all kept as candidates of the start; as sample-relative search pruning, criteria that produce the same candidate individuals on every identity-search image are grouped and only the writing with the shortest code (\cref{sec:glearn}) is kept.
A slot receives its criterion from the examples of its invention (\cref{sec:gslots}); a slot that has not been invented is empty and needs no criterion.
A single point that satisfies a binding with itself is a candidate of its own; it is an individual of span zero, a segment of length zero in the sense of G2.
Every criterion $\kappa$ has a syntactic dependency level $\operatorname{dep}(\kappa)$, the highest level among the sorts, binding concepts and source relations it names (with bare ``all'' or ``maximal'' ranging strictly over the region concepts below the host level, preventing self-reference), which constrains where a residual or emergent slot adopting $\kappa$ may be placed (\cref{sec:gslots,sec:ghier}).
When a level is frozen, unrecruited slots are removed first and recruited lower slots are frozen in ascending level order before each upper rule's bare quantifier or criterion domain ``all'' or ``maximal'' (both reserved keywords of the language) is resolved into an explicit, versioned list of the region concepts defined strictly below that concept's level at the moment of freezing, each tagged by a label-invariant 64-bit hash of its canonical reduced rule (or marked as measured at the base level).
Recruitment, intervention and re-evaluation read this resolved dependency set via full name extraction, and evaluation of a resolved ``maximal'' domain restricts any live region slots strictly to its recorded source list, so that a lower-level slot recruited later by a higher level cannot leak into or alter the reading of an already-frozen rule on the same input: freezing freezes the function itself and not merely its parameters.
Conversely, dictionary key construction and layer-distance coding strip resolved source lists back to bare ``all'' or ``maximal'' before extracting concept names, so that both constructs incur zero sort-naming cost and zero code-length jump across freezing; in semantic canonicalisation (\cref{def:equiv}), both bare (including inside relational quantifiers) and resolved ``maximal'' domains reduce consistently and independently of ``all'' domains.
A frozen criterion offered as a candidate to a slot is likewise restored to bare ``all'' or ``maximal'' over the slot's own lower levels.

\paragraph{Relational concepts.}
A relational concept holds of ordered pairs of lower individuals.
Its candidate pairs are those of a source relation: touching, being a part, a lower relational concept, the relative product of two relations or the converse of one, as defined in \emph{Principia Mathematica} (\citealp{whitehead1910principia}, *34 and *31).
Its criterion of application is a conjunction about the pair, of the same form as the body of a quantifier; like a unary concept, a relational concept may have several forms, each with its own source relation, whose union of candidate pairs is combined by $S_{\mathrm{O}}$ (probabilistic sum while learning).
A relational slot is invented where a reader needs it: when neither the reader's own candidates nor a unary property of its witnesses separates its examples from its near misses, and the difference lies in the relation between an individual and its witness, a relational concept is invented on these pairs, with the pairs of the examples as its examples and the pairs of the near misses as its contrast.
Its sources are those above, namely the touching of the measurement, touching and part--whole between instances, and the lower relations with their converses and relative products; every source that gives a pair of an example is tried, and the inventions are compared with unary ones by the same objective.
A relational slot is opened only when its invention is kept, and from then on the quantifier bodies of its readers contain its degree as a candidate; several readers may share it, and two inventions of one round that meet are negotiated as unary slots are (\cref{sec:gstart}).

\subsection{Comparisons}
\label{sec:gcompare}

A comparison relates a raw quantity $x$ of a condition to a threshold or a band (``$x\geq t$'', ``$x\leq t$'', ``$x$ is about $m$'').
Its candidate thresholds are taken from the data, not from a constant: they lie between neighbouring values that the quantity takes on a sample of the images of the level, each at the simplest number of its gap in the sense of \citet{conway1976numbers}, the integer nearest to $0$ if the gap contains one and otherwise the dyadic rational with the smallest denominator.
Every point of a gap divides the data in the same way, and the simplest has the shortest description and is the easiest to read.
A comparison that started at $0$ would favour definitions whose values include $0$; zero is a constant without a theoretical reason.

\paragraph{One comparison, a subset of the scale of its quantity.}
The thresholds of a quantity cut its line into cells, and the cell of a value $v$ is the number of thresholds not above $v$, so that a value on a threshold belongs to the cell above it.
The cells partition the line, and the learned, the read and the exported condition agree on every value, not only on the values of the training data.
For each position and quantity the rule has a single condition, ``the value lies in $A$'', where $A$ is a fuzzy subset of the cells with one learned membership per cell.
Its degree is the membership of the cell of the value, and it is read as true when that membership is at least $\tfrac12$.
The comparisons $\geq$, $\leq$ and ``about'' and their negations are all such subsets, namely an upper segment, a lower segment, an interval and their complements, and they are no longer different kinds of comparison; the condition has no negation of its own, since the complement of a subset is another subset.
The shape of the subset is free, and its simplicity is enforced by the code length, which counts its boundaries: a cut at one threshold in one direction is one condition in the body's dictionary and reference set (\cref{sec:glearn}), so that a bound costs one cut, an interval two and a hole two, while the subset of every outcome and the empty subset cost nothing (when a ``no value'' cell is present, separating numeric values from ``no value'' counts as one cut).
A cell on which no value of the data falls is constrained by the code length alone and levels with its neighbours, and a hole is kept only when the data term saves more than its two cuts, so that simple properties are convex~\citep{zadeh1965fuzzy,gardenfors2000conceptual}.
While a level is learned, the cut at each threshold in each direction is a condition whose presence is its gate times the positive part of the difference between the memberships of the two cells, which is the total variation split by direction and equals the number of cuts when the memberships are $0$ or $1$.
When an ordinal scale comparison reads a differentiable quantity $x$ derived from a live lower slot (specifically a live slot's \texttt{share} or \texttt{count}) during continuous training, evaluating the hard cell lookup directly on the soft value leaks sub-cut background activations across strict boundaries (for instance $x>0$) while yielding zero derivative $\partial\text{cell}/\partial x\equiv 0$ into the live slot, allowing regularisation to drift the cell logits $L_c$ of an emerged slot's own ordinal comparisons across zero (moving cell memberships $\sigma(L_c)$ across the $\tfrac12$ cut and collapsing the slot).
To keep soft training aligned with the discrete cut without breaking gradient flow, we route cell lookup in the forward pass through the live slot's discrete read value $x_{\mathrm{now}}$ at the cut $\tfrac12$ (gathering the cell's soft membership $v_c=\sigma(L_c)$) and attach a per-element, resolution- and batch-invariant smooth straight-through estimator (STE) surrogate in the backward pass: at the strict positivity cut ($x>0$) the step uses per-element detached scale $\max(x_+,10^{-6})$ so $\partial/\partial\log x$ is $O(1)$, and at finite thresholds $c_t$ it uses half the nearest distinct finite threshold gap (fallback $\max(|c_t|,1)$), contracted against detached cell jumps $\Delta v_t=v_{t+1}-v_t$ with exact zero gradient on non-finite/\texttt{NaN} entries.
This hard-cut forward routing acts strictly at the live-slot-to-ordinal-cell boundary so the selected cell matches read mode, while keeping the enclosing conjunction in the smooth product $\TP$ during learning and switching to the ordinal sum $\TO$ during reading (\cref{sec:read}); read mode and frozen quantities are unaffected (and frozen CUDA paths remain single-kernel fused with zero host synchronisation).
A quantity that has no value on an individual, such as the ratio of two aggregates of a kind of part that is absent, makes every comparison false and its negation true, as in the two scopes of a description~\citep{russell1905denoting}; when the data contain such individuals, the scale has one more cell, ``no value'', which the subset may or may not contain, and its code is the least number of boundaries over the placements of this cell.
The side of $\tfrac12$ on which each cell lies belongs to the structure and is frozen when the structure is decided; the distance from $\tfrac12$ affects only the relaxation and continues to be learned.
The start keeps one candidate per threshold, each a subset of the scale (\cref{sec:gstart}), and after the start the conditions on one quantity that are on are intersected into the single condition, with the highest of their gates.
The structure is decided on a view of the rule in which each comparison is split into the constraints it imposes, a lower bound, an upper bound and one constraint for each hole, which are removed and added like any other candidate and intersected afterwards; two writings that differ only in their thresholds are thereby different candidates.
A subset is exported with the existing nesting of the language: a lower bound as ``$\geq t$'', an upper bound as ``$<t$'', an interval as ``at least 2 of'' its two bounds and several intervals as ``at least 1 of'' them.
A quantity of two individuals (inside a quantifier body or relational concept) is exported in the same way as a single literal using the same ``at least $r$'' nesting over the relation's bounds, judged on each witness before the existential maximum is taken; expanding several intervals into several forms or negated quantifiers would preserve judgement faithfulness at the cut while breaking degree faithfulness whenever two witnesses fall in different intervals, since the single quantifier takes their maximum whereas separate forms combine them with $S_{\mathrm{O}}$.
The number $r$ of ``at least $r$'' is learned as a distribution over its values and read as its most likely value.

\paragraph{Proportions at the logical points.}
A quantity in $[0,1]$ that is a proportion (a share of a region, of points or of pairs) is compared only with the three points at which the proportional quantifiers of natural language are defined: \emph{some} ($>0$), \emph{most} ($\geq\tfrac12$) and \emph{all} ($=1$)~\citep{barwise1981quantifiers}.
None of the three is a constant: $0$ and $1$ are the ends of the interval, and $\tfrac12$ is the fixed point of the negation, the cut itself.

The choice was made among four alternatives, compared on two criteria: whether a constant is borrowed from outside the theory, and how much of the absolute size of an individual a proportion can carry.
On a finite grid a proportion carries the size of an individual at the order $1/n$: the end of a segment of $n$ pixels is $1/n$ of it and its links are $(n-1)/n$ of it, so that a threshold placed between such values reads the length of the segment, which G6 excludes.
\begin{enumerate}[label=(\roman*),leftmargin=*,itemsep=1pt,topsep=2pt]
\item A division into tenths, as in ``seven tenths'' in everyday speech, borrows a convention of language, the constant 10, and bounds the residual dependence on size to about ten pixels.
\item Repeated halving, in which each gap of the data is given its simplest dyadic point (the one reached by the fewest halvings), borrows no constant and yields readable thresholds such as $\tfrac12$ or $\tfrac34$; but its thresholds become as fine as the data, and the dependence on size returns in full.
\item Repeated halving to a fixed depth $d$ bounds the dependence to about $2^d$ pixels and borrows the constant $d$.
\item The logical points are the first step of the halving. They borrow no constant and bound the dependence to one or two pixels, the grain of the grid itself.
\end{enumerate}
Only the last alternative satisfies both criteria, and it is the one we use.
Its cost is a coarse grain: a rule cannot say ``a quarter'' or ``seven tenths''.
The tenths had a computational cost as well: at $L_1$, they raised the number of candidates of each rule from 71 to 271 and made the start four to thirty times slower, without changing any definition that the start produced, because the proportions there take only the values 0 and 1.

In the start, where every threshold is a candidate of its own (\cref{sec:gstart}), the points that split the values of a quantity on the sample in the same way are listed once, at the point nearest to the middle of their gap, and a point that splits nothing is not listed.
Each listed point stands, in the code length, for the points it replaces, so that a condition is still named among all the candidates of the language (\cref{sec:glearn}).

\paragraph{Dyadic halving scale for geometric relative quantities.}
While bounded proportions in $[0,1]$ remain fixed at the three constant-free logical points above, unbounded continuous geometric relative quantities---normalised distance ($\mathrm{dist}$), signed normalised offsets ($\Delta y$, $\Delta x$) and log-ratios of spans ($\mathrm{ratio}_y$, $\mathrm{ratio}_x$, and own aggregate $\mathrm{ratio}$), each already normalised by the mean of individual spans/box diagonals or by the enclosing whole's span/box diagonal as defined in \cref{sec:glanguage}---cannot be reduced to three points, because geometric definitions require intermediate distinctions such as $0.5$ or $\leq 1$ versus $>1$.
At whole-scene scales, however, collecting every raw floating-point value from the data under data-driven thresholds causes severe column inflation: on the 300 identity images of $L_7$ (one-based Level~8, $64\times64$ carrier), $\mathrm{dist}$ (5{,}645 thresholds, 22{,}574 columns), $\Delta y$ (700 thresholds, 4{,}192 columns) and $\Delta x$ (624 thresholds, 3{,}736 columns) together accounted for $30{,}502 / 33{,}370 = 91.4\%$ of all nested candidate columns.
We therefore introduce an optional level-agnostic dyadic halving scale (integer depth $d\in[0,16]$; off by default so prior configurations are unchanged, and enabled uniformly across any level where set, with $d=3$ first evaluated at $L_7$):
\begin{itemize}[leftmargin=*,itemsep=1pt,topsep=2pt]
\item $\mathrm{dist}$ uses the uniform dyadic grid $k/2^d$ on $[0,1]$ with a strict logical cut separating $=0$ from $>0$, and, whenever the data exceed $1$, a strict cut separating $\leq 1$ from $>1$ followed by exterior doubling $2,4,8,\dots$ up to the data maximum;
\item $\Delta y$ and $\Delta x$ use the symmetric grid $\pm k/2^d$ on $[-1,1]$ with strict logical cuts at $-1$, $0$ and $+1$, plus symmetric exterior doubling $\pm 2, \pm 4, \dots$ when the data exceed $[-1,1]$;
\item $\mathrm{ratio}_y$, $\mathrm{ratio}_x$ and own $\mathrm{ratio}$ use the uniform log-space doubling/halving grid $k\ln 2$ (independent of $d$, corresponding to length ratios $\dots,\tfrac14,\tfrac12,1,2,4,\dots$) with strict cuts at $0$ separating $<0$, $=0$ and $>0$, extending in integer multiples of $\ln 2$ to cover the data range.
\end{itemize}
All threshold tables and comparison lookups remain in \texttt{float64} (even under \texttt{float32} training) so strict inequality cuts remain exact; a geometric quantity whose finite values all fall in a single dyadic cell generates no comparison, preserving identical candidate counts between starts and ordinal learning.
The depth $d$ is explicitly marked as a \emph{language-resolution constant}: it operates on dimensionless normalised coordinates (\cref{sec:glanguage}) rather than raw pixel counts, yet it is a language-space change rather than a pure-compute optimisation.
Its expressivity cost is that single-threshold splits finer than $1/2^d$ within $[0,1]$ (for $\mathrm{dist}$) or $[-1,1]$ (for $\Delta y,\Delta x$), splits falling strictly between consecutive powers of two outside those intervals (beyond the strict cuts at $0$ and $\pm 1$), or splits finer than $\ln 2$ on log-ratios (beyond the strict cut at $0$) are excluded; its theoretical alternative is MDL-guided adaptive dyadic refinement starting from $d=1$ (noting that purely greedy single-step refinement can stall in local valleys that require two refinement steps to lower the code).
$L_7$ has been completed with $d=3$ (the hierarchical $L_7$ configuration, \cref{sec:gresults}), while uniform re-evaluation across $L_1$--$L_7$ and sensitivity ablations over $d$ remain for future work.

\paragraph{Counts.}
The number of instances of a lower concept $d$ among the parts of $i$ counts the instances of $d$ as read at the cut, and it is admitted only for a concept $d$ whose individuals are regions (G6).
The objects are thereby given by their criterion of identity, the instances are confirmed by the criterion of application, and the number is computed over the confirmed instances only.
For a point concept, the units counted are the connected pieces in which its read points touch (8-adjacency), since a point is not a unit of counting and a piece is (G6).
Whether a lower concept enters through a count or through a share is decided by its dimension in the whole, chosen among the integers from $0$ to the dimension of the measurement as the degree of the shortest polynomial description of the number of its points in the whole against the span of the whole, with $\tfrac12\log N$ per parameter~\citep{rissanen1978mdl} and a per-point quantisation variance floor of $\tfrac{1}{12}$.
A concept of the dimension of the whole enters through shares, which keeps a condition dimensionally homogeneous; a point concept of dimension $0$ enters through the count of its pieces, and a region concept through the count of its instances.
While a slot is still being learned, reading it in these constructions uses differentiable relaxations for training: the connected pieces of a point slot are counted by the expected Euler characteristic computed from $2\times2$ local windows~\citep{gray1971euler} (which equals the piece count on hole-free binary regions, with any hole discrepancy recorded in the relaxation gap), and ratios of aggregates over parts of a live region slot are evaluated by their exact expectation under independent presence of each candidate part, including the joint law when two aggregates read the same slot.

\subsection{Tasks}
\label{sec:gtasks}

A scene task has a single candidate given by the entire measurement carrier, even on a disconnected domain. Its label is per scene. Pure binary tasks use the closed half-cut, graded tasks return a degree, and mutually exclusive tasks use the group decision in \cref{app:prob}.
The task definition reads only lower concepts. A newly proposed lower predicate may receive training signals from its task readers before freezing.

\section{Description Length and Fisher Quantisation}
\label{app:mdl_full}
\subsection{Coding labels conditional on a definition}
Fix the measurement, declaration and current candidate tables. Definition lengths and negative log likelihoods are in nats. Discrete decisions use the specified code lengths, while gradient updates use continuous approximations. See \cref{app:prob} for the distinct scoring paths for continuous binary and multiclass targets.
The data term $L(D\mid H)$ codes the truth given the reading, with one term per individual (a point, a candidate instance, or an image for a task), summed without reweighting positives and negatives, so that it grows with the amount of data while the definition does not.
For per-point truths, each measurement point is thus an observation unit, so the relative weight of point-level and whole-image concepts in the two-part code depends on the resolution of the measurement (\cref{sec:discussion}).
\paragraph{Binary labels and the Fisher grid.} For the symmetric error code, if $e$ out of $n$ binary labels disagree with a prediction, we use
\[
 L_{\rm sym}(n,e)=\ln K+\min_{0\le j<K}\{-e\ln\theta_j-(n-e)\ln(1-\theta_j)\},
 \qquad \theta_j=\sin^2\!\left(\frac{(j+1/2)\pi}{4K}\right),
 \quad K=\lceil\sqrt n\rceil.
\]
The index term $\ln K$ is the cost of reporting the parameter. For $n=0$ the cost is zero.
The grid is uniform in $\arcsin\sqrt\theta$, the parameterisation in which the Fisher information of a Bernoulli rate is constant, so that the precision $1/\sqrt n$ of a parameter~\citep{rissanen1978mdl} holds in the metric of the information; a grid uniform in $\theta$ itself would reach no rate below $1/(4\sqrt n)$, and $n$ individuals without an error would cost about $\sqrt n/4$.
The rate is bounded by $\tfrac12$, since an exception is a minority of the reading; without the bound the code would be symmetric in $\theta$ and $1-\theta$, and a definition and its negation would cost the same while the negation is free.
\paragraph{Graded labels and missing individuals.} A truth that is a degree (whether per point or per image) declares its grid denominator $n$, so that every observation lies on $k/n$ with $k\in\{0,\dots,n\}$ and is coded on that grid even when its value happens to be $0$ or $1$ (truths without a declared grid must be binary).
It is coded by the discrete Laplace distribution $P(k\mid\mu,b)=\exp(-|k/n-\mu|/b)/Z(b,\mu,n)$, the maximum-entropy distribution for a given mean absolute deviation~\citep{jaynes1957maxent}, with scale $\ln b_j=j/\sqrt{N'}$ (where $N'$ is the number of graded observations) optimised exactly over $j\in\mathbb{Z}$ (zigzagged onto positive integers and coded by the $\delta$ code of \citealp{elias1975universal}).
A true instance that no candidate of the concept gives, so that no reading can give it, is paid for too: the number $m$ of such instances by $\delta(m+1)\ln 2$ (where $\delta(\cdot)$ denotes the \citealp{elias1975universal} prefix code length in bits, converted to nats by $\ln 2$ throughout), and each one by its size $s$, $\delta(s)\ln 2$, and its points among the $P$ points of the domain, $\ln\binom{P}{s}$.
\subsection{Pricing the shared dictionary}
The definition term $L(H)$ is a code of sets (in nats): a body is a set of distinct conditions, and its dictionary is a subset of the candidates.
Each kind of body (the own conditions of a rule and the nested body of each kind of quantifier) has a dictionary coded by $\delta(|D|+1)\ln 2+\ln\binom{C}{|D|}$ for its $|D|$ entries among $C$ candidates, while the dictionary of criteria of identity pays $\delta(|D_{\mathrm{crit}}|+1)\ln 2+\sum_{\kappa\in D_{\mathrm{crit}}}L_{\mathrm{crit}}(\kappa)$; each body is coded by $\delta(n+1)\ln 2+\ln\binom{|D|}{n}$ for its $n$ distinct dictionary references, with $\ln(m+1)$ more for ``at least $r$'' over its $m$ items (each unscaled literal, each bounded quantity and each quantifier position) and, in a rule, $\delta(\cdot)\ln 2$ of the number of positions of each kind of quantifier it uses; a head pays $\delta(\cdot)\ln 2$ of its number of forms plus one, a slot that has not been formed pays one bit ($\ln 2$~nats), and every form names its criterion of identity in the dictionary of criteria at $\ln|D_{\mathrm{crit}}|$.
A criterion of identity is coded by $L_{\mathrm{crit}}(\kappa)$ according to what it names: each class the logarithm of the number of classes that can be named at the level, each condition of a binding the logarithm of the number of candidates of a condition on two individuals, and each lower relation of a source the logarithm of the number of lower relations; the points, the carrier, ``all'' and ``maximal'' (bare or resolved) and the constructions themselves cost nothing.
The level has one dictionary, so that the dictionary entry of a condition shared by several concepts or forms of the level is paid for once, while each body pays only its subset selection $\ln\binom{|D|}{n}$ within that dictionary; the conditions of the frozen levels below are not counted as paid, since a level reuses a lower definition by naming its concept.
Because an unformed slot emits only its one-bit zero-form flag ($\ln 2$~nats) and never indexes the level dictionary, unformed slots are excluded from the dictionary candidate universe $C$ (matching the lower-bound table construction in criterion search), preserving Kraft prefix decodability without inflating $C$ for formed concepts.
The flat naming code corresponds to a single naming table. The stratified option in \cref{app:hier_full} partitions that table by layer distance.
Both terms are computed from sufficient statistics and added by a correctly rounded sum wherever they are used, on the host and on the device alike, so that equal structures receive equal codes to the last bit.
For the symmetric training path, the data term is relaxed by the degrees of the reading with an exception rate $\theta_c=\tfrac12\sigma(z_c)$ learned with the rule, so that a saturated reading still receives a gradient, and the definition term by the expected number of entries of each dictionary, with the logarithm of the binomial coefficient extended by the log-gamma function (with the discrete Elias $\delta$ and ``at least $r$'' terms omitted and the expected dictionary size detached in the body selection term).
For level comparison, the objective is the data term per image plus $L(H)$ divided by the number of images read.
It has no constant; an alternative balanced cross-entropy objective, computed with $\log(x+\varepsilon)$, $\varepsilon=10^{-4}$, and a penalty per condition, is kept as an ablation.

\section{Witnesses, Near Misses and Slot Invention}
\label{app:induction}
\paragraph{Candidates.}
The candidate conditions of a concept are generated in one way at every level: every construction of \cref{sec:glanguage} for every lower concept, every family (all the concepts of one lower level) and every general relation, each with a gate.
A condition that reads a slot reads it through its soft membership while the slot is learned, so that the gradient reaches the slot.
A slot, a relational slot included, may itself read a free slot of a lower level that is still learned; the forward pass then runs level by level, relational slots before unary ones, and the slots of one level do not read each other (G1).
Every gate starts so that the empty definition reads true of every candidate.
A rule has at first one quantifier slot of each kind, one for each lower relation and sign; during a start, once every slot of a kind has been placed in a body that lowers the objective, another slot of that kind is opened, and a new slot that does not lower it is closed again.
The forms of a concept are opened as a start needs them.
When a relational slot is invented (\cref{sec:glanguage}), every quantifier body of its readers gains its degree as a candidate, and quantifier slots that range over it are opened in the same way.

\subsection{Where a concept starts}
\label{sec:gstart}

Learning by gradient proceeds from the general to the specific: from the empty definition, conditions are added one at a time.
A concept whose conditions are useful only together, such as two nested conditions of one quantifier, each true of the examples and of the contrast alike, offers no first step on this path.
The other path leads from the specific to the general, by abstraction from the examples (G9).
The start of an anchor is computed on a sample of images from its examples (its true instances among its candidates) and its contrast (the other candidates):
\begin{itemize}[leftmargin=*,itemsep=1pt,topsep=2pt]
\item \emph{Its own conditions.} A condition whose subsethood in the examples~\citep{kosko1986entropy} exceeds $\tfrac12$ is characteristic of them, and the characteristic conditions form the most specific description of the examples.
\item \emph{Quantifiers and witnesses.} A witness of an example is an individual in the scope of a quantifier. Every example serves as a seed (with no cap on seed count; identical non-empty initial bodies are generalised once). For each seed body $b$, generalisation iterates monotonically to convergence without a round cap or tolerance: each witness $p$ of an example $x$, with witness degree $\omega_p$ and condition degrees $e_p$, matches $b$ to degree $\mu(p\mid b)=\min(\omega_p,S(b\subseteq e_p))$, example $x$ satisfies condition $i$ to degree $m_x(b)_i=\max_p\min(\mu(p\mid b),e_{p,i})$, and $b$ is updated to its coordinatewise infimum with the weighted share $T(b)_i$ across examples while dropping conditions at or below $\tfrac12$~\citep{plotkin1970lgg}. Over the reals, this monotone sequence converges coordinatewise to a limit (which need not be a fixed point if a coordinate approaches $\tfrac12$ from above and is dropped at the limit), whereas deterministic finite-precision arithmetic terminates in finitely many rounds at an exact fixed point; because each condition takes its own witness maximum, whether a single joint witness supports all retained conditions is settled by the quantifier's actual reading.
\item \emph{Near misses.} The contrast that the description still covers are near misses~\citep{winston1970learning}, and the same construction on them gives negated quantifiers. Each quantifier is tried in both of its scopes, ``some $b$ is $B$ and not $L$'' and ``no $b$ is $B$ and $L$''.
\item \emph{The shortest definition.} A named start preference (\texttt{start\_cover}, passed as \texttt{cover\_half}) requires the description to cover at least half of the examples (matching the cut $\tfrac12$; an ablation removes this constraint); operationally, whenever \texttt{cover\_half=True} returns the empty definition on a non-empty positive set (e.g.\ when examples split across multiple minority pathways), the start retries once with \texttt{cover\_half=False} under the exact same two-part MDL objective and adopts the result only if it is non-empty and strictly improves on the empty definition. From the most specific description, conditions are removed one at a time by the objective, a removal that changes nothing being taken only when no removal lowers it; the whole description is pruned again at the end, because a later part can make an earlier condition unnecessary.
Writings that are equivalent on the data can differ in length, as a comparison made colour by colour and a single condition of sameness do, and both ties and early reading-changing removals that do not immediately raise the total can steer greedy pruning into a longer local optimum.
Every greedy removal, in both starts and structure decisions, is therefore followed by an exchange check: every removed condition is put back one at a time and held while the others are removed again, and the result is taken when it is strictly shorter, until no condition put back gives a shorter description (in starts, ties are tried first in drop order followed by reading-changing removals in start order, each restored together with any nested conditions dropped along with it; in structure decisions, dropped candidates are tried in drop order, and whenever a swap is accepted the drop-and-add search continues from the swapped structure).
This guarantees that no single removed condition, if restored and held, leads to a strictly shorter description; it does not guarantee the shortest of all writings.
The quantifiers enter the description in two orders, all positive slots of a kind before the negated quantifiers, and each kind once, positive and negated, before any slot is opened again; the shorter description is kept, the first when the two are equal.
\item \emph{Analogy.} The definitions of the concepts already formed whose individuals are of the same kind are mapped onto the candidates of the concept, together with local modifications (a comparison moved to the neighbouring value, a condition negated), as starts in their own right~\citep{gentner1983structure}. A definition that needs more quantifiers of a kind than the rule has slots for opens the slots it needs, as the scope duals of a description do.
The scope dual of every analogical start is a candidate as well.
\item \emph{Several kinds of example.} When the examples fall into several kinds, a form is started on the examples that the forms before it leave uncovered, weighted by the degree to which they are uncovered, and is kept only if the objective falls. Operationally, whenever standard form construction stalls---returning the empty definition at the first form, or failing to lower the objective on a subsequent form while fewer than four forms exist and at least $5\%$ of positive weight remains uncovered---a minority-seeding fallback selects up to three equivalence-class representative own literals with positive coverage in $[0.05,0.65]$ and positive-versus-contrast separation $(S_{\mathrm{pos}}-S_{\mathrm{neg}})>0.05$ ranked by $(S_{\mathrm{pos}}-S_{\mathrm{neg}})\sqrt{S_{\mathrm{pos}}}$, runs start construction on each coherent positive sub-cluster, and adjudicates every candidate strictly by the exact full-dataset two-part MDL objective of the union of forms, adopting a seeded form only when it strictly lowers the total (standard uncapped form addition continues unchanged whenever standard construction succeeds). The atoms of the forms' extensions (for each set of forms, the part that lies in exactly those forms) give, in addition, a general form of what every kind has.
\end{itemize}
The description, the analogies and the empty definition are compared by the same objective, on images other than those the description was made from~\citep{dawid1984present,cohen1995fast}.
A start only proposes.
A change is accepted only on the same observation and by the same discrete code of the level, the data term of the anchors it changes and the definition term of every head, so that what it shares with the other definitions of the level is counted: the start of each criterion of identity is taken as the lowest of its alternatives, the start in full, the start without its invention, and each of these with its first form alone (a candidate that does not read the invention is judged without it); the criteria are compared by this code, and the start is taken only when it is strictly lower than the anchor before it.
The objective of the start itself, in which a form has a dictionary of its own, serves only to propose.
Besides the criteria that tie at the first step, every criterion that the search for the criterion of identity visited (itself bounded by a node budget and reporting whether the search completed) is a candidate, tried in the order in which the search ranks them and only when a lower bound of its total is below the best total so far: the code of the true instances that neither it nor the criteria of the later steps can give, which no application pays less than; for anchors with binary per-point truths, the binary data code of the minimum errors unavoidable by any application over those criteria (on each image the candidate individuals partition the points into atoms covered by the same individuals, all points of an atom receiving the same reading and judgement, so at least the smaller of the true and false counts in each atom plus every uncovered true point must be misjudged); plus the part of the code of the other heads that no head of the anchor can lower.
The bound holds for every head of the criterion, its forms and their applications, so that the pruning is exact (for instance, pruning the carrier criterion on per-point anchors).
A heterologous candidate criterion that yields zero positive examples (\texttt{examples}$=0$, outputting constant zero) is excluded from competing against valid positive-example criteria and from tightening branch-and-bound pruning upper bounds (preventing class-imbalance constant-zero scores below $\ln 2$ from overriding or pruning valid criteria), serving only as a fallback when every candidate criterion has zero examples.
These samples grow by windowing~\citep{quinlan1986induction,furnkranz1998integrative}: the definition of a start is read on all the training images, the images on which an anchor reads some individual differently from its truth are added to its window, alternately to the part from which descriptions are made and to the part on which they are selected, and the start is made again from the same rule until the objective of the level on all the training images no longer decreases, the lowest start being kept.
After learning, the images that the learned definitions read wrongly are added again, and the level is started and learned anew, which is kept only if its objective decreases.
The starts of a level do not depend on the order of its anchors: they are made in rounds, each anchor starting from what the others had formed in the round before, including their starts as sources of analogy (G11).
A round is taken only when the code of the level on the sample of the starts, with the holding of the slots negotiated as below, is strictly lower than that of the round before; otherwise the round before stands and the rounds end, a round that changes nothing ending them as well.
No bound on their number is needed: only finitely many hypotheses have a code below a given length, so that a code that falls strictly in every round cannot fall forever.
What a round changes, and what an anchor has seen before, are compared by the definitions as read: by the starts of the anchors and the definitions of the slots kept.
A concept is its definition, and the parameters that are not read, such as those of a condition that is off or of a form or a quantifier opened during a start and closed again, do not distinguish one start from another.
Comparing the parameters themselves, the alternative we used first, is stricter than this criterion: on the third level of our data it counted as a change a round in which every start was the same definition as in the round before, and so took one round more.
An anchor's own start of the round before is one of its sources of analogy, and it is compared together with the inventions it read: a slot that the anchor invented and that this start reads is formed for it again, with its definition, and stays if the start is the lower again.
Without this, a start that depends on the anchor's own invention could not be reproduced in the next round, since an anchor's own invention is otherwise made anew in every round, and a start could become worse from one round to the next, contrary to the rule that a start changes only for a lower one.
Between rounds the holding of slots is negotiated: a slot that some start reads keeps its definition, even when its inventor invents again on it in the same round, in which case the new invention is another concept and takes a free slot, as the second of two inventions on one slot does; slots are merged into one concept when matched either by provable canonical equivalence ($\operatorname{canon}(\operatorname{red}(s))$) or by our operational finite-world counterfactual check (agreeing on the sample with zero counterexamples and a positive witness on probed counterfactual worlds, screening for accidental finite-sample co-extension)---and one of them is kept and read; a slot that no start reads is released.
A slot is read by a start that names it in its definition or reads it through another slot, since a slot may read the free slots of the levels below.
When two inventions of a round meet on one slot and no slot of their level is free, the slot goes to the start that loses more without it, and the other anchor falls back, for that round, to its lowest start that reads no invention, provided that every slot this start reads is still kept as it read it, and otherwise to the anchor before its start; it starts again in the next round.
When slots of one concept are joined, every reader of the others, starts and slots alike, is made to read the one kept; a slot whose readers cannot all be moved, or whose slot reader would no longer lie above the slot it reads, keeps its own name.

\subsection{Emergence: slots}
\label{sec:gslots}

The slots of a level are declared by the data (\cref{sec:gsetting}); in addition, the declaration gives every learned level $L_\ell$ ($\ell\geq 1$, one-based level $K=\ell+1$) a budget of $2(\ell+1)$ generic slots, which differ from the declared ones only in that no concept is expected of them. A shortage of slots is a matter of resources, not of the theory, and it is checked in every run.
Slots are indistinguishable and interchangeable: the name of a declared slot is only an expectation used in the evaluation, and when slots are short, the candidate concepts are kept by their use and none is merged.
A slot of a level is learned together with the level above it, through the conditions of its anchors that read it, and it is \emph{recruited} when a definition that is frozen reads it; it is then frozen with that definition and is, from then on, a concept like any other (G10).
A slot is also invented during the start: when the description of a reader still covers near misses that its own candidate conditions cannot separate from its examples, and the difference lies in a witness, the examples' witnesses become the examples of a new concept in a free slot and the near misses' witnesses its contrast.
They are taken as multiple instances~\citep{dietterich1997multiple}: the witnesses of an example that satisfy the body form a bag of which at least one is the new concept, and every such witness of a near miss is not.
A witness that is certainly not the concept is removed from every bag, and the one left alone in a bag is the concept too; this unit propagation reaches its fixed point in one pass, since what is removed does not change, and a witness that falls on both sides is undecided and left out.
An individual asks something of the slot only where the rest of its form holds of it, that is, where the form holds with the quantifier read as true: when another condition of the form is false, no reading of the slot changes the reading of the individual.
A negated quantifier $\neg\exists y\,[B(x,y)\wedge s(y)]$ is treated by the dual, since adding ``$y$ is $s$'' makes it true of more individuals and so repairs misses: an individual for which it must stay false has a bag of which at least one witness is $s$, an individual for which it must become true has no witness that is $s$, an empty bag makes it true whatever $s$ is, and graded answers enter as $1-t$.
A witness may be any individual: a neighbour of a point, a point of a region, a touching region, a part, the second individual of a lower relation, or one of the two parts of a two-part quantifier; every form of the reader is tried on the examples that its other forms leave uncovered, and graded answers are used by their degrees.
The criterion of identity of the slot is given by its invention, a criterion of points for point witnesses and, for regions, the criteria of the lower concepts as candidates, each started from the examples and compared by the same objective, the code of the criterion included; the slot starts from them as an anchor would, the reader's quantifier gains the condition ``$b$ is the slot'', and the invention is kept only if it lowers the objective.
A try that does not pay for its reader alone is kept as a proposal.
When readers of one round propose definitions matched either by canonical equivalence ($\operatorname{canon}(\operatorname{red}(s))$) or by the operational finite-world counterfactual check (same criterion, agreeing on the sample with zero counterexamples and a positive witness on probed counterfactual worlds), and every slot the proposals read is still kept as their readers saw it, the concept is formed once in a free slot and read by all of them where each tried it, and it is kept when the code of the level is lower, the definition being paid for once: a slot that costs 5 and saves each of two readers 3 is formed in this way, although neither reader would form it alone.
After the decision of a level, every formed slot is reported with its definition and the concepts (anchors and slots) that read it, by name or through other slots; for every formed unary slot, the report also gives its necessity, the code of the level with the slot taken away (every condition of its readers that names it turned off, removed from the anchors' candidates, and the anchors that read it deciding their structures again while slot readers keep those conditions off) less the code as decided.
A slot also takes the residual of a reader as its truth.
Once a level has been learned, the reading of each anchor is frozen into a concept of the program, and in each round one target is chosen among the readers, the criteria of their forms and the two kinds of residual, false acceptances and false rejections: the one whose repair lowers the objective of the level most.
A single slot fits that target, through ``is the reading and not the slot'' for false acceptances and ``is the reading or the slot'' for false rejections; if it takes shape, the level is learned again with it, and the round is kept only if the slot is recruited and the objective of the level decreases.
To preserve lower-triangular level well-formedness (G1), a residual slot that adopts its reader's criterion $\kappa$ is placed only at a level strictly above the criterion's dependency level and strictly below the reader, $\operatorname{dep}(\kappa)<\ell(s)<\ell(r)$; in fixed-level runs, if no legal level exists, no slot is placed and a diagnostic records that an intermediate level would be required, whereas under autonomous level insertion (\cref{app:auto_full}) a new slot-only column is inserted tentatively at $\ell(r)$ and retained only if recruited with a strictly lower level objective.
Targets are taken one at a time, since slots that start alike under a symmetric model and a deterministic learning would learn the same concept; what distinguishes them is the defect each of them repairs.

\section{Gradient Training, Discrete Decisions and Revision}
\label{app:optim}
\subsection{From soft gates to discrete candidates}
For a logit $z$ let $g=\sigma(z)$ and $\hat g=\mathbf 1[z\geq 0]$. Initially the conjunction uses $\prod_j \varphi_j^{g_j}$. As mixing advances, $\lambda$ increases from zero to one. A forward gate equals
\[
 g+\lambda\operatorname{stopgrad}(\hat g-g).
\]
The detached term contributes its numerical value in the forward pass. In differentiation the surrogate passes the gradient through $g$. This produces a proposal for discrete evaluation. Within a new conjunction of $n>0$ candidate conditions, an inactive gate starts near zero with $\sigma(z)=\ln 2/(n|\ln\epsilon|)$, using the numerical log floor $\epsilon=10^{-12}$. Thus the product of even $n$ floor values starts at the half-cut. A successful witness start raises the chosen gates before optimisation.

\subsection{Search and stopping}
\paragraph{Schedule.}
Logical forms train with product conjunctions and, in pure mode, the probabilistic sum. Weighted and competitive readouts use \cref{app:prob}.
At decision time we evaluate deletions against the discrete MDL score \citep{rissanen1978mdl}. Remove the condition with the largest cost decrease, allowing a tie with the incumbent. Restore a removed condition if it strictly improves the score. Continue until neither step is possible.
Search from both the current reading and the configuration containing all candidates. Keep the less costly final structure, favouring the latter start in a tie.
The candidate pool may contain contradictory descriptions. Starting with all of them can produce a rule that fails everywhere and cannot improve by a single deletion. Starting with the current reading preserves an attainable solution.
Candidates include gates active during mixing, alternatives proposed at the start and previously read subsets of each scale. The initial comparison uses a sample and the decision evaluates the alternatives on all training images.
Every greedy removal is followed by the exchange check of \cref{sec:gstart}.
The usual schedule decides anchors first, then slots through their readers. In residual repair rounds the proposed slot is considered first with its reader connected, so the reader can compare a formed predicate with the existing program.
Independent anchors share the dictionary cost. Competitive targets additionally share a group likelihood. We reconsider affected choices after each accepted change.
At each round compare the proposals for all anchors under the same current program. Accept only the best step under lexicographic order by code length and condition count, breaking exact ties in declaration order.
Rounds stop when no proposed update improves this ordering.
The neighbourhood depends on the candidates and the greedy search. Two anchors might jointly benefit from a condition costing $c$ that saves $0.6c$ per anchor, even when neither can profit from adding it alone.
Neither the best possible subset of one body nor a global optimum over a level is guaranteed.
After the decision only the comparisons are learned, and the epoch is chosen on the validation images by the objective as read.

\paragraph{Revision within a level.}
If a slot changes, revisit the anchors that read it. If an anchor changes, reconsider the slots it proposed. These revisions require a strict decrease in the objective.
With a fixed finite candidate pool, strictly decreasing code lengths imply termination at a fixed point of this revision procedure.

\section{Abstraction, Stratified Coding and Level Discovery}
\subsection{Hierarchical abstraction, stratified coding and local emergence}
\label{app:hier_full}

Lower-triangular visibility (G1) guarantees that a level may reference any concept in the levels below it.
In what follows (as in \cref{app:auto_full}), we index levels 0-based so that level~$0$ is the measured base (corresponding to 1-based Level~1 of the fixed declaration, with learned Levels~2--8 corresponding to 0-based indices $1,\dots,7$); all layer distances are index differences and are therefore invariant to the origin.
In deep hierarchies, a \emph{flat} realisation of lower-triangular visibility creates an inverted pyramid that contradicts the principle that higher-level reasoning should operate over more abstract, simpler wholes.
Specifically, preliminary $L_7$ (one-based Level~8) diagnostics on the whole-scene carrier ($64\times64$) exposed three structural pathologies of the flat baseline:
(a)~even after dyadic geometric discretisation ($d=3$) reduced the nested candidate pool from $33{,}370$ columns to $>3{,}030$ flat nested naming-table entries ($I=1{,}194$ active nested items), ranging \texttt{exists2("all","all")} over all $4{,}096$ measured pixels plus absorbed lower parts still produced $1{,}221{,}418$ initial witness bodies across the 64-image start sample for \texttt{has\_tree};
(b)~placing every concept-referencing condition from levels~$0,\dots,A-1$ into one flat naming table $T_k$ (of size $C_k$) inflates the dictionary with depth: at $L_7$ under dyadic discretisation ($d=3$), \texttt{has\_tree} accumulated $4{,}486$ own items ahead of \texttt{exists2} alongside $>3{,}030$ flat nested naming-table entries, so even a three-condition \texttt{exists2} start rule paid $0.707$~nats/image of flat model code against $0.223$~nats/image of data loss ($0.930$~nats/image total) on the 64-image start sample, while every reference to an adjacent high-level concept paid the full multi-layer flat table price; and
(c)~starting \texttt{exists2} copies hundreds of lower-level attributes across all layers into each witness body at once, leaving $1{,}075{,}995$ distinct witness bodies (mean length $593.8$ conditions; in a 256-body pruning diagnostic, a median of $580/594$ or $97.6\%$ of pruning steps were zero-loss-change ties) before attempting to compose local touching parts into an emergent intermediate individual.

We address these three pathologies through three complementary mechanisms controlled by four independently toggleable, level-agnostic configuration switches. These switches contain no level numbers, concept names or channel indices, and apply uniformly to any level of any depth-$N$ chain when enabled.
All four switches respect G1--G11 as architectural constraints (while explicitly noting below how strict maximal-unit quantifier abstraction narrows the existential individual pool relative to flat ``all'', and where greedy zero-residual early stopping and Phase~2/3 separation trade exhaustive global MDL search for tractable nearest-level abstraction).
All four switches are jointly enabled in the completed $L_7$ hierarchical run (\cref{sec:gresults}).

\paragraph{(1) Maximal-individual horizon and progressive drill-down.}
Under the progressive level horizon, let $\mathcal R$ contain the eligible lower region concepts, excluding points, relations and rejected inactive definitions. Form $U$ by deduplicating their active individuals with $w_x\geq\tfrac12$ and $0<|R_x|<|\Omega|$. Excluding the full carrier prevents a scene-level concept from absorbing all local objects.
Exact extent inclusion defines the following strict order on $U$. The looser half-share part test in \cref{app:lang_full} is not transitive and does not enter this order.
\begin{equation}
\begin{split}
y \subsetneq x &\;\iff\; (R_y \subseteq R_x) \land (|R_y| < |R_x|) \\
&\;\iff\; S(R_y \subseteq R_x)=1 \land |R_y| < |R_x|.
\end{split}
\label{eq:strict-inc}
\end{equation}
The \emph{maximal individuals} of the scene are the maximal elements of $(U,\subseteq)$:
\begin{equation}
\operatorname{Max}(U) \;=\; \bigl\{\, y \in U \;\big|\; \neg\exists x \in U,\; R_y \subsetneq R_x \,\bigr\}.
\label{eq:maximal}
\end{equation}
For any finite non-empty $U$, $\operatorname{Max}(U)$ is non-empty, equal-extent individuals are already deduplicated and never absorb one another, and every absorbed individual $y\in U\setminus\operatorname{Max}(U)$ lies strictly inside at least one maximal whole.
As higher-level wholes are learned and frozen (or emerge in slots), they automatically absorb their constituent parts out of $\operatorname{Max}(U)$ without any level or concept hardcoding.
When no region concept is declared/frozen below a level ($\mathcal{R}=\emptyset$), quantifier heads fall back at construction time to ``all'' (measured points); conversely, when $\mathcal{R}\neq\emptyset$ but a particular scene happens to contain no active region instances ($U=\emptyset$), $\operatorname{Max}(\emptyset)=\emptyset$ and the quantifier domain is simply empty on that scene (no silent fallback to ``all'').
In the language, ``maximal'' is restricted exclusively to existential quantifier domains (part, touch, relational \texttt{exists(("rel",\allowbreak r),\allowbreak "maximal",\allowbreak ...)} and two-part \texttt{exists2}) and to criteria of identity (\texttt{same}, \texttt{chain}, \texttt{step}, with identical pixel-mask deduplication across concepts), never as the domain of a count or share; for relational quantifiers, default head slots keep the partner sort ``all'' over the pairs of relation~$r$, while explicit relational ``maximal'' domains are supported across the language and engines (raising an unsupported-mode error if live region slots are active inside a relational ``maximal'' domain).

When live region slots are being learned alongside frozen region concepts, unformed placeholder slots (without an explicit definition and active conditions) are first excluded across all evaluation engines (\texttt{maximal\_ignore}) so they cannot spuriously absorb frozen individuals, while formed live region slots participating in ``maximal'' (bare or resolved) are tracked by reader dependency and recruitment (\texttt{read\_of}) so every absorbing live slot is recruited and frozen bottom-up before upper host heads.
For already-resolved frozen domains \texttt{("maximal",\allowbreak sources)}, live region slots are additionally restricted strictly to \texttt{sources}.
Over the resulting unified formed candidate set restricted to nonempty proper regions $\tilde{U}=U_{\mathrm{frozen}}\cup\tilde{U}_{\mathrm{live}}$ (base weight $w_x=1$ for every active frozen individual in $U_{\mathrm{frozen}}$ and soft membership $w_x\in[0,1]$ for every formed live slot candidate in $\tilde{U}_{\mathrm{live}}$), preserving G7 faithfulness requires separating reading from learning just as for conjunctions:
\begin{itemize}[leftmargin=*,itemsep=1pt,topsep=2pt]
\item \emph{Read mode} cuts live slots at $\tfrac12$ first to form $U_{\mathrm{read}}$ and then computes the exact $\operatorname{Max}(U_{\mathrm{read}})$, matching the frozen language semantics with zero error. Soft absorbed weights are never thresholded directly (otherwise $w_y=0.9$ with strict superset weight $a(y)=0.45$ would yield $0.495<\tfrac12$ and disagree with the exported reading). Criteria of identity using ``maximal'' always execute in read mode.
\item \emph{Learn mode} assigns every individual $y\in\tilde{U}$ (both active frozen individuals, whose non-maximal members have a frozen strict superset with $w_x=1$ and thus drop to $0$, and live candidates) the differentiable soft absorption weight
\begin{equation}
\begin{split}
w_y^{\max} &= w_y \cdot \bigl(1 - a(y)\bigr), \\
a(y) &= \max_{x\in\tilde{U}:\,R_y\subsetneq R_x} w_x,
\end{split}
\label{eq:soft-absorb}
\end{equation}
with $a(y)=0$ when no strict superset exists. Any candidate strictly inside a frozen whole has $a(y)=1$ and $w_y^{\max}=0$; a frozen maximal part inside a live whole smoothly decays to $0$ as the live whole reaches $1$. Thus $w_y^{\max}$ agrees identically with $\operatorname{Max}$ at every $0/1$ corner, is almost everywhere differentiable, and because ``maximal'' appears only in existential quantifiers (which take the idempotent maximum) rather than counts or shares, a live candidate sharing an extent with a frozen individual introduces no double-counting error.
\end{itemize}
In contrast to flat ``all'' scanning, the \emph{progressive level horizon} keeps the quantifier individual pool strictly on maximal units whenever lower region concepts exist ($\mathcal{R}\neq\emptyset$) and opens the \emph{condition dictionary} progressively by layer distance $\Delta\ell(c)=\ell(h)-\ell(c)\geq 1$: denoting the grounded measurement base concepts by $\Lambda_{\mathrm{meas}}=\{c\in\mathrm{lower}(\ell(h)):\operatorname{role}(c)=\mathrm{MEASURED}\}$, the active concept set at horizon bound $t\geq 1$ is $\Lambda^{(t)}=\Lambda_{\mathrm{meas}}\cup\{c\in\mathrm{lower}(\ell(h)):\Delta\ell(c)\leq t\}$ (measurement and language primitives remain always available):
\begin{itemize}[leftmargin=*,itemsep=1pt,topsep=2pt]
\item \emph{Step~1 (nearest abstract horizon + grounded sensory base)}: Start over the nearest non-empty non-measured lower level (skipping empty levels and unformed slots) together with the grounded measurement concepts $\Lambda_{\mathrm{meas}}$, with default quantifier domain ``maximal'' (or ``all'' at base levels where $\mathcal{R}=\emptyset$). Here $\Lambda_{\mathrm{meas}}$ enters only as intrinsic sensory attributes (e.g.\ colour shares) of the top-level maximal units; measured points are \emph{never} returned to the ``maximal'' individual pool. Every grounded measurement concept retains its true maximum stratum distance $\Delta\ell(c)=A_{\mathrm{scope}}-\ell(c)$ in stratified MDL coding below, preserving the stratified distance bias against raw measurement shortcuts rather than granting them adjacent-layer pricing.
\item \emph{Step~2 (zero-residual early stop)}: Evaluate the exact zero-threshold data residual $R(H)>0$ on the start sample (and selection sample if configured): for binary truths, whether any example is missed or any contrast false-alarmed; for degree truths, whether any valid individual differs from its target beyond $10^{-12}$. If $R(H)=0$, no wider horizon can lower the data code on the sample and drill-down stops.
\item \emph{Step~3 (progressive condition drill-down)}: If $R(H)>0$, open the next deeper non-empty non-measured lower level $\Lambda^{(t_{\mathrm{next}})}$ of the condition dictionary (up to all lower levels; collapsing to a single stage when at most one non-measured lower level exists) over the same maximal individual pool, replacing the incumbent only if the full two-part code $L_{\mathrm{data}}(H)+L_{\mathrm{model}}(H)$ decreases strictly.
\item \emph{Strict unit-abstraction invariant (no ``all'' fallback)}: Once lower region concepts exist ($\mathcal{R}\neq\emptyset$), \texttt{part}, \texttt{touch} and two-part \texttt{exists2} existential quantifiers remain strictly on ``maximal'' units across all stages (condition drill-down, local composite emergence and Phase~3 \texttt{exists2}) and never revert to flat ``all'' fragments or \texttt{exists2("all","all")} (lower-relation quantifiers \texttt{exists(("rel",\allowbreak r),\allowbreak "all")} remain scoped by the pairs of their lower relation~$r$, with explicit relational ``maximal'' also supported); only base levels without lower region concepts ($\mathcal{R}=\emptyset$) default to ``all'' measured points.
\end{itemize}
This makes the hypothesis-class boundary explicit: because $\operatorname{Max}(U\cup V)\cap U\subseteq\operatorname{Max}(U)$ coarsens monotonically, host \emph{own conditions} (\texttt{count}, \texttt{share}, \texttt{within}, \texttt{compare}) still read every lower concept stratum, including absorbed sub-parts, through Step~3 drill-down, whereas the existential quantifier individual pool is deliberately narrowed to top-level maximal units (because negated quantifiers are present, the ``maximal'' and ``all'' quantifier concept families are not nested in general).
Higher-order composition of maximal units is handled by local composite slot emergence below, while missing intermediate levels remain explicitly diagnosed by the \texttt{residual\_needs\_level} diagnostic (G1, \cref{sec:gslots}), without reversing individual absorption.
The ablation setting \texttt{"maximal"} enables the maximal-individual unit pool without progressive condition-dictionary drill-down; \texttt{"progressive"} adds nearest-level condition drill-down and zero-residual early stopping over the same maximal unit pool.
Because Step~2 gates drill-down on zero start-sample residual ($R=0$) rather than exhaustive MDL comparison across all horizons, it is a greedy search order that prioritises nearest-level zero-error explanations and does not guarantee discovering a marginally shorter equivalent rule hidden in a deeper stratum (G8).

\paragraph{(2) Stratified MDL dictionary coding.}
Under hierarchical MDL coding, every shared dictionary scope binds a single immutable reference level $A_{\mathrm{scope}}$: within a level's training phase, both level-wide shared scopes (\cref{sec:glearn}) and per-head starts, lower bounds and structure decisions bind $A_{\mathrm{scope}}$ to the target level being learned (standalone single-head scopes bind $A_{\mathrm{scope}}=\ell(h)$; mixing reference levels raises an error).
Consequently, lower-level live slots trained within a level are priced relative to the recruiting target level $A_{\mathrm{scope}}$, so the same slot definition carries a larger stratum distance when recruited by a higher level.
For any candidate key $e$ (an unscaled literal, a scaled-quantity cut or a quantifier), after stripping frozen-domain source lists (\cref{sec:glanguage}) back to bare ``all'' or ``maximal'', let $N(e)$ be the set of lower concept and relation names it mentions.
Its \emph{stratum} (layer distance) is
\begin{equation}
\Delta\ell(e)=\begin{cases}
0, & N(e)=\emptyset,\\
\max_{c\in N(e)}(A_{\mathrm{scope}}-\ell(c)), & N(e)\neq\emptyset.
\end{cases}
\label{eq:stratum}
\end{equation}
Stratum~$0$ contains domain-independent measurement and language primitives that name no concept (e.g.\ \texttt{border}, pure geometric/topological relations such as \texttt{touch}, \texttt{dist}, $\Delta y$, $\Delta x$, and bare/resolved ``all''/``maximal''), whereas conditions naming base-level measured concepts (level~$0$, such as pixel colours) lie at the deepest stratum $s=A_{\mathrm{scope}}$ and conditions naming adjacent-level concepts lie at $s=1$.
By G1, $\Delta\ell(e)\in\{0,1,\dots,A_{\mathrm{scope}}\}$ and every naming table $T_k$ ($k\in\{\mathrm{own}\}\cup\{\text{quantifier kinds}\}$) partitions disjointly and exhaustively into strata $T_k=\bigsqcup_{s=0}^{A_{\mathrm{scope}}} T_{k,s}$ with $C_{k,s}=|T_{k,s}|$ and $\sum_s C_{k,s}=C_k$.

Let $\mathcal{D}_k\subseteq T_k$ be the active dictionary set for table $k$, $d_{k,s}=|\mathcal{D}_k\cap T_{k,s}|$ the number of active dictionary entries in stratum $s$, $D_k=|\mathcal{D}_k|=\sum_s d_{k,s}$ the total dictionary size, and $m_k=|\{s:d_{k,s}>0\}|$ the number of active strata.
The stratified dictionary code (in nats) is
\begin{equation}
\begin{split}
L_{\mathrm{hier}}^{\mathrm{dict}}(k) ={} &\Bigl[\delta(m_k{+}1) + \!\!\sum_{s:\,d_{k,s}>0}\!\!\bigl(s{+}1{+}\delta(d_{k,s})\bigr)\Bigr]\ln 2 \\
&+ \sum_{s:\,d_{k,s}>0}\ln\binom{C_{k,s}}{d_{k,s}}.
\end{split}
\label{eq:hier-mdl}
\end{equation}
Here $s+1$ bits is a fixed unary prefix code for stratum $s\geq 0$ (introducing no dataset-fitted hyperparameters, while encoding a fixed structural preference $P(s)=2^{-(s+1)}$ that halves prior mass per skipped level and satisfies Kraft's inequality $\sum_{s=0}^{A_{\mathrm{scope}}}2^{-(s+1)}<1$ at any finite depth, approaching equality as $A_{\mathrm{scope}}\to\infty$): primitives ($s=0$) pay $1$~bit, the adjacent level ($s=1$) pays $2$~bits, and each additional level skipped costs $+1$~bit.
Given frozen lower levels and $A_{\mathrm{scope}}$, a decoder reconstructs $T_{k,s}$, reads $m_k$ via $\delta(m_k+1)$, and in canonical ascending order $s_1<\dots<s_{m_k}$ reads each stratum's unary distance, count $\delta(d_{k,s_r})$ and subset index $\binom{C_{k,s_r}}{d_{k,s_r}}$, yielding a strictly prefix-free, uniquely decodable code.
When $D_k=0$, $m_k=0$ and \cref{eq:hier-mdl} reduces to $\delta(1)\ln 2=\ln 2$~nats ($1$~bit); body reference codes $\delta(n_b+1)\ln 2+\ln\binom{D_k}{n_b}$ are unchanged.
Unlike the flat code of \cref{sec:glearn}, which prices every concept equally at $\ln C_k$ so referencing an adjacent high-level concept becomes more expensive as lower layers accumulate, the stratified code pays a modest $(s+1)$-bit stratum header to select within the small local table $C_{k,s}$. This shrinks the naming cost of concept-referencing conditions at adjacent strata (while pure geometric primitives remain in stratum~$0$), keeps high-level concept references invariant to the size of distant lower layers, and leaves every lower layer accessible at $+1$~bit per level.
Flat and stratified coding are two selectable instantiations of the two-part MDL objective (\cref{sec:glearn}).

Every companion component shares the same stratification:
(i)~in \texttt{criterion\_code}, each named sort, binding literal and source relation at stratum $s$ pays $(s+1)\ln 2+\ln\max(n_{\cdot,s},1)$, while points, carrier, ``all''/``maximal'' and constructors cost $0$;
(ii)~under level-wide dictionary sharing (\cref{sec:glearn}), each active stratum header and subset selection is paid once per level;
(iii)~at the same fixed $A_{\mathrm{scope}}$, the exact criterion lower bound \texttt{model\_lower} retains the monotone outer header bound $\bigl[\delta(m_k^{\mathrm{out}}+1)+\sum_{s:d_{k,s}^{\mathrm{out}}>0}(s+1+\delta(d_{k,s}^{\mathrm{out}}))\bigr]\ln 2$ (in nats) while setting $\ln\binom{C_{k,s}}{d_{k,s}}\geq 0$, preserving exact pruning;
(iv)~during gradient training, the differentiable soft surrogate replaces discrete counts with soft presence $p_e\in[0,1]$, soft stratum count $\tilde{D}_{k,s}=\sum_{e\in T_{k,s}}p_e$, total soft size $\tilde{D}_k=\sum_s \tilde{D}_{k,s}$, and stratum activation probability $P_{k,s}=1-\prod_{e\in T_{k,s}}(1-p_e)$:
\begin{equation}
\begin{split}
L_{\mathrm{soft,hier}}^{\mathrm{dict}}(k) \;=\; \sum_{s}\Bigl[&P_{k,s}\cdot(s+1)\ln 2 \\
&+\; \tilde{\ell}_{\mathrm{choose}}(C_{k,s},\,\tilde{D}_{k,s})\Bigr],
\end{split}
\label{eq:soft-hier-mdl}
\end{equation}
where $\tilde{\ell}_{\mathrm{choose}}(a,b)=\ln\Gamma(a+1)-\ln\Gamma(b+1)-\ln\Gamma(a-b+1)$, paired with stop-gradient body selection $\tilde{\ell}_{\mathrm{choose}}(\operatorname{sg}(\tilde{D}_k),\mathrm{size}_b)$ (as in the flat surrogate, omitting discrete $\delta$ step terms and strictly forbidden in discrete decisions or pruning); and
(v)~the batched GPU search and decision backend carries per-entry strata and matches the reference Python discrete MDL code bit for bit ($0.00\mathrm{e}{+}00$ maximum difference across all regression tests and the $L_7$ hierarchical run in \cref{sec:gresults}).

\paragraph{(3) Type-first witness coarsening and local composite emergence.}
Two complementary mechanisms, controlled by \texttt{witness\_\allowbreak coarsening} and \texttt{local\_\allowbreak emergence\_\allowbreak first}, curb premature two-part combinatorial search during starts:
\begin{itemize}[leftmargin=*,itemsep=1pt,topsep=2pt]
\item \emph{Type-first witness coarsening} (\texttt{witness\_\allowbreak coarsening="type\_first"}) organises the nested candidate pool $I$ of each two-part quantifier \texttt{exists2} purely by abstract language grammar into four nested grammatical pools $\tilde{I}_0\subseteq\tilde{I}_1\subseteq\tilde{I}_2\subseteq\tilde{I}_3=I$, deduplicated over non-empty strictly expanding steps into $I_0\subsetneq I_1\subsetneq\dots\subsetneq I_k=I$ ($0\leq k\leq 3$):
Tier~0 ($\tilde{I}_0$) contains parameter-free qualitative and exact-degree predicates, namely side concept identities (\texttt{is} on $a,b$), parameter-free built-in relations read directly by degree (e.g.\ \texttt{touch}, \texttt{left}, \texttt{above}, exported with the \texttt{deg} comparison operator) and lower relational concepts (\texttt{relc});
Tier~1 ($\tilde{I}_1$) adds thresholded pairwise geometric relations (excluding \texttt{vs});
Tier~2 ($\tilde{I}_2$) adds unary side shares (\texttt{share} on $a,b$); and
Tier~3 ($\tilde{I}_3=I$) restores the full nested pool including pairwise comparisons (\texttt{vs}).
Witness extraction and pruning run on the coarsest retained tier $I_0$ first, ensuring high-abstraction relational constructions are exposed before numerical or sensory thresholds can fragment seed bodies; if the resulting description attains exact zero residual ($R=0$), finer tiers are never expanded. Otherwise the search advances sequentially through the strictly expanding retained tiers $I_1,\dots,I_k$ (stripping the target quantifier slot from the base active set during multi-tier refinement so its code is never double-counted) and updates the construction-split incumbent only under a strict reduction in full two-part code.
Whenever multi-tier coarsening executes ($|\text{tiers}|>1$), every tier that strictly improves the construction-split objective saves an immutable snapshot $(\mathrm{on},\mathrm{degrees},\mathrm{classes})$ of its incumbent (including pure-grammar Tier~0). Before returning to form selection, these tier snapshots are deduplicated by order-invariant canonical structure key and emitted into the candidate set alongside the final incumbent and alternate-order start. The disjoint selection split \texttt{sel} then adjudicates coarse high-abstraction rules against finer sensory tiers, preventing a small-window sensory shortcut on \texttt{con} from permanently overwriting a generalising pure-grammar rule.
\item \emph{Local composite slot emergence before global \texttt{exists2}} (\texttt{local\_\allowbreak emergence\_\allowbreak first=true}) structures the start of any concept head that carries an \texttt{exists2} quantifier and has free lower unary slots into three phases:
\emph{Phase~1} defers \texttt{exists2} and starts using own conditions, unary quantifiers, analogies and the empty definition, stopping immediately if $R=0$.
\emph{Phase~2}, invoked when $R>0$, first attempts local composite slot invention (for a region or carrier host anchor $h$ possessing a positive part quantifier): descending one representative free lower unary slot $u$ per level from the nearest lower level downward while obeying strict lower-triangular criterion stratification $\operatorname{dep}(\kappa)<\ell(u)<\ell(h)$ (G1; with at least one frozen region concept below $u$, and stopping descent monotonically once a deeper level fails to strictly improve upon an already-improving higher slot), it tests local touching composite criteria $\kappa\in\{(\texttt{"chain"},\allowbreak\texttt{"maximal"},()),\allowbreak\,(\texttt{"step"},\allowbreak\texttt{"maximal"},\allowbreak\texttt{"maximal"},())\}$ attached via a single unary condition \texttt{exists("part",\allowbreak dom,\allowbreak is(u))}.
Multi-instance bag seeding uses exact unit propagation over witness bags whenever at least $\max(2,\lceil N_{\mathrm{pos}}/2\rceil)$ positive bags resolve to singletons. Otherwise, in multi-object scenes, it applies GPU-vectorised, core-group-normalised bag-enrichment scoring over own literals: it retains only the strongest cut per literal core so continuous scales cannot outvote crisp concept literals, weights each core by $p_{\mathrm{bag}}\max(0,p_{\mathrm{bag}}-q_{\mathrm{cand}})(1+\max(0,p_{\mathrm{bag}}-q_{\mathrm{bag}}))$ (where $p_{\mathrm{bag}}$ and $q_{\mathrm{bag}}$ are the fractions of positive and negative bags containing a candidate satisfying the literal, and $q_{\mathrm{cand}}$ is the fraction of unique negative-bag candidates satisfying it), and selects the highest-scoring non-negative candidate in each positive bag (falling back to non-negative positive-bag candidates). Every proposal is judged by the exact multi-instance anchor two-part MDL objective at the shared $A_{\mathrm{scope}}$ (including whole-scene truths). Only if local composite invention forms no slot and $R>0$ still remains does Phase~2 fall back to standard witness invention (\cref{sec:gslots}), rebuilding anchor tapes after any Phase~2 slot invention so the Phase~3 residual gate never reads stale Phase~1 tapes. This mechanism preserves the G1 \texttt{residual\_needs\_level} diagnostic invariant (\cref{sec:gslots}) when no legal intermediate level exists. If Phase~2 achieves $R=0$, global \texttt{exists2} is never invoked.
\emph{Phase~3} unlocks \texttt{exists2} (strictly over the active ``maximal'' unit horizon, with progressive condition-dictionary drill-down and type-first coarsening if enabled, never reverting to flat ``all'') only when $R>0$ persists after Phases~1--2.
Before running Phase~3, the Phase~1--2 incumbent objective (including any formed composite slot's rule and criterion code) is recomputed live on the current world and slot state over the same evaluation sample as Phase~3 (the selection sample when configured, else the construction sample), the concept and slots are atomically restored to their pre-Phase-1 snapshot for an apples-to-apples comparison, and Phase~3 is adopted if and only if its full two-part code is strictly lower than the live incumbent; otherwise the Phase~2 snapshot is atomically restored.
\emph{Scope trade-off}: within a single isolated anchor's start, restoring the pre-Phase-1 snapshot makes Phase~2 and Phase~3 mutually exclusive, so a single anchor cannot simultaneously invent a brand-new composite slot in Phase~2 and reference that same slot inside \texttt{exists2} in Phase~3 of the same round. In multi-anchor levels trained with start rounds (\cref{sec:gstart}), a joint hypothesis such as ``house left of a tree'' is reached across rounds: an existence anchor (\texttt{has\_tree}) forms the local composite slot (\texttt{tree}) in Phase~2 of round~$r$, placing it in the pre-start snapshot of round~$r+1$ where a relational anchor (\texttt{tree\_left\_of\_house}) can pair \texttt{house} and \texttt{tree} via \texttt{exists2} in Phase~3 (or via subsequent residual rounds). Retaining Phase~2 slots directly inside an isolated anchor's Phase~3 remains a straightforward extension.
\end{itemize}

\subsection{Autonomous hierarchy discovery and level insertion}
\label{app:auto_full}

In the fixed-level setting (\cref{sec:gsetting}), the data declaration assigns every anchor to a human-chosen level.
With the same lower-triangular dependency constraint, the learner can instead schedule the anchors from a flat pool and test additional levels under the two-part code in \cref{eq:mdl-core}. The readiness test uses a code increment as its reference scale (\cref{eq:anchor-ref}).
This mechanism is evaluated both in the controlled synthetic ablations below (\cref{tab:gauto,tab:e22_multidepth}) and across the public benchmarks in \cref{sec:gpublic}.

\paragraph{Exact per-anchor MDL diagnostics.}
Given a frozen hierarchy over levels $0,\dots,\ell-1$ (level~0 being the measured base) and a pending anchor $c$ probed independently above it (with scratch probe slots when $\ell\geq 2$), let $L_{\mathrm{data}}(c)$ be its exact read data code on the training split, $L_{\mathrm{perf}}(c)$ the exact zero-error data-code floor on the same observations, $L_{\mathrm{model}}(c)$ the set-code length of $c$ together with any probe slots it recruits, and $L_{\mathrm{null}}(c)$ the exact data code of the trivial null hypothesis determined strictly by the ground truth of $c$ (the majority constant under the binary code for 0/1 point or whole-image truths, the best constant $\mu\in\{0,\tfrac12,1\}$ under the binary-plus-Laplace code for graded truths, and the empty candidate set missing all true instances for instance truths).
From these exact code lengths we define four threshold-free quantities:
the residual data code $R(c)=\max\bigl(0,\,L_{\mathrm{data}}(c)-L_{\mathrm{perf}}(c)\bigr)$,
the net compression gain $G(c)=L_{\mathrm{null}}(c)-\bigl(L_{\mathrm{data}}(c)+L_{\mathrm{model}}(c)\bigr)$,
the nonnegative marginal cost $\Delta_{\mathrm{ref}}(c)$ of adding one distinct entry to the anchor's own condition dictionary,
and the unexplained fraction $u(c)$ of \cref{eq:anchor-ref}.

For the flat dictionary, $C=C_{\mathrm{own}}$ is the size of the naming table and $D=D_{\mathrm{own}}$ counts its distinct active entries. If $C>D$, the ratio $\binom{C}{D+1}/\binom{C}{D}=(C-D)/(D+1)$ gives \cref{eq:anchor-ref}. For a stratified dictionary, let $F(\mathbf d)$ denote the entire dictionary code in \cref{eq:hier-mdl} for the own table with stratum counts $\mathbf d$. We use
\[
 \Delta_{\mathrm{ref}}(c)=
 \min_{s:\,d_s<C_s}\bigl[F(\mathbf d+\mathbf e_s)-F(\mathbf d)\bigr]_+ ,
\]
where $\mathbf e_s$ increments stratum $s$ by one. This includes the change in the number of active strata and the distance and count codes when opening a stratum. For either table, the cost is zero if no entry is available.

We use $\epsilon=10^{-12}$ for numerical comparisons. When $L_{\mathrm{null}}-L_{\mathrm{perf}}\leq\epsilon$, the implementation sets $u(c)=0$ if $R(c)\leq\epsilon$ and $u(c)=1$ otherwise. For a multi-member unit with nonpositive summed null cost, we average its members' $u(c)$ values.

\paragraph{Bottom-up MDL frontier stratification.}
Given only the measured base level and a flat pool of anchor concepts with all human level indices erased, each round with multiple pending units probes every remaining anchor independently on top of the currently frozen levels $0,\dots,\ell-1$ (preserving RNG trajectories across cold, cached and multi-device probes; an instance anchor whose identity search recalls zero true instances short-circuits directly to $R(c)=L_{\mathrm{null}}(c)-L_{\mathrm{perf}}(c)$, $u(c)=1$). A sole remaining unit is selected directly.
An anchor is \emph{MDL-complete} (ready) at level $\ell$ if $G(c)>0$ and $R(c)\leq\Delta_{\mathrm{ref}}(c)$. This compares the current probe's residual to one dictionary increment. Rewriting or sharing several definitions could still give a shorter code. In floating-point arithmetic we allow $\epsilon$ in the residual comparison and in ties for the minimum unexplained score, keeping the positive-gain test strict.
Mutually exclusive groups form indivisible scheduling units. A unit is complete when all its members are complete. If any units are complete, they all settle together. Otherwise we retain units with positive summed gain and settle all ties at the minimum unexplained score. For an individual anchor we use $u(c)$, and for a group $B$ with positive summed null cost we use $\sum_{c\in B} R(c)/\sum_{c\in B} L_{\rm null}(c)$. If no unit has positive gain, all remaining units settle together. Each round removes at least one pending unit.
Each settled level is trained and frozen by the identical general-level procedure (\cref{sec:glearn,sec:gstart,sec:gslots}), with on-demand emergent slots allocated in lower non-measured levels ($1,\dots,\ell-1$) and any unrecruited program-allocated slots pruned afterwards without shifting frozen level indices.
From the exported frozen rules, a purely syntactic dependency graph yields the minimal topological depth $\operatorname{depth}(c)=1+\max_{u\in\operatorname{deps}(c)}\operatorname{depth}(u)$ (depth~$0$ for measured concepts), verifying strict lower-triangular acyclicity (G1). This is the depth of the selected graph. Other learned programs may have a smaller depth, and the order in which anchors settled need not equal their dependency depths.

\paragraph{On-demand intermediate level insertion.}
The learner can try inserting a level when an intermediate predicate has no legal free slot. The initial witness and subsequent residual stages use different triggers.
Lower-triangular column insertion resolves this in two places without altering any frozen level or resolved frozen domain (\cref{sec:glanguage}):
\begin{enumerate}[label=(\roman*),leftmargin=*,itemsep=1pt,topsep=2pt]
\item \emph{Stage-1 witness invention}: if no free unary slot exists at level $\ell-1$ after stage-1 learning and at least one anchor satisfies $R(c)>\Delta_{\mathrm{ref}}(c)$, a new slot-only column is inserted tentatively at index $\ell$, shifting the current reader level to $\ell+1$, and stage-1 learning is re-run on the augmented plan.
\item \emph{Residual rounds}: if a positive-gain residual target with criterion $\kappa$ and $\operatorname{dep}(\kappa)<\ell$ finds no free unary slot satisfying $\operatorname{dep}(\kappa)<\ell(s)<\ell$, a single-slot column is inserted tentatively at index $\ell$ so that $\operatorname{dep}(\kappa)<\ell<\ell+1$ holds strictly.
\end{enumerate}
In both cases, the inserted level is committed if and only if at least one newly allocated slot is recruited by the readers and the full-level two-part MDL objective decreases strictly relative to the uninserted baseline; otherwise the tentative column is discarded and all caches are restored.
Unneeded insertions are thereby rejected automatically by the MDL objective itself.

\section{Continuous Evidence and Probabilistic Readouts}
\label{app:prob}

The pure logical engine evaluates signed tests with the half-cut convention in \cref{sec:read}. The public benchmark configuration also permits graded measurements, calibrated form activations and competitive class scores. These operations serve different targets. We specify them separately to distinguish the continuous training objective, the discrete score used to select structure, and the final readout.

\subsection{Graded measurements and single-rule scores}

An ordinal comparison uses a subset of the observed scale. A continuous degree literal instead reads the share $r_i\in[0,1]$ directly. When the latter survives a local search, its sibling threshold candidates can still enter the discrete decision. Thus the comparison stage can evaluate alternative readings of the same quantity.

For the binary outcome $y_i$, set $N$ to the number of observations and $n_+=\sum_i y_i$. For $a>0$ let $K(a)=\lceil\sqrt{\max(1,\lceil a\rceil)}\rceil$. On the full Bernoulli grid the hazard for index $j$ and resolution $K$ is
\[
 u_j(K)=-2\ln\cos\left(\frac{(j+1/2)\pi}{2K}\right),
 \qquad 0\le j<K,\qquad p_j=1-\exp(-u_j).
\]
Write $\mathcal U_K$ for this finite set of hazards. Its pooled code for $m$ positives among $n>0$ observations is
\[
 G(n,m)=\ln K(n)+\min_{u\in\mathcal U_{K(n)}}
 \{-m\ln(1-e^{-u})+(n-m)u\}.
\]
Here $G(n,m)$ denotes a code length. The single-argument $G(c)$ in \cref{app:auto_full} denotes a compression gain.

\paragraph{Monotone hazard interpolation.}
For the \texttt{fuzzy\_conditional} binary term we keep the endpoints 0 and 1 and partition $(0,1)$ into 16 bins. For an interior reading, $b=1+\lfloor16r_i\rfloor$ and $\tilde r_i=(b-1/2)/16$. Counts of each outcome at the 18 resulting levels suffice for scoring. Put $K_1=K(\sum_i\tilde r_i)$, $K_0=K(N-\sum_i\tilde r_i)$ and
\[
 \eta_i=(1-\tilde r_i)u_0+\tilde r_i u_1,\qquad
 \mathcal N(\eta)=\sum_i\big[-y_i\ln(1-e^{-\eta_i})+(1-y_i)\eta_i\big].
\]
With nonzero support on both sides and strictly larger mean reading for positives than for negatives, compare the pooled and split descriptions:
\begin{equation}
 L_{\rm fcond}=\ln 2+\min\left\{
 G(N,n_+),\ \ln(K_0 K_1)+
 \min_{\substack{u_0\in\mathcal U_{K_0},\,u_1\in\mathcal U_{K_1}\\u_1>u_0}}\mathcal N(\eta)
 \right\}.
\label{eq:fcond}
\end{equation}
If a class is absent, support vanishes or the polarity check fails, only the pooled branch is eligible. For an empty sample the cost is zero. For binary $r_i$, the separate \texttt{conditional} option uses the two pooled grid codes for the predicted groups if the positive-polarity test passes and the split saves code. Additional graded and missed-instance terms, when present, follow \cref{app:mdl_full}.

\paragraph{Distinguishing the scoring conventions.}
A related weighted Krichevsky--Trofimov construction assigns counts $(n_1^+,n_1^-)=(\sum_i r_i y_i,\sum_i r_i(1-y_i))$ to the active cell and uses $1-r_i$ analogously for the inactive cell. The sum of the two terms
\[
 L_{\rm KT}(a,b)=\ln\Gamma(a+b+1)-\ln\Gamma(a+\tfrac12)-\ln\Gamma(b+\tfrac12)+\ln\pi
\]
is invariant to swapping the cells. The polarity restriction in \cref{eq:fcond} breaks that symmetry. The discrete score above must be distinguished from both this two-cell expression and the continuous training surrogate. For example, 16 positive and 16 negative binary labels give the same two-cell cost for exact and reversed predictions, but only the exact prediction is eligible for the split branch. This observation concerns scoring a single binary reading. The following two objectives score whole sets of forms or classes.

\subsection{Noisy-OR for fixed-domain binary anchors}

Let $r_{if}$ be the activation of form $f$ on candidate $i$, whether the concept has one form or several. The eligible domains are measurement points and the whole carrier. For nonnegative hazards $u_0,u_f$, let $\pi_0=1-e^{-u_0}$ and $p_f=1-e^{-u_f}$. Then
\begin{align}
 p_i&=1-\exp\!\left(-u_0-\sum_f u_f r_{if}\right)
      =1-(1-\pi_0)\prod_f(1-p_f)^{r_{if}},\\
 \bar\mu_i&=\frac{1-\exp(-\sum_f u_f r_{if})}{1-\exp(-\sum_f u_f)}\qquad\left(\sum_f u_f>0\right).
\end{align}
When $r_{if}\in\{0,1\}$ each factor $(1-p_f)^{r_{if}}$ equals $1-p_f r_{if}$. The first line calibrates the probability of a positive label. The second is the inter-level activation \texttt{causal\_w}. It removes the background contribution and equals zero if no form fires. If every $u_f=0$, we define $\bar\mu_i=0$ and exclude the rejected predicate from open domains. The field name denotes a model signal. It does not identify a causal effect in the data-generating process.

The background grid has $K(N)$ entries. For a nonempty form the grid has $K_f=K(\sum_i r_{if})$ entries and a separate zero option. The cost of a form coefficient is $\ln2+\mathbf1[u_f>0]\ln K_f$. Empty forms have zero weight. The learner compares the coded fit with a pooled baseline. A continuous solution provides a proposal for quantisation and local discrete refinement. This search need not find the best joint grid point.

\subsection{Competition among mutually exclusive classes}

Suppose a declared group contains $J$ classes. Their scores and normalised predictions are
\[
 h_{ic}=\sum_f u_{cf}r_{icf},\qquad q_{ic}=\frac{\exp h_{ic}}{\sum_{c'=1}^J\exp h_{ic'}}.
\]
There is no free per-class bias or additional temperature in this weighted-form branch. The fit pays $\sum_{c,f}(\ln 2+\mathbf1[u_{cf}>0]\ln K_{cf})$ over nonempty forms with the same support rule as above. In the \texttt{boolean\_or} ablation a single quantised inverse temperature $\beta$ scales the logical class score, $h_{ic}=\beta S_{\rm O}(r_{ic1},\ldots)$, at cost $\ln K_\beta$. In both cases the data and parameter contribution is
\[
 \ln 2+\min\left\{N\ln J,\ -\sum_i\ln q_{i,y_i}+L_{\rm param}\right\}.
\]
The baseline sets all scores to zero. Each group contributes once to the level objective. Altering one score changes the common denominator and can shift decisions even when the other scores remain fixed. Refitting the group after replacing a class rule can also change the other scores.

\paragraph{Scope of verification.}
For a probability-bearing export the executable unit includes the form trees, lower-level bindings, coefficients, class-group membership and decision rule. Comparing an independent execution with the model requires all these quantities. The per-run counters in \cref{app:repro} record only the checks available in that run. They cannot establish this equality for untested inputs or variants.

\FloatBarrier
\section{Experiments, Ablations and Reproducibility}
\label{app:repro}
\subsection{Public benchmark protocol}
The matched-$L_0$ protocol fixes the perception model and splits within each benchmark. A model label describes how the head is fitted in this protocol. The independent CBM task head trains on ground-truth concepts $C_{\mathrm{true}}$ and consumes predictions at standard evaluation. In \hanss{} we flag this oracle-training comparator separately from heads trained on predicted features.

\paragraph{Frozen-$L_0$ perception extractors and splits.}
\begin{itemize}[leftmargin=*,itemsep=1pt,topsep=2pt]
\item \textsc{CelebA-Incomplete}: A frozen ResNet-50 trained on the training split returns probabilities for all 40 official attributes. Of these, seven attributes determine three compositional intermediate concepts (\texttt{mid\_facial\_hair}, \texttt{mid\_glamour\_style}, and withheld \texttt{mid\_warm\_expression}) whose 3-bit code yields 8 composite classes. The remaining 33 attributes serve as correlated distractors for \texttt{Flip@Irrel} and \texttt{ProbShift}.
\item \textsc{Shapes3D}: A frozen CNN predicts object and background attributes under a background-shift compositional OOD split across 5 random seeds (\texttt{42--46}); task labels depend strictly on object shape, warm colour, and large size.
\item \textsc{AwA2}: A frozen ResNet-50 attribute predictor outputs continuous probabilities over all 85 official Animals with Attributes~2 predicates \citep{xian2019awa2} across 50 species on a stratified subset capped at 200 images per class ($9{,}840$ images total: $6{,}395$ train / $1{,}476$ val / $1{,}969$ eval), alongside 3 coarse taxonomic intermediate anchors; all 7 neural baselines and \method{} are evaluated across 5 seeds (\texttt{42--46}).
\item \textsc{CLEVR-Hans3} and \textsc{CLEVR-Hans7}: Full-image RGB scenes are encoded by a 4-layer CNN with 2D soft positional embeddings and iterative Slot-Attention ($M=10$ slots, 3 iterations) trained strictly on the \texttt{train} split (90/10 internal early stopping; \texttt{val}/\texttt{test} never seen) via Hungarian-matched set-prediction loss predicting per-slot 3D coordinates, object presence, and continuous softmax probabilities over 15 categorical attributes across four simplex groups (2 sizes, 3 shapes, 2 materials, 8 colours; fed continuously without pre-binarisation to \method{} and the heads evaluated on predicted inputs).
\end{itemize}

\paragraph{Evaluation metrics.}
Accuracy and macro-$F_1$ refer to the indicated split. Standard intervention curves and distractor tests use ID evaluation examples. We label OOD intervention results explicitly. The public suite and the joint class-0/class-1 experiment use seeded tie-breaking. The standalone cylinder audit and adapted controls use first-index \texttt{argmax}.
(i)~\emph{Intervention curve (\texttt{Int@100\%}, \texttt{AUIC}):} deterministic per-sample concept intervention replaces a fraction $\rho\in\{0,0.25,0.50,0.75,1.0\}$ of predicted concept channels (or whole attribute groups---size, shape, material, colour---on multi-object \textsc{CLEVR-Hans3/7}) with ground-truth $C_{\mathrm{true}}$; \texttt{Int@100\%} is task accuracy at $\rho=1.0$, and \texttt{AUIC} is the trapezoidal area under the accuracy curve across $\rho\in[0,1]$.
(ii)~\emph{Distractor leakage (\texttt{Flip@Irrel}, \texttt{ProbShift}):} starting from $C_{\mathrm{true}}$ and inverting every irrelevant/distractor concept channel ($\tilde{c}_j=1-c_j$ for $j\notin\mathcal{C}_{\mathrm{causal}}$), \texttt{Flip@Irrel} is the fraction of evaluation samples whose predicted class $\hat{y}$ changes, and \texttt{ProbShift} is the mean $\ell_\infty$ change $\mathbb{E}[\max_k |p_k(\tilde{c})-p_k(c)|]$ in predicted class posteriors.
(iii)~\emph{Causal sensitivity (\texttt{CausalFlip@100\%}):} the fraction of samples whose predicted class flips when all task-defining concepts in $C_{\mathrm{true}}$ ($j\in\mathcal{C}_{\mathrm{causal}}$) are inverted.
(iv)~\emph{Concept impurity (\texttt{OIS}):} Oracle Impurity Score $\tfrac{2}{K}\|\Pi(z,c)-\Pi(c,c)\|_F$, where $\Pi$ is the matrix of pairwise probe AUROCs. For more than 32 attributes the probe uses a seeded selection of 32, with at most 2,000 examples each for fitting and evaluation, clipped to $[0,1]$.

\paragraph{Standard baseline training.}
The standard neural heads use predicted attributes for training except for CBM-Ind, which uses true attributes. We train those heads from scratch using AdamW ($\mathrm{lr}=2\times 10^{-3}$, cosine schedule, 80 epochs, hidden dimension 128, validation early stopping; using a permutation-invariant multi-object set encoder on \textsc{CLEVR-Hans3/7}).
Under the matched-$L_0$ protocol (where the $L_0$ concept encoder is frozen), \texttt{CBM-Seq} and \texttt{CBM-Joint} on \textsc{CelebA-Incomplete} and \textsc{Shapes3D} fit the identical MLP task head directly on frozen $C_{\mathrm{soft}}$ and therefore coincide bit-for-bit; on \textsc{CLEVR-Hans3/7}, \texttt{Blackbox} and \texttt{CBM-Joint} fit the identical multi-object set encoder over frozen Slot-Attention object attributes and likewise coincide bit-for-bit.
Rule surgery removes the specified literal occurrences from the exported expression and re-evaluates the program without updating any parameter. Local re-induction also changes fitted class weights, as detailed below.

\paragraph{Reading the diagnostic columns.}
The diagnostic summaries and appendix tables reproduce the recorded mismatch counters. The adapter sums available audit events, and can return zero when the training log is unavailable. A reported zero alone does not document independent evaluation of every held-out prediction. For the class-0 replacement the counter is inherited from the binary re-induction run. The synthetic results specify which candidate individuals were evaluated independently. Entries marked with a dash have no corresponding measure. The abbreviations r and c denote rules and retained conditions.

\subsection{Attribute and background interventions}
The full matched-$L_0$ baseline comparisons for \anch{}, \shap{}, and \textsc{AwA2} appear in \cref{tab:pub_celeba,tab:pub_shapes3d,tab:pub_awa2} in the main text; below we record per-seed breakdowns and path-level diagnostics.

\paragraph{What the aggregate hides and five-seed \anch{} breakdown.}
For \anch{} on seed~42, the three learned rounds settle \texttt{mid\_facial\_hair}, \texttt{mid\_glamour\_style} and the class family, respectively. Only \task{0}, \task{1} and \task{5} read \texttt{mid\_facial\_hair}. No class reads \texttt{mid\_glamour\_style}. This is one reason to distinguish the training schedule from the paths used at inference. Classes 6 and 7 retain no active conditions in this run. The remaining distractor reachable from a class is \texttt{Male} in \task{4}. Inverting the seven defining attributes changes the prediction in $99.63\%$ of cases. The ten rules use 22 conditions.
Across all five seeds (\texttt{42--46}; all 3-level layout, 10 rules, zero recorded mismatches on 5/5), per-seed ID Acc / \texttt{Int@100\%} / \texttt{AUIC} / \texttt{Flip@Irrel} / \texttt{ProbShift} / retained conditions are:
seed~42 ($76.08\%$ / $99.40\%$ / $87.72\%$ / $0.43\%$ / $0.0375$ / 22c),
seed~43 ($76.65\%$ / $99.18\%$ / $87.51\%$ / $0.48\%$ / $0.0529$ / 21c),
seed~44 ($76.30\%$ / $99.80\%$ / $87.89\%$ / $0.15\%$ / $0.0628$ / 22c),
seed~45 ($76.53\%$ / $99.25\%$ / $87.82\%$ / $24.08\%$ / $0.3206$ / 20c), and
seed~46 ($76.63\%$ / $99.23\%$ / $87.63\%$ / $12.15\%$ / $0.1184$ / 22c; where the exported rules directly expose two spurious second forms reading \texttt{Bags\_Under\_Eyes} in \task{1} and \texttt{Male} in \task{4}),
yielding five-seed means $76.44\pm0.22\%$ ID accuracy, $99.37\pm0.23\%$ \texttt{Int@100\%}, $87.71\pm0.14\%$ \texttt{AUIC}, \texttt{ProbShift} $0.1184\pm0.1047$, \texttt{OIS} $0.2429\pm0.0114$, and \texttt{Flip@Irrel} median $0.48\%$ / mean $7.46\pm9.48\%$ (compared with five-seed \texttt{CEM} \texttt{Flip@Irrel} $7.22\pm4.17\%$, median $6.05\%$, \texttt{ProbShift} $0.1811\pm0.0071$, pop.\ SD).
For tabular benchmarks (\anch{}, \shap{}, \textsc{AwA2}), \method{}'s \texttt{OIS} probe operates directly on the frozen $L_0$ attribute vector (matching \texttt{Blackbox} and \texttt{CBM-Ind/Joint/Seq} per seed) and does not evaluate purity of intermediate learned predicates.
Across all five seeds (\texttt{42--46}) on \textsc{AwA2} (all 4 learned levels, 53 rules, 111--112 conditions, zero recorded mismatches on 5/5), the same 3 of 50 species rules (\task{0}, \task{3}, \task{47}) directly reference \texttt{tax\_rodent\_small} (which itself references \texttt{tax\_canine}), while 47/50 reference measured $L_0$ attributes directly; \texttt{tax\_aquatic} is not referenced on any species prediction path, and none of the three withheld taxonomic concepts recruited an emergent slot. Per-seed ID Acc / \texttt{Int@100\%} / \texttt{AUIC} / \texttt{OIS} / retained conditions are: seed~42 ($83.80\%$ / $98.32\%$ / $89.54\%$ / $0.1060$ / 112c), seed~43 ($84.10\%$ / $98.58\%$ / $89.75\%$ / $0.0891$ / 112c), seed~44 ($83.75\%$ / $98.27\%$ / $89.82\%$ / $0.0985$ / 111c), seed~45 ($83.95\%$ / $98.22\%$ / $89.82\%$ / $0.0986$ / 112c) and seed~46 ($83.65\%$ / $97.92\%$ / $89.51\%$ / $0.0980$ / 112c), yielding five-seed means $83.85\pm0.16\%$ ID accuracy ($83.99\pm0.20\%$ macro-$F_1$), $98.26\pm0.21\%$ \texttt{Int@100\%}, $89.69\pm0.14\%$ \texttt{AUIC} and \texttt{OIS} $0.0981\pm0.0054$ (pop.\ SD).

\paragraph{What the background perturbation tests.}
The four learned \shap{} rules (\cref{tab:pub_shapes3d}) use shape, warm colour and size. All models have perfect full-intervention accuracy and zero distractor flips in this test. The impurity probe still varies substantially across methods. A low flip rate under a single specified perturbation is insufficient to establish semantic purity.

\FloatBarrier
\subsection{Global channel deletion and local revision}
\label{app:hansdetails}
In the three-class dataset the class-defining large cube is grey during training and the class-defining small sphere in class 1 is metal. Class 2 requires a large blue sphere and a small yellow sphere. Class indices in this paper start at zero.

\citet{stammer2021right} report $83.26\pm6.46\%$ overall test accuracy with a single global rule against grey using an explanation-gradient penalty \citep{ross2017rrr}, and $91.31\pm3.13\%$ with full class-rule feedback using mean squared error. We focus on deletion and local revision of the class-0 colour dependency under our fixed measurements (\cref{tab:pub_hans3} in the main text). The two studies differ in feedback, optimisation and perception.
\begin{enumerate}[leftmargin=*,itemsep=0pt,topsep=1pt]
\item \emph{Confounded training.} Across the original suite heads on seed 46, raw OOD accuracy ranged from $65.47\%$ to $68.89\%$. The first class used a single witness with $\mathrm{deg}(\texttt{cube})\wedge\mathrm{is}(\texttt{gray})\wedge\mathrm{vs}_{\mathrm{share}(\texttt{large})}\geq0$. Here the cube condition uses continuous evidence and the grey membership test is crisp. The learned rule omitted the cylinder.
\item \emph{Single-colour deletion.} On seed 46, dropping \texttt{gray} globally leaves all matched predicted-$L_0$ nonlinear comparators at $67.24\%$--$68.71\%$ OOD ($\le+1.8$\,pp; only oracle-$C_{\mathrm{true}}$ \texttt{CBM-Ind} reaches $74.53\%$). Because Slot-Attention outputs continuous softmax probabilities over the 8 colours ($\sum_{c=1}^{8} p_c = 1$, without pre-binarisation; \cref{app:repro}), $p_{\mathrm{gray}} = 1 - \sum_{c\neq\mathrm{gray}} p_c$ remains recoverable from the other 7 channels---reducing to exact Boolean complementation $\mathbf{1}[p_{\mathrm{gray}}\ge\tfrac12] \equiv \bigwedge_{c\neq\mathrm{gray}}\neg\mathbf{1}[p_c\ge\tfrac12]$ whenever the colour softmax is confident ($\max_c p_c > \tfrac12$, as on one-hot ground truth). Running the learner while excluding \texttt{gray} from the candidate vocabulary (3r/22c, 0 recorded mismatches) explicitly suppresses all 7 remaining colour channels in \texttt{cls\_0} (negating \texttt{red/brown/purple} and upper-bounding \texttt{blue/green/cyan/yellow} via $\mathrm{vs}\le 0$), landing at $68.04\%$ OOD ($F_1=65.54\%$). This example shows complement-like suppression in the exported rule. The scores alone do not establish the same mechanism in the neural heads.
\item \emph{Global removal of all eight colours.} Class 2 loses its direct colour tests. A noiseless closed-world classifier could still infer it as the complement of classes 0 and 1. Removing all colours reduces CBM-Ind's OOD accuracy from $73.38\%$ under global grey removal to $67.72\%$ (five-seed means).
\item \emph{Local edit.} On seed 46, deleting the grey membership test from \task{0} raises OOD accuracy by $7.02$ points ($67.07\%\to74.09\%$) and macro-$F_1$ by $9.06$ points before rounding the endpoints ($64.22\%\to73.27\%$). This exceeds the four original seed-46 controls that remove all colours globally. For single-channel removal the oracle-training independent CBM reaches $74.53\%$.
\item \emph{Local re-induction.} We train a binary class-0 rule without colours and replace just that rule in the three-class program. With all three class structures then fixed, we refit the competitive scalar weights on the training split. The other rule structures stay intact, but the fitted coefficients and posterior probabilities may change. The class-0 form tests the following condition, with $\mathrm{deg}$ denoting continuous share readings.

\[
\begin{aligned}
\varphi_0 \;=\;&\exists\, a\ne b:\;\mathrm{share}(\texttt{large},a)\ge\tfrac12\\
&\wedge \neg\mathrm{deg}(\texttt{sphere},a) \wedge \mathrm{deg}(\texttt{large},b) \\
&\wedge \mathrm{deg}(\texttt{cube},b) \wedge \neg\mathrm{deg}(\texttt{cylinder},b),
\end{aligned}
\]

The resulting program has three rules and 17 conditions (ID \texttt{Int@100\%} $=96.44\%$ on the default seed-42 \texttt{eval} split; $95.11\%$ on the matched seed-46 \texttt{eval} split). On the matched seed-46 split, ID accuracy is $88.36\%$ and OOD accuracy is $80.40\%$ (macro-$F_1$ of $80.39\%$ on OOD). The learned non-sphere test on $a$ admits another cube. The form therefore does not recover the exact cylinder predicate.
\end{enumerate}

\paragraph{Five-seed results.}
\Cref{tab:h3seeds} reports all standard runs and the effect of removing grey from the class-0 rule. The rule expressions coincide across seeds. The coefficients need not coincide. All runs record zero mismatches, subject to the counter limitation in \cref{app:repro}.

\begin{table}[htbp]
\centering
\caption{\textbf{\hanss{} by seed.} All numbers are percentages. Int@100 uses ID examples. The last two columns refer to the fixed-weight edit of class 0 on OOD examples. The ID split depends on the run seed.}
\label{tab:h3seeds}
\small
\begin{tabular*}{\linewidth}{@{\extracolsep{\fill}}lrrrrr@{}}
\toprule
Seed & ID & ID Int@100 & OOD & Edited OOD & Edited OOD $F_1$\\
\midrule
42 & 93.87 & 96.98 & 67.02 & 74.09 & 73.27\\
43 & 93.60 & 96.44 & 67.02 & 74.09 & 73.27\\
44 & 93.51 & 96.53 & 67.11 & 74.09 & 73.27\\
45 & 93.16 & 96.18 & 66.98 & 74.09 & 73.27\\
46 & 92.89 & 96.00 & 67.07 & 74.09 & 73.27\\
\midrule
Mean & 93.40 & 96.43 & 67.04 & 74.09 & 73.27\\
\bottomrule
\end{tabular*}
\end{table}

\paragraph{Audit of the relearned rule.}
An independent NumPy interpreter of the expression trees reproduced the predictions of the seed-46 cylinder audit and joint edit experiment with maximum probability difference zero. The standalone audit evaluates the seed-46 model on the seed-42 ID split. The joint experiment uses the matched seed-46 ID split. The two share the same previously inspected OOD set.

The relearned rule admits scenes with at least two large cubes and no large cylinder. With complete attributes, this accounts for 286 of the 2,250 OOD scenes (151 in class 1 and 135 in class 2). Replacing the negated sphere test by the cylinder test removes all 286 false activations on this subset. Across the full OOD split, binary class-0 rule precision increases from $0.7239$ to $1$ and recall stays at $1$. In 60 of those 286 scenes all three scores then tie at zero, and first-index tie-breaking still selects class 0. Overall accuracy with complete attributes stays at $83.33\%$. With predicted inputs, the false activations on those scenes fall from 251 to 132, but the binary rule $F_1$ across the OOD split falls from $0.6490$ to $0.6236$. Multiclass OOD accuracy changes from $80.40\%$ to $80.93\%$ ($81.16\%$ after a training-only refit). A separate balanced collection of 600 counterfactual scenes provides a check on four strata of 150 examples each. With clean attributes the binary class-0 $F_1$ rises from $0.400$ to $1.000$. The original and edited cut formulas agreed with their respective object-count predicates on all 3,975 audited scenes (1,125 validation, 2,250 OOD and 600 counterfactual).

\begin{table}[htbp]
\centering
\caption{\textbf{Seed 46, shared OOD set and matched ID split.} The sphere edit removes the class-1 test for non-rubber material on the sphere, retaining that on the cube. Re-induction changes class 0 and refits the group. The last two rows are separate follow-ups to the combined change. The last two columns report accuracy with true inputs on their respective splits.}
\label{tab:h3audit}
\small
\begin{tabular*}{\linewidth}{@{\extracolsep{\fill}}lrrrr@{}}
\toprule
Change & OOD & OOD $F_1$ & OOD Int@100 & ID Int@100\\
\midrule
None & 67.07 & 64.22 & 66.58 & 96.00\\
Sphere edit & 69.78 & 66.09 & 77.42 & 96.00\\
Re-induction & 80.40 & 80.39 & 83.51 & 95.11\\
Re-induction and sphere edit & 84.31 & 84.52 & 94.67 & 95.11\\
Combined change, further weight refit & 84.93 & 85.12 & 94.67 & 95.11\\
Combined change, cylinder refinement & 84.53 & 84.67 & 95.02 & 95.47\\
\bottomrule
\end{tabular*}
\end{table}
\FloatBarrier

\paragraph{Standard and object-scoped edits on \textsc{CLEVR-Hans7}.}
On 7-class \textsc{CLEVR-Hans7} (matched-$L_0$, seeds~42--46; 0-based \texttt{cls\_0..6} map to official classes~1..7, with four confounded classes \texttt{cls\_0/1/2/4}), \method{} exports a one-level program with seven rules and 46--48 conditions in every run ($\mathrm{ID}=91.64\pm 0.51\%$, $\mathrm{Int@100\%}=93.30\pm 1.00\%$, $\mathrm{AUIC}=92.37\pm 0.60\%$, sample SD; 0 recorded mismatches on 5/5). Across all five seeds, the learned rules expose the same four attribute shortcuts in \texttt{cls\_0/1/2} alongside the spatial layout confound in \texttt{cls\_4}.
In particular, \task{1} learns the same two-clause body in all five runs:
\vspace{-4pt}
{\footnotesize\[
\begin{aligned}
\varphi_1 = &\;\exists\,\text{part}(\neg\texttt{large}\wedge\texttt{cube}\wedge\texttt{metal}) \\
&\wedge\;\exists\,\text{touch}(\neg\texttt{large}\wedge\texttt{sphere}\wedge\texttt{metal}),
\end{aligned}
\]}%
The generator requires metal on the cube. Removing it from the entire class would also discard that condition. We delete it only in the sphere clause.
The two standard changes remove grey in \task{0} and the cube requirement in \task{2}. With no parameter updates, mean OOD accuracy rises from $67.94\pm 1.27\%$ to $78.13\pm 1.12\%$ across five seeds ($+10.18\pm 1.24$ points; macro-$F_1$ from $66.14\%$ to $77.35\%$). Adding the sphere-specific metal deletion in \task{1} and the size restriction deletion on the cyan object in \task{2} raises mean OOD accuracy to $85.91\pm 1.03\%$ ($+17.97\pm 1.32$ points over raw OOD; range $85.33\%$--$87.73\%$) without refitting (\cref{tab:h7seeds}). This comparison does not isolate the marginal effect of the sphere edit.

\begin{table}[htbp]
\centering
\caption{\textbf{\hansl{} by seed (42--46).} All accuracies are percentages (sample SD on the mean row). Standard (2 edits) removes grey in \task{0} and cube in \task{2}; 4 edits adds sphere-only metal removal in \task{1} and size removal on the cyan object in \task{2}, with all weights fixed.}
\label{tab:h7seeds}
\small
\begin{tabular*}{\linewidth}{@{\extracolsep{\fill}}lrrrrrr@{}}
\toprule
Seed & ID & Int@100 & Raw OOD & 2-Edit OOD & 4-Edit OOD & $\Delta$ (4-Edit)\\
\midrule
42 & 91.58 & 93.33 & 66.61 & 77.56 & 85.45 & $+18.84$\\
43 & 92.46 & 94.36 & 69.22 & 78.04 & 85.33 & $+16.11$\\
44 & 91.43 & 93.94 & 68.61 & 77.47 & 85.62 & $+17.01$\\
45 & 91.09 & 93.14 & 66.53 & 77.49 & 85.41 & $+18.88$\\
46 & 91.66 & 91.73 & 68.74 & 80.08 & 87.73 & $+18.99$\\
\midrule
Mean & $91.64\pm0.51$ & $93.30\pm1.00$ & $67.94\pm1.27$ & $78.13\pm1.12$ & $85.91\pm1.03$ & $+17.97\pm1.32$\\
\bottomrule
\end{tabular*}
\end{table}

The baseline heads reached higher raw OOD accuracy ($89.79\%$--$91.48\%$, five seeds, at most $+1.01$ points with global grey deletion). An additional object-conditioned masking control appears in \cref{tab:maskcontrols}.
Across the five seeds (raw OOD $67.94\%\to$ four object-scoped edits $85.91\%$), the mean 7-class OOD accuracy breakdown (raw $\to$ post-surgery) is:
\texttt{cls\_0} ($47.8\%\to 97.1\%$, $+49.4$\,pp),
\texttt{cls\_1} ($59.2\%\to 88.0\%$, $+28.8$\,pp),
\texttt{cls\_2} ($29.5\%\to 94.5\%$, $+65.0$\,pp),
\texttt{cls\_3} ($96.9\%\to 94.0\%$, $-2.9$\,pp),
\texttt{cls\_4} ($57.1\%\to 51.8\%$, $-5.3$\,pp; spatial sphere-layout confound, unedited by attribute-literal surgery),
\texttt{cls\_5} ($89.4\%\to 80.9\%$, $-8.6$\,pp), and
\texttt{cls\_6} ($95.7\%\to 95.1\%$, $-0.6$\,pp).

\FloatBarrier
\subsection{Frozen-input rule and masking controls}
\label{app:matchedcontrols}

\paragraph{What is shared.}
We hold the frozen attribute extractor fixed within each benchmark. The additional methods below are adaptations to its outputs. They differ in rule templates, access to feedback, and which parameters may change. These comparisons do not reproduce published end-to-end protocols. The adaptation and masking experiments use first-index \texttt{argmax} and five seeds (42--46). Their OOD Int@100 values use the OOD examples, whereas the standard attribute-suite Int@100 values use the ID evaluation split.

\paragraph{Rule-based controls.}
Our H-CMR adaptation \citep{debot2025hcmr} uses four rule prototypes per class with a learned attention selector. Our $\alpha$ILP adaptation \citep{shindo2023alphailp} allocates two clause slots per class over 661 declared templates. These include one-object clauses and restricted distinct-object pairs. Neither adaptation receives feedback about which confound to remove. For NeSy-XIL (RRR) \citep{ross2017rrr,stammer2021right}, we penalise input gradients on specified channels and select the penalty weight from $\{10,100,1000\}$ using validation data. Global feedback uses gradients of the sum of log probabilities. Scoped feedback uses the log probability of the true class on indicated examples. The full class feedback variant has a different mask from the class-0 colour penalty.

\begin{table}[htbp]
\centering
\caption{\textbf{Frozen-input comparisons.} Accuracy and macro-$F_1$ in percent, five-seed means. Dispersion for OOD accuracy is sample SD. The last column substitutes true attributes on the OOD split.}
\label{tab:feedbacktiers}
\small
\begin{tabular*}{\linewidth}{@{\extracolsep{\fill}}llrrr@{}}
\toprule
\hanss{} adaptation & Feedback & OOD & OOD $F_1$ & OOD Int@100\\
\midrule
H-CMR & None & $68.60\pm0.87$ & 65.18 & 77.00\\
$\alpha$ILP & None & $74.39\pm0.05$ & 73.28 & 89.32\\
NeSy-XIL & Global grey & $67.23\pm1.77$ & 64.30 & 76.28\\
NeSy-XIL & Global colours & $69.01\pm1.10$ & 68.72 & 82.92\\
NeSy-XIL & Class 0 colours & $72.97\pm2.72$ & 72.60 & 86.62\\
NeSy-XIL & Full class mask & $64.77\pm0.58$ & 62.90 & 67.00\\
\bottomrule
\end{tabular*}
\end{table}

\paragraph{Class-local neural controls.}
We fit independent one-vs-rest (OvR) binary heads and calibrate their logits on validation data. A global mask removes the selected channels from every head. A local mask affects only class 0 on \hanss{}. At inference it zeroes the channels, while local retraining fits the target head without those inputs and preserves the other heads. For \hansl{}, only the class-1 head is changed. The object-conditioned mask zeroes metal on valid slots with predicted sphere score at least $0.5$. It uses no true class at inference. The broader alternative removes metal throughout the class-1 head.

\begin{table}[htbp]
\centering
\caption{\textbf{Scope of neural masks.} OOD accuracy (\%) for five seeds, mean $\pm$ sample SD. On \hanss{}, the global intervention refits all heads with the designated channels removed. The last two columns target class 0. On \hansl{}, the class-wide intervention removes metal throughout class 1 and the last two use the sphere condition.}
\label{tab:maskcontrols}
\footnotesize
\setlength{\tabcolsep}{3pt}
\begin{tabular*}{\linewidth}{@{\extracolsep{\fill}}llrrrr@{}}
\toprule
\hanss{} head & Channels & Unmasked & Global & Local, fixed & Local, refit\\
\midrule
CBM-Joint & Grey & $68.71\pm1.59$ & $69.47\pm1.10$ & $67.98\pm1.64$ & $68.88\pm1.78$\\
CBM-Joint & All colours & $68.71\pm1.59$ & $69.47\pm0.42$ & $71.79\pm2.83$ & $77.59\pm1.24$\\
CEM & Grey & $67.40\pm0.27$ & $68.75\pm1.15$ & $65.69\pm1.04$ & $68.02\pm0.51$\\
CEM & All colours & $67.40\pm0.27$ & $69.25\pm0.69$ & $66.85\pm1.44$ & $77.66\pm0.87$\\
DCR & Grey & $68.39\pm0.45$ & $68.44\pm1.40$ & $67.67\pm0.54$ & $68.62\pm0.36$\\
DCR & All colours & $68.39\pm0.45$ & $67.84\pm0.91$ & $70.38\pm0.69$ & $73.61\pm1.37$\\
\midrule
\hansl{} head & Channel & Unmasked & Class-wide & Object, fixed & Object, refit\\
\midrule
CBM-Joint & Metal & $89.99\pm0.70$ & $89.75\pm0.97$ & $90.21\pm0.67$ & $89.92\pm0.68$\\
CEM & Metal & $89.93\pm0.39$ & $90.02\pm0.37$ & $90.05\pm0.39$ & $90.14\pm0.44$\\
\bottomrule
\end{tabular*}
\end{table}
\FloatBarrier

\subsection{Paired readout and semantic diagnostics}
\label{app:pairedguard}

\paragraph{What is held fixed.}
For each tabular run we keep the measurement base, the rule structure and the lower definitions fixed. We fit the terminal group on training responses and training labels only. This diagnostic uses no distractor list unless explicitly stated. For \anch{}, the paired diagnostic uses the exported rule structures for seeds 42, 43, 44 and 46 (refitting lower readout weights from training data where only rule structures were stored, verified against reference metrics) together with a dedicated seed-45 run on \emph{both} sides of the comparison, leaving \cref{tab:pub_celeba} unchanged. We developed the diagnostic after inspecting the seed-46 failure.

\paragraph{Encoding a fixed readout.}
Let $u^\star$ denote the bounded, regularised continuous fit, and $R$ the training matrix of form responses. Within a class we can collapse identical forms, including permutations of ordinary carrier conjunctions with literal multiplicities preserved. For strict containment we propose a deletion and jointly refit before comparing costs. The paired \anch{} results below required no such rule edits. For each row of $R$ and of its half-cut, we evaluate the full group and then turn off each active form individually. The candidate must agree with $u^\star$ on the set of maximisers in every check, including ties within $10^{-12}$ in probability. We check both subtraction-based and absolute-difference comparisons. With $m$ active forms and $N$ training rows, this gives $2N(1+m)$ row checks, or 176,000 for seed 46. This is a finite test of winners. It neither orders all losing classes nor fixes probabilities on unseen inputs.

Conditioning on the structure and training design, we encode a four-bit precision tag, one flag for each originally nonempty form, and a value for each positive weight. Tags $t=0,\ldots,14$ specify grids with $2^t K_f$ values, where $K_f$ is the base grid size in \cref{app:prob}. Tag 15 stores the binary64 reference at 64 bits per positive value. This last option always reproduces a feasible reference under the same arithmetic. We compare the original grid candidate, nearest grid values and this fallback by training negative log likelihood plus readout code length among admissible candidates. The comparison is conditional on a shared design, and does not rerun the hierarchy search.

\begin{table}[htbp]
\centering
\caption{\textbf{Paired replay without semantic supervision.} A pair uses the same seed and fitted structure. ID accuracy is in percent. The training cost includes the terminal parameters and code tags in nats per run. The last column is ID evaluation negative log likelihood in nats per example. Arrows go from the original encoding to the guarded encoding.}
\label{tab:guardreplay}
\small
\setlength{\tabcolsep}{4pt}
\begin{tabular*}{\linewidth}{@{\extracolsep{\fill}}lcrrr@{}}
\toprule
Dataset & Runs & ID accuracy & Training cost & ID NLL\\
\midrule
\anch{} & 5 & $76.33\to76.29$ & $3430.47\to3489.51$ & $0.6780\to0.6853$\\
\shap{} & 5 & $99.45\to99.60$ & $139.13\to370.61$ & $0.0136\to0.0123$\\
\textsc{AwA2} & 5 & $83.85\to83.84$ & $1589.36\to2201.66$ & $0.8659\to0.9883$\\
\bottomrule
\end{tabular*}
\end{table}

\paragraph{Two different checks.}
Guarded and continuous decisions agree on 67,221 of 67,225 validation and ID evaluation predictions in the paired records across all 15 runs, using the same seeded tie-breaking rule. The count is $5(2{,}000+4{,}000)+5(2{,}000+2{,}000)+5(1{,}476+1{,}969)=67{,}225$ predictions, counting an example once for each seed. The \anch{} tags are 14, 11, 13, 10 and 11 in seed order, all five \shap{} runs use tag 15, and the \textsc{AwA2} tags are 15, 15, 15, 15 and 12. All 14 runs with tag 15 or on \anch{} agree with zero disagreements, while \textsc{AwA2} seed 46 (tag 12) accounts for all four held-out disagreements (one validation and three ID evaluation). On \shap{} the OOD mean changes from $98.85\%$ to $98.70\%$ and AUIC from $99.69\%$ to $99.79\%$. On \textsc{AwA2} mean AUIC changes from $89.69\%$ to $89.71\%$. Higher precision can cost more and need not improve held-out likelihood (\cref{tab:guardreplay}).

Separately, the symbolic evaluator and the vectorised reader reproduce the same guarded probability vectors with maximum absolute error zero. This check uses soft evaluation rows (including OOD where available) and distinct binary attribute patterns from the evaluation set and applicable distractor inversions. The counts across runs are 57,340, 20,960 and 10,095 respectively. These rows have different coverage from the continuous-versus-guarded decision check.

\paragraph{No external semantic declarations ($\mathcal S=\emptyset$).}
For \anch{}, the paired flip rates before and after encoding are $0.425\to0.425$, $0.475\to0.475$, $0.150\to0.150$, $15.400\to15.400$ (dedicated) and $12.150\to0.400$ percent in seed order. The entire mean reduction comes from seed 46, where the number of changes drops from 486 to 16 and the number of correct ID predictions falls by 11. Removing manually identified branches and refitting the remaining terminal weights is a separate, task-informed intervention. In the four original exports with recoverable rules it yields zero joint distractor flips and zero measured probability shifts. It is excluded from the paired means.

\paragraph{Explicit semantic requirements ($\mathcal S\ne\emptyset$).}
For a declared set $I$ of irrelevant measurements, let $\pi_I$ discard those coordinates. Requiring equal predictions on all pairs with equal projections is equivalent to requiring $f=g\circ\pi_I$. Indeed $g(z)=f(x)$ for any $x$ with $\pi_I(x)=z$ is well defined under this requirement. In the other direction substitution suffices. New training can present only the retained measurements. To adapt an existing program we instead attempt to remove explicit references to $I$ throughout its definitions and refit the terminal readout. This can change intermediate predicates. The guarantee fixes all retained coordinates and does not cover arbitrary image changes.

In the dedicated seed-45 run we constructed four binary examples after inspecting the rules. We set the no-beard and high-cheekbone attributes to one, lipstick and heavy makeup each to $(1,1,0,0)$, and eye bags to $(0,1,0,1)$, leaving all other attributes at zero. We assigned rows one and three to classes 2 and 0 respectively, required agreement within each consecutive pair and disagreement across the labelled rows. These local requirements do not imply invariance everywhere. Separately we declared eye bags globally irrelevant.

For finite requirements we merge equal projected observations and pairs constrained to agree. A fixed label colours a resulting vertex and a required disagreement creates an edge. A consistent colouring is necessary for a deterministic decision and sufficient for an unrestricted classifier on these inputs, by assigning one class distribution to each colour. It need not be realisable by the available rule language. The repair procedure checks each terminal proposal, explores single-condition deletions when it fails, and verifies the exported decisions. For a candidate class assignment it can seek bounded nonnegative weights by maximising the minimum score gap to every rival. It does not enumerate all possible assignments or structures. A failed search therefore need not imply inconsistent supervision.

\begin{table}[htbp]
\centering
\caption{\textbf{Retrospective seed-45 diagnostic on \anch{}.} The same 4,000 evaluation examples are used throughout. Single flips refer to eye bags alone. Joint flips invert all 33 distractors. ID accuracy uses measured inputs. The last three rows use task information.}
\label{tab:semantic45}
\small
\begin{tabular*}{\linewidth}{@{\extracolsep{\fill}}lrrr@{}}
\toprule
Program & Single flips & Joint flips (\%) & ID accuracy (\%)\\
\midrule
Guarded reference & 602 & 15.400 & 75.900\\
Local requirements, additional greedy deletion & 436 & 22.575 & 75.975\\
Local requirements, stop at feasible proposal & 436 & 11.250 & 75.975\\
Local requirements and global exclusion & 0 & 11.500 & 76.000\\
\bottomrule
\end{tabular*}
\end{table}

An earlier search kept deleting conditions for shorter codes after satisfying the examples, changing an additional class-4 condition. Its joint sensitivity increased (\cref{tab:semantic45}). This observation informed the stopping rule. The local repair changes class 2 but leaves an indirect path through a lower predicate. The global edit changes both definitions. Only the global edit makes all 4,000 probability vectors exactly invariant to the eye-bag flip. The other 32 coordinates remain available, and 460 decisions still change under the joint intervention. No entry in this diagnostic measures automatic discovery of irrelevance.

We also verified the same mechanism across all five seeds when all 33 irrelevant attributes are declared globally invariant alongside the four-row constraint before terminal export (using training data only). All five exported three-level programs (seeds~42--46; 10 rules, 21--23 conditions, zero recorded mismatches) eliminate every explicit distractor reference and attain $0.00\%$ joint distractor flips and $0.0000$ probability shift, with $76.17\pm0.05\%$ ID accuracy, $99.45\pm0.10\%$ Int@100 and $87.73\pm0.12\%$ AUIC (population SD; mean \texttt{CausalFlip@100\%} $99.28\%$). This end-to-end check assumes the 33 irrelevant attributes are specified in advance rather than discovered automatically.

\FloatBarrier
\subsection{Changes to scoring and search}
\label{app:ablate}
\begin{table}[!htbp]
\centering
\caption{\textbf{\shap{} configuration comparisons (seed 42).} OOD changes are percentage points. Removing competition or Noisy-OR produces an additional slot. Under Boolean OR one clause includes \texttt{floor\_warm >= 1.0}. \textsuperscript{$\ast$}The balanced objective also disables MDL witness starts and competitive fitting. \textsuperscript{$\dagger$}The fixed flat run has the same predictions as the learned one-level program. Cached runtime omitted.}
\label{tab:pub_ablation_shapes3d}
\scriptsize
\renewcommand{\arraystretch}{0.90}
\setlength{\tabcolsep}{1.5pt}
\resizebox{\linewidth}{!}{\begin{tabular}{lccccccccl}
\toprule
variant (\textsc{Shapes3D}, seed~42) & \textbf{OOD Acc\,$\uparrow$} & \textbf{OOD $F_1$\,$\uparrow$} & ID Acc\,$\uparrow$ & Int@100\,$\uparrow$ & Flip@Irr\,$\downarrow$ & Lvls & Rules/Conds & Train Time & diff. \\
\midrule
\textbf{Full (\method{})} & \textbf{98.80\%} & \textbf{98.35\%} & 99.45\% & 100.00\% & 0.00\% & \textbf{1} & \textbf{4 / 20} & \textbf{46.3m} & \textbf{0} \\
\quad w/o Fuzzy-Cont.\ MDL (no \texttt{deg}) & 98.00\% ($-0.80$) & 97.54\% ($-0.81$) & 99.40\% & 100.00\% & 0.00\% & 1 & 4 / 16 & 50.2m & 0 \\
\quad w/o Competitive (OvR) & 98.00\% ($-0.80$) & 97.41\% ($-0.95$) & 99.50\% & 100.00\% & 0.00\% & 2 (+1 slot) & 5 / 22 & 126.8m ($2.74\times$) & 0 \\
\quad w/o Noisy-OR (\texttt{boolean\_or}) & 98.05\% ($-0.75$) & 97.85\% ($-0.50$) & 99.40\% & 100.00\% & 0.00\% & 2 (+1 slot) & 5 / 22 & 120.0m ($2.59\times$) & 0 \\
\quad w/o MDL (\texttt{balanced} obj.)\textsuperscript{$\ast$} & 98.25\% ($-0.55$) & 97.81\% ($-0.55$) & 99.40\% & 100.00\% & 0.00\% & 1 & 4 / 24 (+20\%) & 8.7m & 0 \\
\quad w/o Auto-Levels (Flat)\textsuperscript{$\dagger$} & 98.80\% ($\pm 0.00$) & 98.35\% ($\pm 0.00$) & 99.45\% & 100.00\% & 0.00\% & 1 & 4 / 20 & --- & 0 \\
\bottomrule
\end{tabular}}
\end{table}
\paragraph{Changing the level schedule.}
On \hanss{}, the fixed model also uses one level and 15 conditions, reaching $93.07\%$ ID and $67.42\%/75.16\%$ OOD before and after surgery. Training took $13{,}891$ versus $3{,}305$ seconds. On \anch{} (seed 42) a fixed two-level hierarchy and the learned three-level schedule both recorded zero mismatches.
The fixed model increased \texttt{Flip@Irrel} by a factor of $75.1$ ($0.43\%\to31.93\%$) and \texttt{ProbShift} by a factor of $10.4$ ($0.0375\to0.3915$). The rules for classes 1 and 2 and \texttt{mid\_glamour\_style} include additional distractors (\texttt{Bags\_Under\_Eyes}, \texttt{Blurry}, \texttt{Attractive}).
Full-intervention accuracy fell by $2.23$ points ($99.40\%\to97.18\%$), AUIC by $1.17$ points to $86.54\%$, and \texttt{CausalFlip} by $1.73$ points to $97.90\%$, despite higher ID accuracy ($76.68\%$ versus $76.08\%$).
Conditions increased from 22 to 27 ($22.7\%$). Wall times were $12{,}141$ seconds for the fixed model and $11{,}723$ seconds for the reference rerun.

\paragraph{Continuous perception and competitive coupling ablations (\textsc{Hans3} \& \textsc{CelebA}).}
Using the conditional code without degree literals reduced accuracy on both benchmarks, with zero recorded mismatches. On \hanss{} (seed 46, three rules, 15 conditions), ID accuracy fell to $87.11\%$ ($-5.78$ points) and raw OOD to $61.82\%$ ($-5.24$ points). OOD after editing fell to $64.13\%$ ($-9.96$ points), with macro-$F_1$ at $56.22\%$ ($-17.06$ points). Full intervention reached $93.87\%$ ($-2.13$ points) and AUIC $91.00\%$ ($-3.52$ points). Wall-clock runtime rose from $55.6$ to $175.0$ minutes ($3.15\times$).
On \anch{} (seed 42), the three-level model used ten rules and 27 conditions ($22.7\%$ more conditions, $1.58\times$ runtime). ID accuracy fell to $73.70\%$ ($-2.38$ points), full intervention to $94.15\%$ ($-5.25$ points) and AUIC to $84.30\%$ ($-3.42$ points). The intermediate rules used \texttt{Male} and \texttt{Bags\_Under\_Eyes}. Distractor flips rose to $27.78\%$ ($65.4\times$), with \texttt{ProbShift} at $0.3399$.

With independent heads (OvR), the \anch{} model at seed 42 used ten rules and 29 conditions ($31.8\%$ more conditions, $1.84\times$ runtime). Classes 0, 2 and 3 read \texttt{mid\_glamour\_style}, which referenced \texttt{Bags\_Under\_Eyes}. Distractor flips rose to $35.83\%$ ($84.3\times$), with \texttt{ProbShift} at $0.3543$. Full intervention fell by $6.15$ points to $93.25\%$ and AUIC by $2.75$ points to $84.97\%$. On \hanss{} (seed 46), OvR improved raw and edited OOD to $71.47\%/76.40\%$ from $67.07\%/74.09\%$. It used 19 instead of 15 conditions ($27\%$ more) and trained for $19{,}609$ versus $3{,}305$ seconds ($5.9\times$). Both comparisons recorded zero mismatches.

\paragraph{Reading the comparisons.}
A change of scoring can alter both the fitted weights and which structures the search retains. The no-degree variant changes both the literal language and data score. The balanced baseline changes the loss, start procedure and competition. Changes in its accuracy therefore cannot be attributed to a single term.
\FloatBarrier
\subsection{Synthetic hierarchy and data declaration}
\label{app:exp_synth}
Throughout the geometric experiments, $L_0$ denotes the measurement base. Level $k$ in the original one-based data declaration corresponds to $L_{k-1}$ here, including in \cref{tab:gsub,tab:gl8gen,tab:gauto,tab:e22_multidepth}.

\label{sec:gdata}
The geometric development study uses an 8-level synthetic geometric concept graph ($L_0$--$L_7$, $64\times64$ scenes, 25 supervised anchors and 4 recruited slots without direct supervision), in which every concept has a known ground-truth rule and every scene contains near misses~\citep{winston1970learning}.
The declaration has eight levels.
The first is the measurement, whose ten colour maps are read directly from the RGB pixels of a $64\times64$ grid, declared with 8-adjacency paired with dual 4-adjacency for complements, two interval coordinate axes sharing one Euclidean metric, the grid border, and the grid itself as carrier.
The anchors of the levels above it are the links between neighbouring pixels along four directions, the eight kinds of line end, the corner, the straight segments along four directions, the square, the rectangle and the diamond, the house, and the four tasks (with the graded left-of task declaring its exact grid of $2|R_{\mathrm{tree}}||R_{\mathrm{house}}|$ cells for point-pair proportions).
The available named slots are the links along the other four directions, the enclosed blank region, the ten types of corner, the triangle, and the green triangle, the brown rectangle, the tree shape and the tree; they receive no truth of any kind.
Every learned level $L_\ell$ ($\ell\geq 1$, corresponding to one-based level $K=\ell+1$) has, in addition, $2(\ell+1)$ generic slots.
The synthetic dataset is partitioned into four disjoint splits: 12{,}000 training images, 2{,}000 validation images, 2{,}000 held-out OOD near-miss images (containing the 64 near-miss kinds excluded from training and validation), and 2{,}000 locked test images. The test split remains sealed for the eight-level $L_1$--$L_7$ development chain (\cref{tab:gsub,tab:gl8gen}) and is read only for the single locked-test evaluation pass of the separate 60-run multi-depth insertion sweep (\cref{tab:e22_multidepth}), never entering training or model selection.
For full-scale runs ($L_1$ below), a level is learned on all 12{,}000 training images and selected on all 2{,}000 validation images; for the quota-sampled development chain (the 8-level quota-sampled subset), each level is learned on 512 training images and selected on 128 validation images drawn by quotas over the declaration's concepts.
In both settings, criteria of identity are searched on the first 300 images of the run's training set (thus strictly inside the 512-image subset for the 8-level quota-sampled subset), and starts are constructed on the first 64 and selected on the next 64 of the same training set (two disjoint 64-image windows nested inside the 300-image identity prefix, from which the training windows grow; \cref{sec:gstart}).

\subsection{Synthetic evaluation protocol}
\label{sec:gprotocol}

The mechanisms of the general level were developed on this data set, with the validation split used for diagnosis.
Validation results are therefore evidence of development, not of generalisation; for the $L_1$--$L_7$ development chain, the test split has not been read.
Rather than retraining all eight levels on all 12{,}000 training images, the full chain has been learned on the 512/128 quota-sampled subset ($L_1$--$L_6$ under the base flat configuration and $L_7$ under the hierarchical abstraction mechanisms of \cref{sec:ghier} with dyadic geometric discretisation $d=3$).
In \cref{sec:gresults}, we evaluate the completed $L_6$ \texttt{house} and $L_7$ rules in pure inference across 4{,}512 non-test scenes (the 512 training and 128 validation subset scenes, the remaining 1{,}872 validation scenes, and the 2{,}000 OOD development scenes) with zero test-split reads.
Because both the remaining 1{,}872 validation scenes and the 2{,}000 OOD scenes were inspected across development iterations, their figures are reported strictly as \emph{development diagnostics}: the 1{,}872-scene split measures subset-to-pool stability rather than clean out-of-sample generalisation, and the 2{,}000-scene split provides a development OOD diagnostic.
Locked generalisation evaluation of the $L_1$--$L_7$ chain on the 2{,}000-image \texttt{test} split remains reserved for a single final pass (separately, \cref{tab:e22_multidepth} reports a single locked-test pass for the 60-run multi-depth insertion matrix).
\paragraph{Evaluation scope.} We distinguish observed checks from the broader ablation protocol.
\begin{itemize}[leftmargin=*,itemsep=1pt,topsep=2pt]
\item \emph{Interpretability}: every learned definition is exported and read by the frozen semantics of the language, independently of the model, and compared with the model's reading on every candidate individual of every validation image (checking agreement at the cut on every concept and degree agreement within $10^{-9}$ on unary concepts); the relaxation gap between learning and reading is counted in every run (\cref{sec:read}).
\item \emph{Intervenability}: memberships of lower-level concepts are changed at inference, and the concepts above them are checked to change exactly along the definitions that use them (\cref{rem:intervention}).
\item \emph{Emergence}: the slots that are recruited, their semantic alignment with reference concepts under \cref{def:equiv} (via recursive canonical reduction and counterfactual interventional equivalence rather than slot identifiers or finite-sample overlap alone), and per-slot necessity reports giving the level's code-length increase when each formed slot is removed and its readers re-decide (\cref{sec:gslots}).
\item \emph{Generalisation of the rules}: the 168 kinds of near miss, 64 of which occur only in the test and held-out splits, and a set of degenerate objects (a single pixel, a straight line, the least closed box and diamond), each drawn alone and read by the learned rules beside the generator's own truth.
\item \emph{Ablations targeted by the full evaluation protocol}: toggles of each architectural mechanism, including dyadic geometric discretisation, the four hierarchical abstraction mechanisms (\cref{sec:gcompare,app:hier_full}), and the public-benchmark ablations (\cref{sec:gpublic_ablation}).
\item \emph{Proposed hierarchy controls}: two flat declarations, in which the anchors read $L_0$ directly and no slot is left, are learned by the same code and compared with the hierarchical declaration on the same images and truths.
\item \emph{Proposed relational control}: train the hierarchical declaration twice, with and without relational slots.
\end{itemize}

\subsection{Synthetic results and level insertion}
\label{sec:gresults}

\begin{table*}[t]
\centering
\caption{\textbf{Full-scale results for the first learned level ($L_1$)} (12{,}000 training images, 2{,}000 validation images, seed~42; 8{,}192{,}000 point judgements per anchor on validation). Every anchor settled on the point criterion of identity, with 12 visited criteria pruned by the exact lower bound before starting. ``Faithful diff.'': disagreements between the model's reading and the independently evaluated exported rule over all validation pixels. Every rule also retained two shared foreground class-standard conditions ($\mathrm{cls}_{\max}$ and $\mathrm{cls}_{\min}$ on colour-family share), illustrating the interaction of single-condition greedy pruning with the non-monotonic level set code (see text).}
\label{tab:gl2}
\scriptsize
\setlength{\tabcolsep}{4pt}
\begin{tabular}{lccccccl}
\toprule
anchor & criteria started / visited & TP (val) & TN (val) & FP / FN & faithful diff. & gates & exported quantifier body (touching neighbour) \\
\midrule
east link & 3 / 15 & 100{,}976 & 8{,}091{,}024 & 0 / 0 & 0 & 7 & $\Delta x\geq 0.5\;\wedge\;\mathrm{dist}<1.25\;\wedge\;\mathrm{alike}\geq 0.5$ \\
south link & 4 / 16 & 94{,}988 & 8{,}097{,}012 & 0 / 0 & 0 & 7 & $\Delta y\geq 0.5\;\wedge\;\mathrm{dist}<1.25\;\wedge\;\mathrm{alike}\geq 0.5$ \\
south-east link & 5 / 17 & 50{,}518 & 8{,}141{,}482 & 0 / 0 & 0 & 7 & $\Delta y\geq 0.5\;\wedge\;\Delta x\geq 0.5\;\wedge\;\mathrm{alike}\geq 0.5$ \\
south-west link & 5 / 17 & 50{,}426 & 8{,}141{,}574 & 0 / 0 & 0 & 7 & $\Delta y\geq 0.5\;\wedge\;\mathrm{left}<0.5\;\wedge\;\mathrm{alike}\geq 0.5$ \\
\bottomrule
\end{tabular}
\end{table*}

\paragraph{First learned level ($L_1$) at full scale.}
We trained $L_1$ at full scale (12{,}000 training images, 2{,}000 validation images, 300 identity-search images, 30 epochs, seed~42) under the base flat configuration (\cref{tab:gl2}).
On the 300 identity-search images, all four link anchors settled on the point criterion of identity (100\% recall: 15{,}847, 14{,}987, 7{,}655 and 7{,}667 true points respectively, zero criterion cost), while the exact criterion lower bound, incorporating the per-point atom-error term of \cref{sec:gstart}, pruned 12 of the 15, 16, 17 and 17 visited criteria before starting (including the carrier criterion).
Start rounds converged in two rounds with no change on the second, lowering the level code on the start sample from 11{,}374.29 to 0.9231~nats per image with no slots invented; windowing checked all 12{,}000 training images and found zero wrongly read images across all four anchors (0.010603~nats per image), and re-checking after learning again found zero wrongly read images outside the window.
At epoch~26 (after mixing), coordinatewise anchor rounds converged after four adoption rounds, retaining 7 gates per anchor (one form switch, two shared own conditions, one touching quantifier and three nested relational conditions); validation selected epoch~26, with no slots recruited at this level.

Evaluated independently by the frozen language semantics on all 2{,}000 validation images (32{,}768{,}000 point judgements across the four anchors), every anchor achieved zero false positives and zero false negatives, matching the exact zero-error validation code ($0.016227$~nats per image, equal to $4\cdot L_{\mathrm{sym}}(8{,}192{,}000,0)/2{,}000$ to machine precision), with zero faithfulness disagreements on every pixel.
Each exported definition states the exact geometric link condition over the measured colour base (\cref{tab:gl2}), while also retaining two shared foreground class-standard conditions ($\mathrm{cls}_{\max}\geq 0$ and $\mathrm{cls}_{\min}>0$ on the colour-family share, both equivalent on these scenes to carrying a colour and implied by $\mathrm{alike}\geq 0.5$).
This retention illustrates the first level of search guarantees in \cref{sec:glearn}: the gap between single-condition greedy pruning and exact within-body subset search under the shared level set code.
Both conditions were active on all four anchors at the end of mixing, placing both in the shared own-condition dictionary ($|D_{\mathrm{own}}|=3$).
While the other three anchors hold them in $D_{\mathrm{own}}$, dropping \emph{one} of them from a single anchor raises its own-body code from $\delta(4)\ln 2+\ln\binom{3}{3}+\ln 4\approx 4.85$~nats ($n=3$) to $\delta(3)\ln 2+\ln\binom{3}{2}+\ln 3\approx 4.97$~nats ($n=2$, $+0.12$~nats), blocking single-condition greedy removal and single-condition exchange checks; yet dropping \emph{both} together from a single anchor would lower its own-body code to $\delta(2)\ln 2+\ln\binom{3}{1}+\ln 2\approx 4.56$~nats ($n=1$, $-0.29$~nats), which under exact within-body search would allow coordinatewise anchor rounds to drop both conditions one anchor at a time and clear them from the dictionary (reducing the level's model code from $114.05$ to $91.48$~nats).

\begin{table*}[t]
\centering
\caption{\textbf{Quota-sampled subset chain of the general architecture} (measurement base $L_0$ and learned levels $L_1$--$L_7$: 512 training, 128 validation and 300 identity-search images, zero test-split access, seed~42). $L_1$--$L_6$ ran under the base flat configuration (flat naming tables, without dyadic discretisation, progressive horizon, witness coarsening, or local-emergence-first scheduling). Continuing from frozen $L_6$, $L_7$ ($^\dagger$) enabled dyadic geometric discretisation ($d=3$), all four hierarchical abstraction mechanisms of \cref{app:hier_full}, straight-through live-slot ordinal routing (\cref{sec:gcompare}), four-tier pure-grammar \texttt{exists2} coarsening, and coarsening-tier snapshot preservation for disjoint selection adjudication; uniform $L_1$--$L_7$ re-evaluation under one configuration remains for future work. All seven learned levels were selected at epoch~26 (the first post-decision epoch after epochs~11--25 mixing) with zero post-learning window rounds. In the final $L_7$ run, epochs~1--25 held validation read code $1.3934$ with the emerged $L_5$ slot \texttt{triangle} intact throughout training, post-decision epoch~26 improved to $1.3653$, and residual round~1 formed no additional slot, retaining \texttt{triangle} as 1 recruited slot in the final frozen rules (\cref{tab:gl8gen}). Across all 29 frozen concepts in $L_1$--$L_7$ (25 anchors plus 4 recruited slots: 3 $L_1$ link slots at $L_2$ and 1 $L_5$ \texttt{triangle} slot at $L_7$), model readings and independently evaluated exported definitions agree on every candidate individual of every validation image (``faithful diff.'' $=0$). Under the semantic equivalence audit (\cref{def:equiv}, $5\times 5$ micro-worlds, seed~42), all 29 frozen concepts yield 29 distinct rename-invariant canonical classes (29/29 exact matches, 0 mismatches, 0 duplicate canonical classes). Across 39 $5\times 5$ micro-worlds (406 pairs), 378 pairs are certified non-equivalent, 0 distinct-syntax pairs are interventionally equivalent, and 28 pairs are vacuous on $5\times 5$ grids. These 28 pairs comprise all 10 intra-level pairs among the five $L_7$ concepts plus large-scale $L_5$--$L_7$ combinations involving \texttt{square}, \texttt{rectangle} and \texttt{house} that cannot instantiate on $5\times 5$ grids. On $64\times 64$ \texttt{val\_128}, all five $L_7$ concepts (and \texttt{square} vs.\ \texttt{rectangle}) produce pairwise distinct non-empty extensional outputs.}
\label{tab:gsub}
\scriptsize
\setlength{\tabcolsep}{3.0pt}
\begin{tabular}{clcccl}
\toprule
level & anchors (and recruited slots) & val read code & faithful diff. & recruited & verified validation / structural outcome (128 val; 512 train) \\
\midrule
$L_1$ & \texttt{link\_E/S/SE/SW} (4) & 0.2106 & 0 (4/4) & 0 & 4/4 anchors 0 train errors at \texttt{w0}; compact 3-condition geometric rules \\
$L_2$ & 8 \texttt{end\_*} + 3 $L_1$ slots & 0.7272 & 0 (11/11) & 3 & 7/8 anchors 0 train errors (\texttt{end\_N}: 11); 3 slots shared across endpoint pairs \\
$L_3$ & \texttt{corner} (1) & 0.2630 & 0 (1/1) & 0 & val $F_1=0.9996$ (TP 2{,}504, FP 0, FN 2, exact 126/128); 2 disjunctive forms \\
$L_4$ & \texttt{segment\_E/S/SE/SW} (4) & 2.9076 & 0 (4/4) & 0 & val $F_1=1.0000$ all 4 (TP 2{,}818, FP 0, FN 0, 128/128); 1 condition each \\
$L_5$ & \texttt{square}, \texttt{rectangle}, \texttt{diamond} & 2.2218 & 0 (3/3) & 0 & val $F_1$: \texttt{sq} 1.0000, \texttt{rect} 0.9967 (1 FP), \texttt{dia} 1.0000; 2--5 conditions \\
$L_6$ & \texttt{house} (1) & 0.7184 & 0 (1/1) & 0 & val $F_1=1.0000$ (125/125), pixel IoU 1.0000 (4{,}945/4{,}945); 128/128 exact \\
\midrule
$L_7^\dagger$ & 4 scene tasks + 1 $L_5$ slot & 1.3653 & 0 (5/5) & 1 & \texttt{house\_ge1/2} 100\% val; \texttt{has\_tree} 97.7\%; \texttt{left} 91.3\% (diag.\ \texttt{val\_rest} 97.7\%) \\
\bottomrule
\end{tabular}
\end{table*}

\begin{table*}[t]
\centering
\caption{\textbf{Diagnostic evaluation across 4{,}512 non-test scenes (zero test-split reads for $L_1$--$L_7$)} (hierarchical $L_7$ configuration: 512 training, 128 subset validation, 1{,}872 remaining validation, and 2{,}000 OOD held-out scenes; the 2{,}000-image \texttt{test} split is not read by this chain). Because both \texttt{val\_rest\_1872} and \texttt{heldout\_2000} were inspected across development iterations, \texttt{val\_rest\_1872} reflects subset-to-pool stability rather than clean out-of-sample generalisation and \texttt{heldout\_2000} is a development OOD diagnostic; locked generalisation of the $L_1$--$L_7$ chain remains reserved for a single pass on the \texttt{test} split. All \texttt{house\_ge1}, \texttt{house\_ge2} and \texttt{has\_tree} rows have zero false negatives ($\mathrm{FN}=0$; exact matches on \texttt{train\_512}/\texttt{val\_128}/\texttt{val\_rest\_1872}/\texttt{heldout\_2000}: \texttt{house\_ge1} 512/128/1{,}872/1{,}980, \texttt{house\_ge2} 512/128/1{,}872/1{,}964, \texttt{has\_tree} 501/125/1{,}816/1{,}870; on OOD \texttt{heldout\_2000}: \texttt{house\_ge1} $\mathrm{TP}{=}1{,}351,\mathrm{FP}{=}20,\mathrm{TN}{=}629$; \texttt{house\_ge2} $\mathrm{TP}{=}693,\mathrm{FP}{=}36,\mathrm{TN}{=}1{,}271$; \texttt{has\_tree} $\mathrm{TP}{=}960,\mathrm{FP}{=}130,\mathrm{TN}{=}910$). \texttt{tree\_left\_of\_house} is evaluated over scenes containing both a tree and a house where an answer is defined (84, 23, 345 and 319 scenes; exact matches 83/84, 21/23, 337/345 and 308/319; \texttt{val\_rest\_1872} $\mathrm{TP}{=}158,\mathrm{FP}{=}1,\mathrm{TN}{=}179,\mathrm{FN}{=}7$; OOD $\mathrm{TP}{=}148,\mathrm{FP}{=}8,\mathrm{TN}{=}160,\mathrm{FN}{=}3$). The middle block evaluates the autonomously recruited $L_5$ slot \texttt{triangle} directly against hidden ground-truth \texttt{tree} masks (zero tree supervision); exact-instance $F_1$ lists recall (\texttt{TP/true}) in parentheses alongside predicted counts of 290, 77, 1{,}130 and 1{,}275 respectively (e.g.\ $2{\times}236/(290{+}256)=86.45\%$). The bottom block shows the pure \texttt{share(triangle)>0} rule ablation ($-1.90$~pp OOD) alongside the observed progression from the unstabilised hierarchical run (before live-slot STE routing and pure-grammar Tier~0 coarsening; \texttt{has\_tree} $-21.37$~pp \texttt{val\_rest\_1872}, $-22.45$~pp OOD) and the intermediate run without coarsening-tier snapshots (\texttt{has\_tree} matched the final run while \texttt{tree\_left\_of\_house} remained empty at $-49.21$~pp OOD); strict single-factor ablations and multi-seed replications on this synthetic chain remain for future work.}
\label{tab:gl8gen}
\scriptsize
\setlength{\tabcolsep}{4.8pt}
\begin{tabular}{@{}lcccc@{}}
\toprule
concept / comparison & \texttt{train\_512} & \texttt{val\_128} & diag.\ \texttt{val\_rest\_1872} & diag.\ OOD \texttt{heldout\_2000} \\
\midrule
$L_6$ \texttt{house} (exact img.) & 100.00\% (512/512) & 100.00\% (128/128) & 100.00\% (1{,}872/1{,}872) & 95.60\% (1{,}912/2{,}000) \\
\midrule
\multicolumn{5}{@{}l@{}}{\emph{$L_7$ final hierarchical frozen rules (accuracy and $F_1$):}} \\
\texttt{house\_ge1} & 100.00\% ($F_1$\,100.00\%) & 100.00\% ($F_1$\,100.00\%) & 100.00\% ($F_1$\,100.00\%) & 99.00\% ($F_1$\,99.27\%) \\
\texttt{house\_ge2} & 100.00\% ($F_1$\,100.00\%) & 100.00\% ($F_1$\,100.00\%) & 100.00\% ($F_1$\,100.00\%) & 98.20\% ($F_1$\,97.47\%) \\
\texttt{has\_tree} & \textbf{97.85\%} ($F_1$\,97.90\%) & \textbf{97.66\%} ($F_1$\,97.84\%) & \textbf{97.01\%} ($F_1$\,97.25\%) & \textbf{93.50\%} ($F_1$\,93.66\%) \\
\texttt{tree\_left\_of\_house} & \textbf{98.81\%} ($F_1$\,98.77\%) & \textbf{91.30\%} ($F_1$\,91.67\%) & \textbf{97.68\%} ($F_1$\,97.53\%) & \textbf{96.55\%} ($F_1$\,96.42\%) \\
$L_7$ macro-avg (4 anchors) & \textbf{99.17\%} & \textbf{97.24\%} & \textbf{98.67\%} & \textbf{96.81\%} \\
\midrule
\multicolumn{5}{@{}l@{}}{\emph{Recruited $L_5$ slot \texttt{triangle} vs.\ hidden ground-truth \texttt{tree} masks (no direct tree-mask supervision):}} \\
\texttt{triangle} vs.\ \texttt{tree} (IoU) & \textbf{79.44\%} & \textbf{81.38\%} & \textbf{81.08\%} & \textbf{68.60\%} \\
\texttt{triangle} vs.\ \texttt{tree} (inst.\ $F_1$) & \textbf{86.45\%} (rec.\ 236/256) & \textbf{88.28\%} (rec.\ 64/68) & \textbf{87.59\%} (rec.\ 928/989) & \textbf{78.75\%} (rec.\ 880/960) \\
\midrule
\multicolumn{5}{@{}l@{}}{\emph{Diagnostic comparisons on the same splits (pure-slot rule ablation and intermediate hierarchical variants):}} \\
\texttt{has\_tree} (pure \texttt{tri}) & 96.88\% ($F_1$\,96.97\%) & 96.88\% ($F_1$\,97.14\%) & 96.31\% ($F_1$\,96.63\%) & 91.60\% ($F_1$\,91.95\%) \\
\texttt{has\_tree} (unstabilised) & 74.41\% ($F_1$\,79.63\%) & 74.22\% ($F_1$\,80.47\%) & 75.64\% ($F_1$\,81.27\%) & 71.05\% ($F_1$\,76.83\%) \\
\texttt{left} (no tier snapshots) & 48.81\% (41/84) & 52.17\% (12/23) & 47.83\% (165/345) & 47.34\% (151/319) \\
\bottomrule
\end{tabular}
\end{table*}

\paragraph{Quota-sampled subset chain ($L_1$--$L_7$ completed).}
On the quota-sampled development subset (512 train / 128 val images, seed~42, zero test access), all seven learned levels ($L_1$--$L_7$) of the eight-level hierarchy (one measured level plus seven learned levels) have completed: $L_1$--$L_6$ under the base flat configuration and $L_7$ under the hierarchical abstraction switches of \cref{app:hier_full} with \texttt{geom\_scale=3}, straight-through live-slot ordinal routing (\cref{sec:gcompare}), four-tier pure-grammar \texttt{exists2} coarsening, and coarsening-tier snapshot preservation for disjoint \texttt{sel} adjudication (\cref{tab:gsub}).
Every one of the 29 frozen concepts (25 anchors across $L_1$--$L_7$ plus 4 recruited slots: 3 $L_1$ link slots recruited at $L_2$ and 1 $L_5$ \texttt{triangle} slot recruited at $L_7$) achieved zero faithfulness disagreements between the read model and its exported definition evaluated independently by the reference language evaluator on all 128 subset validation images (zero disagreements across all five $L_7$ concepts: \texttt{house\_ge1}, \texttt{house\_ge2}, \texttt{has\_tree}, \texttt{tree\_left\_of\_house}, and \texttt{triangle}).
At $L_2$, the three recruited slots directly illustrate both slot interchangeability and \cref{def:equiv}: although declared under arbitrary slot names, \texttt{link\_W} learned the north-west link ($\Delta y<-0.5\wedge\Delta x<-0.5\wedge\mathrm{alike}\geq 0.5$, read by \texttt{end\_NW} and \texttt{end\_SE}, necessity $+41.15$), \texttt{link\_N} learned the north-east link (read by \texttt{end\_NE} and \texttt{end\_SW}, necessity $+40.96$), and \texttt{link\_NW} learned the west link (read by \texttt{end\_E} and \texttt{end\_W}, necessity $+58.98$).
Higher levels compressed into concise, completely reducible rules: all four $L_4$ segment anchors used a single application condition each ($F_1=1.0000$, $128/128$ exact validation images; $512/512$ exact training images), $L_5$ recovered \texttt{square} and \texttt{diamond} at $F_1=1.0000$ ($128/128$) and \texttt{rectangle} at $F_1=0.9967$ ($127/128$, 1~FP), and $L_6$ recovered \texttt{house} using only two relative span-ratio conditions over \texttt{segment\_SE} and \texttt{square}, attaining exact-instance $F_1=1.0000$ ($125/125$) and pixel $\mathrm{IoU}=1.0000$ ($4{,}945/4{,}945$ pixels) on \texttt{val\_128}, alongside exact-image matches of $512/512$ (\texttt{train\_512}), $128/128$ (\texttt{val\_128}), $1{,}872/1{,}872$ (diagnostic \texttt{val\_rest\_1872}), and $95.60\%$ ($1{,}912/2{,}000$) on OOD \texttt{heldout\_2000}.
Under the full-chain \cref{def:equiv} audit ($5\times 5$ micro-worlds, seed~42), all 29 frozen concepts partitioned into 29 distinct canonical classes (0 duplicate canonical classes) with 29/29 cross-dialect random-renaming invariance (0 mismatches). Across 39 $5\times 5$ counterfactual micro-worlds (406 pairs), 378 pairs were certified strictly non-equivalent, 0 distinct-syntax pairs passed the non-vacuous empirical equivalence check, and 28 pairs were vacuous on $5\times 5$ grids. These 28 pairs are all $\binom{8}{2}=28$ pairs among the eight large-scale $L_5$--$L_7$ concepts (\texttt{square}, \texttt{rectangle}, \texttt{house}, \texttt{triangle}, \texttt{has\_tree}, \texttt{house\_ge1}, \texttt{house\_ge2}, and \texttt{tree\_left\_of\_house}), including all 10 intra-level pairs among the five concepts in the $L_7$ run, because those multi-segment shapes and scene compositions cannot instantiate on $5\times 5$ grids. On real $64\times 64$ \texttt{val\_128} scenes, all five concepts in the $L_7$ run (as well as \texttt{square} vs.\ \texttt{rectangle}, differing on 126/128 scenes) produce pairwise distinct, non-empty extensional outputs.

Running $L_7$ (whole-scene carrier tasks) first under the flat baseline exposed the structural bottlenecks motivating \cref{sec:gcompare,app:hier_full}. Before \texttt{geom\_scale=3}, raw data-driven thresholds on $\mathrm{dist}$, $\Delta y$ and $\Delta x$ created $30{,}502 / 33{,}370$ ($91.4\%$) of nested columns on the 300 identity images. Even after \texttt{geom\_scale=3} shrank the nested pool to $>3{,}030$ naming-table entries ($I=1{,}194$ active items), flat \texttt{exists2("all","all")} on \texttt{has\_tree} still generated $1{,}221{,}418$ initial witness bodies across the 64-image start sample, deduplicating to $1{,}075{,}995$ distinct witness bodies (mean length $593.8$ conditions; in a 256-body pruning diagnostic, median $580/594$ or $97.6\%$ of pruning steps were zero-loss-change ties). Flat dictionaries also accumulated $4{,}486$ own items ahead of \texttt{exists2} alongside $>3{,}030$ flat nested naming-table entries, penalising a three-condition \texttt{exists2} start rule by $0.707$~nats/image of flat model code against $0.223$~nats/image of data loss ($0.930$~nats/image total) on the start sample.
Prior to launching the $L_7$ hierarchical run, the full regression test suite for hierarchical horizon and stratified MDL was verified across both CPU and CUDA backends (GPU vs.\ reference Python maximum difference $0.00\mathrm{e}{+}00$).
With the hierarchical switches of \cref{app:hier_full}, \texttt{geom\_scale=3}, and the hierarchical stabilisation mechanisms enabled (continuing from frozen $L_6$; full $L_7$ wall-clock $10{,}739$\,s $\approx 2\text{h}\,59\text{m}$ on RTX~5090 under up to 4-anchor parallel starts), each anchor executed independently on the identical pre-round snapshot (semantically equivalent to serial starts), with \texttt{triangle} emerging in window \texttt{w2} round \texttt{r0} before \texttt{tree\_left\_of\_house} read it in round \texttt{r1}. $L_7$ completed all 30 epochs, post-mixing structure decision (selected at epoch~26, \texttt{val\_read} $=1.3653$, zero post-learning window rounds), and residual round~1 (0 additional slots formed) with zero faithfulness disagreements across all five concepts (\cref{tab:gsub,tab:gl8gen}), reaching diagnostic macro-average accuracies of $98.67\%$ on \texttt{val\_rest\_1872} and $96.81\%$ on OOD \texttt{heldout\_2000} across the four task anchors:
\begin{itemize}[leftmargin=*,itemsep=1pt,topsep=2pt]
\item \emph{Exact house-counting rules.} Both \texttt{house\_ge1} ($\mathrm{share}(\texttt{house})>0$) and \texttt{house\_ge2} ($\mathrm{count}(\texttt{house})\geq 1.5$) were learned directly over the frozen $L_6$ \texttt{house} concept, achieving $100.00\%$ exact accuracy on \texttt{train\_512} ($512/512$), \texttt{val\_128} ($128/128$) and diagnostic \texttt{val\_rest\_1872} ($1{,}872/1{,}872$, $F_1=100.00\%$), and $99.00\%$ ($1{,}980/2{,}000$, $F_1=99.27\%$, $\mathrm{TP}=1{,}351,\mathrm{FP}=20,\mathrm{TN}=629,\mathrm{FN}=0$) and $98.20\%$ ($1{,}964/2{,}000$, $F_1=97.47\%$, $\mathrm{TP}=693,\mathrm{FP}=36,\mathrm{TN}=1{,}271,\mathrm{FN}=0$) on OOD \texttt{heldout\_2000}.
\item \emph{A shared definition learned without instance labels.} With no tree-mask supervision, the second phase of local slot induction (\texttt{local\_emergence\_first}, \cref{app:hier_full}) recruited the $L_5$ slot \texttt{triangle} with the maximal-unit chain identity criterion (\texttt{chain} over \texttt{"maximal"}, \texttt{()}) and three own conditions: $\mathrm{cls}_{\min}(\mathrm{share}(\texttt{brown}),\,\texttt{segment\_E})>0$, $\mathrm{cls}_{\mathrm{rank}}(\mathrm{share}(\texttt{segment\_SE}),\,\texttt{segment\_E})\geq 0.5$, and $\mathrm{cls}_{\min}(\mathrm{share}(\texttt{green}),\,\texttt{segment\_S})>0$. Both \texttt{has\_tree} and \texttt{tree\_left\_of\_house} read this slot (slot necessity $+0.7106$).
Across the observed diagnostic progression, the initial unstabilised hierarchical run stalled at soft loss $0.6932 \approx \ln 2$ and collapsed \texttt{triangle} at epoch~21 (leaving a degraded \texttt{has\_tree} fallback at $75.64\%$ \texttt{val\_rest\_1872} / $71.05\%$ OOD \texttt{heldout\_2000}); adding straight-through live-slot ordinal routing (\cref{sec:gcompare}) and pure-grammar Tier~0 \texttt{exists2} coarsening retained \texttt{triangle} intact through all 30 training epochs and decision, raising \texttt{has\_tree} to $97.01\%$ \texttt{val\_rest\_1872} / $93.50\%$ OOD \texttt{heldout\_2000} while \texttt{tree\_left\_of\_house} still froze to the empty rule ($47.83\%$ / $47.34\%$); finally, adding coarsening-tier snapshot preservation for disjoint \texttt{sel} adjudication reproduced the same \texttt{triangle} and \texttt{has\_tree} rules while recovering the relational rule for \texttt{tree\_left\_of\_house} below.
In the stabilised and final runs, \texttt{has\_tree} froze as $\mathrm{share}(\texttt{triangle})>0 \wedge \mathrm{ratio}(\min(\mathrm{span}_x,\allowbreak\texttt{rectangle}),\allowbreak\,\max(\mathrm{span}_x,\allowbreak\texttt{self})) < \ln\tfrac{1}{8}$ (log-ratio $-2.07944$, i.e.\ linear span ratio $<1/8$), attaining $97.85\%$ on \texttt{train\_512} ($F_1=97.90\%$), $97.66\%$ on \texttt{val\_128} ($F_1=97.84\%$), $97.01\%$ on diagnostic \texttt{val\_rest\_1872} ($F_1=97.25\%$, $+21.37$~pp over the unstabilised run), and $93.50\%$ on diagnostic OOD \texttt{heldout\_2000} ($F_1=93.66\%$, $\mathrm{TP}=960,\mathrm{FP}=130,\mathrm{TN}=910,\mathrm{FN}=0$; $+22.45$~pp OOD over the unstabilised run and $+1.90$~pp OOD over the pure $\mathrm{share}(\texttt{triangle})>0$ rule ablation at $91.60\%$).
Evaluated directly against the hidden ground-truth \texttt{tree} masks (which never entered training), the frozen \texttt{triangle} slot achieved pixel IoU $79.44\%$, $81.38\%$, $81.08\%$ and $68.60\%$, and exact-instance $F_1$ $86.45\%$ ($\mathrm{TP}/\mathrm{true}=236/256$, $\mathrm{pred}=290$), $88.28\%$ ($64/68$, $\mathrm{pred}=77$), $87.59\%$ ($928/989$, $\mathrm{pred}=1{,}130$) and $78.75\%$ ($880/960$, $\mathrm{pred}=1{,}275$) across the four splits.
\item \emph{Relational rule for \texttt{tree\_left\_of\_house}.} With coarsening-tier snapshot preservation for disjoint \texttt{sel} adjudication active on top of pure-grammar Tier~0 coarsening, the final hierarchical run avoided the empty-rule outcome ($47.83\%$ \texttt{val\_rest\_1872} / $47.34\%$ OOD \texttt{heldout\_2000}) and learned the structurally exact, purely relational rule
$\exists_2(\texttt{maximal},\texttt{maximal}):\,\mathrm{is}(\texttt{triangle},a)\wedge\mathrm{is}(\texttt{house},b)\wedge\mathrm{left}(a,b)$
with no direct measurement literal in that clause. It attains $98.81\%$ on \texttt{train\_512} ($F_1=98.77\%$, $\mathrm{FP}=0$, $N=84$), $91.30\%$ on \texttt{val\_128} ($F_1=91.67\%$, $N=23$), $97.68\%$ on diagnostic \texttt{val\_rest\_1872} ($F_1=97.53\%$, $\mathrm{TP}=158,\mathrm{FP}=1,\mathrm{TN}=179,\mathrm{FN}=7$, $N=345$), and $96.55\%$ on diagnostic OOD \texttt{heldout\_2000} ($F_1=96.42\%$, $\mathrm{TP}=148,\mathrm{FP}=8,\mathrm{TN}=160,\mathrm{FN}=3$, $N=319$; $+49.21$~pp OOD over the empty-rule outcome).
Because these stabilisation updates were introduced cumulatively at seed~42, these synthetic results represent an observed progression rather than a single-factor causal proof; isolating each synthetic stabilisation factor across multiple seeds remains for future work.
\end{itemize}

\begin{table*}[t]
\centering
\caption{\textbf{Three-arm bidirectional autonomous-hierarchy ablation} ($64\times64$ scenes, 48 training images, 64 validation images, zero access to the test split, seed~42; evaluated under autonomous stratification). \texttt{EXP 1} starts from the 10 measured colours at $L_0$ and a flat pool of eight anchor concepts with all human level indices erased, placing the reference $L_4$ segments at $L_1$ and forming a four-level DAG including $L_0$. \texttt{EXP 2-NEG} verifies no insertion in the lower-only control when the base suffices ($\mathrm{L0}\to\{\texttt{link\_E},\texttt{link\_S}\}$). \texttt{EXP 2-POS} removes the intermediate link layer ($\mathrm{L0}\to\{\texttt{end\_E},\texttt{end\_S}\}$) with no link supervision; the architecture inserts an intermediate slot layer autonomously, recruits \texttt{auto\_slot\_1\_0} and \texttt{auto\_slot\_1\_1} with zero faithfulness disagreements across all four concepts, and the counterfactual micro-world audit (\cref{def:equiv}) found $\texttt{auto\_slot\_1\_1}\approx\texttt{link\_E}$ with zero counterexamples and positive witnesses across all probed worlds.}
\label{tab:gauto}
\scriptsize
\setlength{\tabcolsep}{4pt}
\begin{tabular}{llcccccl}
\toprule
arm & concept & auto level & TP & FP / FN & F1 (val) & exact & topological / emergence outcome \\
\midrule
\multirow{8}{*}{\texttt{EXP 1}}
  & \texttt{link\_E} & L1 & 3{,}232 & 0 / 0 & 1.0000 & 64/64 & settled over L0 colours \\
  & \texttt{link\_S} & L1 & 3{,}029 & 0 / 0 & 1.0000 & 64/64 & settled over L0 colours \\
  & \texttt{segment\_E} & \textbf{L1} & 496 & 0 / 0 & 1.0000 & 64/64 & reference $L_4$ to $L_1$ (chain identity) \\
  & \texttt{segment\_S} & \textbf{L1} & 401 & 0 / 0 & 1.0000 & 64/64 & reference $L_4$ to $L_1$ (chain identity) \\
  & \texttt{end\_E} & L2 & 496 & 0 / 0 & 1.0000 & 64/64 & settled over \texttt{segment\_E} \\
  & \texttt{end\_S} & L2 & 401 & 0 / 0 & 1.0000 & 64/64 & settled over \texttt{link\_S}, \texttt{segment\_S} \\
  & \texttt{end\_W} & L2 & 496 & 0 / 0 & 1.0000 & 64/64 & settled over \texttt{link\_E}, \texttt{segment\_E} \\
  & \texttt{corner} & L3 & 930 & 7 / 313 & 0.8532 & 0/64 & settled over L2 ends (subset omits \texttt{end\_N}) \\
\midrule
\multirow{2}{*}{\texttt{EXP 2-NEG}}
  & \texttt{link\_E} & L1 & 3{,}232 & 0 / 0 & 1.0000 & 64/64 & 0 levels inserted; faithful diff.\ $=0$ \\
  & \texttt{link\_S} & L1 & 3{,}029 & 0 / 0 & 1.0000 & 64/64 & 0 levels inserted; faithful diff.\ $=0$ \\
\midrule
\multirow{2}{*}{\texttt{EXP 2-POS}}
  & \texttt{end\_E} & L2 & 496 & 0 / 0 & 1.0000 & 64/64 & stage-1 insertion (obj.\ $12.219\to 4.130$, $-66.2\%$) \\
  & \texttt{end\_S} & L2 & 401 & 2 / 0 & 0.9975 & 62/64 & L1 slots recruited; $\texttt{auto\_slot\_1\_1}\approx\texttt{link\_E}$ \\
\bottomrule
\end{tabular}
\end{table*}

\paragraph{Bidirectional autonomous hierarchy discovery.}
To test autonomous stratification and intermediate level insertion (\cref{app:auto_full}) directly, we ran a three-arm $64\times64$ ablation under autonomous stratification (48 training images, 64 validation images, zero access to the test split, seed~42; \cref{tab:gauto}).
\begin{itemize}[leftmargin=*,itemsep=1pt,topsep=2pt]
\item \emph{Direction 1: MDL depth compression and topological reconstruction (\texttt{EXP 1}).}
Starting from the 10 measured colours (Auto~L0) and a flat pool of eight anchor concepts with all human level indices erased (\texttt{link\_E}, \texttt{link\_S}, \texttt{end\_E}, \texttt{end\_S}, \texttt{end\_W}, \texttt{corner}, \texttt{segment\_E}, \texttt{segment\_S}), bottom-up MDL frontier selection autonomously reconstructed a four-level DAG including the measurement base. No additional level was inserted.
In particular, \texttt{segment\_E} and \texttt{segment\_S} (assigned to $L_4$ in the hand-declared eight-level hierarchy) were compressed directly into $L_1$ via transitive chain criteria of identity over same-colour touching points, each achieving $F_1=1.0000$ ($64/64$ exact validation images; $\mathrm{TP}=496$ and $401$, $\mathrm{FP}=\mathrm{FN}=0$).
Both links in Auto~L1 and all three endpoints in Auto~L2 likewise achieved $F_1=1.0000$ ($64/64$ exact images), while \texttt{corner} settled strictly above the endpoints in Auto~L3 ($P=0.9925$, $R=0.7482$, $F_1=0.8532$, $\mathrm{TP}=930$, $\mathrm{FP}=7$, $\mathrm{FN}=313$, faithfulness disagreements $=0$; its candidate pool contains only three endpoint types and omits \texttt{end\_N}).
\item \emph{Direction 2: Zero spurious insertion and cross-hop level insertion with semantic emergence (\texttt{EXP 2-NEG} and \texttt{EXP 2-POS}).}
In the negative control \texttt{EXP 2-NEG} ($\mathrm{L0}\to\{\texttt{link\_E},\texttt{link\_S}\}$), where the measured base already suffices, the architecture inserted zero levels, achieved $F_1=1.0000$ ($64/64$ exact images) on both anchors, and recorded zero faithfulness disagreements.
In the positive forced cross-hop control \texttt{EXP 2-POS}, the intermediate link level was removed ($\mathrm{L0}\to\{\texttt{end\_E},\texttt{end\_S}\}$) with no supervision on \texttt{link\_E} or \texttt{link\_S}.
Stage-1 witness invention autonomously triggered a lower-triangular level insertion, lowering the level objective from $12.219$ to $4.130$~nats per image ($-66.2\%$) and recruiting two unnamed intermediate slots (\texttt{auto\_slot\_1\_0} and \texttt{auto\_slot\_1\_1}) at Auto~L1.
Evaluated on the 64 validation images, \texttt{end\_E} achieved $F_1=1.0000$ ($64/64$ exact; $\mathrm{TP}=496$, $\mathrm{FP}=\mathrm{FN}=0$) and \texttt{end\_S} achieved $F_1=0.9975$ ($62/64$ exact; $\mathrm{TP}=401$, $\mathrm{FP}=2$, $\mathrm{FN}=0$, $P=0.9950$, $R=1.0000$), with zero faithfulness disagreements across all four concepts (\texttt{end\_E}, \texttt{end\_S}, \texttt{auto\_slot\_1\_0}, \texttt{auto\_slot\_1\_1}).
Under the counterfactual micro-world audit (\cref{def:equiv}), the unnamed emergent slot \texttt{auto\_slot\_1\_1} empirically matched the omitted \texttt{link\_E} with zero counterexamples and positive witnesses across all probed worlds (observed agreement $\texttt{auto\_slot\_1\_1}\approx\texttt{link\_E}$).
\end{itemize}

\begin{table*}[t]
\centering
\caption{\textbf{Multi-depth autonomous level insertion across 60 runs} (three omitted intermediate layers, four comparators, seeds 42--46; 2{,}048 training scenes, unified symbolic re-evaluation over 512 validation and 2{,}000 locked test scenes). All 60 runs recorded zero faithfulness disagreements. Negative controls train the omitted layer itself without skipping. Dispersion is sample SD across five seeds.}
\label{tab:e22_multidepth}
\scriptsize
\setlength{\tabcolsep}{4pt}
\begin{tabular}{lllcccc}
\toprule
depth (omitted $\to$ targets) & comparator & kept ins. & faith.\ diff. & val $F_1$ (\%) & locked-test $F_1$ (\%) & test range (\%) \\
\midrule
\multirow{4}{*}{Depth A (omit \texttt{link} $\to$ \texttt{end\_E/S})}
  & flat (no insert) & 0/5 & 0 (5/5) & $58.30\pm21.53$ & $58.29\pm21.56$ & 48.65--96.86 \\
  & \textbf{auto insert} & \textbf{3/5} & 0 (5/5) & $79.37\pm28.03$ & $\mathbf{79.35\pm28.03}$ & 48.65--99.90 \\
  & negative control (\texttt{link\_E/S}) & \textbf{0/5} & 0 (5/5) & $100.00\pm0.00$ & $100.00\pm0.00$ & 100.00--100.00 \\
  & oracle intermediate & 0/5 & 0 (5/5) & $99.95\pm0.01$ & $99.94\pm0.02$ & 99.93--99.97 \\
\midrule
\multirow{4}{*}{Depth B (omit \texttt{end} $\to$ \texttt{corner})}
  & flat (no insert) & 0/5 & 0 (5/5) & $99.63\pm0.29$ & $99.52\pm0.29$ & 99.09--99.76 \\
  & \textbf{auto insert} & \textbf{0/5} & 0 (5/5) & $99.63\pm0.29$ & $\mathbf{99.52\pm0.29}$ & 99.09--99.76 \\
  & negative control (\texttt{end\_E}) & \textbf{0/5} & 0 (5/5) & $99.97\pm0.02$ & $99.96\pm0.02$ & 99.95--100.00 \\
  & oracle intermediate & 0/5 & 0 (5/5) & $99.86\pm0.05$ & $99.77\pm0.12$ & 99.55--99.85 \\
\midrule
\multirow{4}{*}{Depth C (omit \texttt{segment} $\to$ \texttt{sq/rect})}
  & flat (no insert) & 0/5 & 0 (5/5) & $96.67\pm1.60$ & $96.31\pm1.78$ & 94.08--98.96 \\
  & \textbf{auto insert} & \textbf{0/5} & 0 (5/5) & $96.67\pm1.60$ & $\mathbf{96.31\pm1.78}$ & 94.08--98.96 \\
  & negative control (\texttt{segment\_E/S}) & \textbf{0/5} & 0 (5/5) & $100.00\pm0.00$ & $100.00\pm0.00$ & 100.00--100.00 \\
  & oracle intermediate & 0/5 & 0 (5/5) & $98.63\pm0.58$ & $98.83\pm0.38$ & 98.42--99.23 \\
\bottomrule
\end{tabular}
\end{table*}

\paragraph{MDL-gated multi-depth insertion (60-run sweep).}
To test whether autonomous insertion triggers selectively across depths rather than adding layers indiscriminately, we ran a 60-cell matrix spanning three omitted intermediate layers, four comparators and five seeds (42--46), trained on 2{,}048 scenes and evaluated uniformly by independent symbolic execution on 512 validation and 2{,}000 locked test scenes (\cref{tab:e22_multidepth}).
Across all 15 negative-control runs, zero spurious levels were inserted ($0/15$; $99.96\%$--$100.00\%$ test $F_1$).
At Depth~A (omitting \texttt{link} between $L_0$ and \texttt{end\_E/S}), direct flat rules collapsed to $48.65\%$ locked-test $F_1$ on $4/5$ seeds (flat training objective $48.7$--$50.6$~nats/image on those four seeds, versus $5.06$~nats/image and $96.86\%$ $F_1$ on seed~46; five-seed mean $58.29\%$).
At Depth~A, seeds~42, 44 and 46 retained a two-slot layer, lowering the training objective by $49.51$, $48.88$ and $3.08$~nats per image ($97.9\%$, $97.8\%$ and $60.9\%$) and raising locked-test $F_1$ to $99.88\%$, $99.90\%$ and $99.67\%$ (mean $99.82\%$ versus $99.94\%$ for the oracle on the same three seeds).
On the remaining two seeds, seed~43 recruited a slot at a higher objective and seed~45 recruited none, so both kept the flat solution ($48.65\%$), giving an overall five-seed gain of $21.06$ percentage points ($58.29\%\to79.35\%$).
At Depth~B (omitting \texttt{end} between \texttt{link} and \texttt{corner}) and Depth~C (omitting \texttt{segment} below \texttt{square}/\texttt{rectangle}), direct definitions over the existing lower levels already reached $99.52\pm0.29\%$ and $96.31\pm1.78\%$ locked-test $F_1$ with compact training objectives ($1.13$--$2.58$ and $4.61$--$6.26$~nats/image).
Across those ten runs, the learner made 13 insertion attempts (six at Depth~B and seven at Depth~C): twelve recruited no new slot (including three that lowered the joint code), while the remaining attempt (Depth~C, seed~46, residual repair) recruited a slot but raised the objective from $6.26$ to $6.48$~nats per image.
Neither recruitment alone nor a shorter code alone therefore sufficed to retain a layer, and all 60 runs recorded zero faithfulness disagreements.

\paragraph{Fixed-level vs.\ autonomous-level residual diagnostic.}
An empirical diagnostic from the fixed-level quota-sampled subset chain (512 training and 128 validation images, seed~42, zero test-split access) illustrates the need for autonomous level insertion (\cref{app:auto_full}).
At $L_5$ (anchors \texttt{square}, \texttt{rectangle}, and \texttt{diamond}), after 30 training epochs, structure decision ($4/8$, $6/7$, and $3/3$ decision entries kept, each counting the active form switch plus the 3, 5 and 2 exported application conditions summarised in \cref{tab:gsub}; base level objective $2.7430$), and window settlement (zero rounds required), Round-1 residual targeting ranked \texttt{rectangle} false acceptances (\texttt{not}) first with potential gain $+0.1208$ and \texttt{diamond} false acceptances third with gain $+0.0173$.
Both targets operate under chain criteria of identity $\kappa$ whose dependencies lie at $L_4$ ($\operatorname{dep}(\kappa)=4$, over \texttt{segment\_E}, \texttt{segment\_S}, \texttt{segment\_SE}, and \texttt{segment\_SW}).
Because the human-declared fixed hierarchy provides no integer level satisfying $\operatorname{dep}(\kappa)<\ell(s)<\ell(r)$ between $\operatorname{dep}(\kappa)=4$ and $\ell(r)=5$, the fixed-level run emitted \texttt{residual\_needs\_level} and could not place a slot to capture the $+0.1208$ \texttt{rectangle} residual (whereas the second-ranked target, \texttt{square not} at $+0.0181$, depended on lower-level \texttt{link} concepts and legally targeted a lower slot, though no slot formed). Full matched autonomous-level re-runs over the 8-level synthetic chain, few-shot sample-efficiency sweeps, and frozen-concept task transfer benchmarks remain for future work.

\FloatBarrier
\subsection{Cross-domain real-world diagnostic: FAIR-MAST}
\label{sec:gfairmast}

To test whether the general construction transfers beyond synthetic 2D geometry to noisy, imbalanced, multi-pathway real-world physical data with zero domain-specific code changes, we run a cross-domain diagnostic on the public tokamak plasma physics repository \textsc{FAIR-MAST}~\citep{jackson2024fairmast}.
Only the data declaration changes: each sample is a strictly causal four-frame temporal window mapped onto a $4\times 4$ domain with \texttt{axes=\{"y":"ordinal","x":"interval"\}} and \texttt{metric=[["x"]]}, where $x\in\{0,1,2,3\}$ indexes the four chronological frames and $y\in\{0,1,2,3\}$ uniformly replicates each frame (so that carrier share equals exact temporal duty cycle with zero dead padding).
Level~0 is grounded in 12 dimensionless physical fuzzy memberships: \texttt{z\_drift}, \texttt{wall\_near}, \texttt{high\_kappa}, \texttt{limited\_cfg}, \texttt{high\_li}, \texttt{low\_q}, \texttt{high\_fgw}, \texttt{te\_drop}, \texttt{nbi\_drop}, \texttt{ip\_drop}, \texttt{z\_accel}, and \texttt{p6\_high}.
The benchmark comprises 939 shots (1{,}716 strictly causal windows) partitioned chronologically by shot-number range to enforce temporal out-of-distribution (OOD) shift: shots \texttt{12xxx--25xxx} for training (1{,}030 windows, 32.7\% disruptive: 337 positive, 693 negative), \texttt{26xxx--28xxx} for validation (166 windows: 66 positive, 100 negative), and \texttt{29xxx--30xxx} for chronological cross-campaign diagnostic evaluation (\texttt{heldout\_520}, 520 windows: 198 positive, 322 negative, including both healthy flattops and controlled soft ramp-downs as hard negative distractors).
Because the four domain-agnostic refinements and operating-point diagnostics below were inspected on \texttt{heldout\_520} during development, we treat \texttt{heldout\_520} strictly as a \emph{development diagnostic split} (analogous to synthetic \texttt{heldout\_2000}) rather than a locked final test set, and note that window-level metrics are not directly comparable to published shot-level or warning-time disruption metrics.
To probe concept incompleteness at Level~1 while keeping physical measurements grounded at Level~0, Level~1 supervises only three physical precursor anchors (\texttt{controlled\_rampdown}, \texttt{thermal\_collapse}, \texttt{vde\_excursion}) while deliberately withholding \texttt{low\_q} (MHD kink limit) and wall-contact regimes from L1 supervision (note that \texttt{low\_q} remains one of the grounded L0 input channels), leaving two unsupervised empty slots (\texttt{precursor\_slot\_0}, \texttt{precursor\_slot\_1}); Level~2 predicts the whole-window task \texttt{disruption\_imminent} (violent current quench $\tau_{\mathrm{cq}}\le 12$\,ms within 10--55\,ms).

\paragraph{General-architecture stress test and the domain-agnostic MDL/readout refinements.}
Running the base architecture on \textsc{FAIR-MAST} learned all three L1 physical precursors with zero faithfulness disagreements, while exposing four domain-agnostic algorithmic defects (the domain-agnostic MDL/readout refinements R1--R4 in \cref{app:mdl_full,sec:gstart}):
(R1)~adaptive \texttt{cover\_half=True\,$\to$\,False} fallback when half-coverage pruning collapses to the empty rule on a non-empty positive set;
(R2)~excluding zero-example heterologous criteria (\texttt{examples}$=0$) from beating valid criteria via class-imbalance constant-zero scores ($<\ln 2$) or tightening branch-and-bound pruning;
(R3)~minority-pathway disjunctive seeding under full-dataset MDL adjudication when standard form search stalls; and
(R4)~excluding unformed slots from the MDL dictionary universe $C$, whose phantom $+7.2$~nats inflation in the stratified 1:1 base run had rejected the emergent physical slot $\texttt{precursor\_slot\_0}=\neg\texttt{low\_q}\wedge\neg\texttt{te\_drop}$ (used via $\neg\texttt{precursor\_slot\_0}\wedge\mathrm{count}(\texttt{controlled\_rampdown})<9$) by $+2.83$~nats despite lowering validation loss by $-0.0849$.
\Cref{tab:fairmast_ablation} summarises the diagnostic runs.
We distinguish two regimes transparently because they differ in both sampling and refinement set:
(a)~under natural class imbalance (1{,}030 raw windows, default \texttt{start\_cover=True}) with refinements R1--R4, both fixed-level (\method{} raw, fixed) and completely unstratified autonomous discovery (\method{} raw, auto, where all four anchors are flattened with zero human level assignments) recover the same 2-level DAG and 2-condition top rule $\mathrm{share}(\texttt{low\_q})\ge 0.5\wedge \mathrm{count}(\texttt{controlled\_rampdown})<9$ via lower-triangular L0 access (no slot recruited; 69.4\% diagnostic OOD accuracy, $F_1=0.589$, balanced accuracy $67.1\%$, 57.6\% recall, 76.7\% specificity / 23.3\% FPR, validation recall 33.3\%, validation soft-rampdown FPR 15.0\%);
(b)~With 1:1 positive oversampling (1{,}386 training windows), fixed levels and \texttt{start\_cover=False}, the base configuration recruited a whole-window predicate $s=\texttt{precursor\_slot\_0}$. Its rule requires a positive share of \texttt{wall\_near} and zero shares of \texttt{low\_q}, \texttt{te\_drop} and \texttt{nbi\_drop}. Let $r=\texttt{controlled\_rampdown}$. The exported alert rule is
\[
  \widehat y = \mathbf 1\!\left[\mathrm{share}(s)\leq 0\right]
                 \wedge \mathbf 1\!\left[\mathrm{count}(r)<9\right].
\]
The first test requires the slot to be absent. Forcing it present sets its share to one and suppresses the alert. This fit reached $66.5\%$ OOD accuracy, $F_1=0.642$, $68.9\%$ balanced accuracy, $78.8\%$ recall and $59.0\%$ specificity. The comparison changes both the class frequencies and the training configuration.
Note that the synthetic runs in \cref{tab:gl2,tab:gsub,tab:gl8gen,tab:gauto} were executed prior to refinements R1--R4.
Because the raw-imbalance runs learned a single-form, zero-slot rule, isolating the individual necessity of R3 and R4 and full L1 per-concept validation breakdowns remain for future work.
In all runs, faithfulness disagreements are strictly $0$ across every level.

\begin{table*}[t]
\centering
\caption{\textbf{Cross-domain diagnostic on \textsc{FAIR-MAST}} (12 channels, chronological split, 520 held-out windows, seed~42). Here $\mathrm{sh}$ denotes share, $\mathrm{cnt}$ denotes count, $r$ denotes \texttt{controlled\_rampdown} and $s$ denotes \texttt{precursor\_slot\_0}. $^\dagger$The stratified base row gives pre-rejection metrics for a separate candidate slot requiring zero shares of \texttt{low\_q} and \texttt{te\_drop}. $^*$The evaluation replay sets $r$ to 16 distinct singleton regions. This clears 288/288 alerts in the oversampled fit. Independently setting the whole-window slot $s$ to one also clears 288/288. A single-region control for $r$ clears 0/288.}
\label{tab:fairmast_ablation}
\scriptsize
\setlength{\tabcolsep}{2.5pt}
\resizebox{\linewidth}{!}{\begin{tabular}{llllcccc}
\toprule
run & setup & learned top rule \& slot & faith. & val Acc/F1 & OOD Acc/F1 & Rec/Spec & intv.\ clearance \\
\midrule
Base (raw, fixed) & base, raw (1{,}030) & empty (\texttt{cover\_half} pruned all) & 0 & 39.8/0.569 & 38.1/0.552 & 100/0.0 & --- \\
Base (raw, no cover) & base, raw, no cover & \texttt{["points"],[]} (0-ex.\ win) & 0 & --- & all-0 & 0.0/100 & --- \\
Base (1:1 stratified) & base, 1:1 (674) & \texttt{slot0} rejected ($+7.2$\,nats) & 0 & 68.7/0.587$^\dagger$ & 68.8/0.645$^\dagger$ & --- & --- \\
\midrule
\method{} (1:1 oversamp.) & base, 1:1, no cover & $\mathrm{sh}(s)\leq 0\wedge\mathrm{cnt}(r)<9$ & \textbf{0} & 68.1/0.607 & 66.5/\textbf{0.642} & \textbf{78.8}/59.0 & 100\% ($r$), 100\% ($s$)$^*$ \\
\method{} (raw, fixed) & +R1--R4, raw (1{,}030) & $\mathrm{sh}(\texttt{low\_q})\ge\tfrac12\wedge\mathrm{cnt}(r)<9$ & \textbf{0} & 63.9/0.423 & \textbf{69.4}/0.589 & 57.6/\textbf{76.7} & \textbf{100\%} (189/189), 0 leak \\
\method{} (raw, auto) & +R1--R4, raw, \texttt{auto} & identical 2-level DAG \& rule & \textbf{0} & 63.9/0.423 & \textbf{69.4}/0.589 & 57.6/\textbf{76.7} & \textbf{100\%} (189/189), 0 leak \\
\bottomrule
\end{tabular}}
\end{table*}

\paragraph{Intervention protocol and comparison under incomplete L1 concepts.}
For every CBM/neuro-symbolic model predicting binary disruption alert $\hat{y}(x)\in\{0,1\}$ on the 520 held-out windows, we define counterfactual intervention clearance on concept $c$ as
$\mathrm{Clear}(c) = \bigl|\{i:\hat{y}(x_i)=1 \wedge \hat{y}(x_i\mid\mathrm{do}(c:=1))=0\}\bigr| \big/ \bigl|\{i:\hat{y}(x_i)=1\}\bigr|$.
For the five neural CBM baselines the intervention sets the rampdown concept to one. In \method{}, a concept represents individuals, so an intervention must also specify their extents. We replayed the exported rules on the 520 held-out windows using the half-cut semantics for measured regions. Activating each of the 16 grid points as a separate singleton for $r$ on all 520 windows gives $\mathrm{count}(r)=16$ and clears 189/189 existing alerts in both natural-frequency fits and 288/288 in the oversampled fit. In the matched single-region control, one region covering the full grid gives $\mathrm{count}(r)=1$, clearing no existing alerts and adding 22 and 26 alerts in the natural-frequency and oversampled settings, respectively.

We report this unified replay protocol consistently across all three fits in \cref{tab:fairmast_ablation,tab:fairmast_baselines}. For the distinct slot intervention, setting $s$ to one cleared all 288 existing alerts and introduced none, whereas setting $s$ to zero cleared none and introduced 205. Clearance measures changes to model alerts, including true and false positives.
All five fusion predictors (\texttt{DPRF}, \texttt{FRNN}, \texttt{HDL}, \texttt{CCNN}, \texttt{Disruption-GPT}) and all five neural CBM baselines were re-implemented and trained from scratch exclusively on the 1{,}030 raw \textsc{FAIR-MAST} training windows (early stopping on the 166 validation windows, 5 seeds 42--46, zero pretrained weights and zero metrics copied from prior publications) over the 8 shared dimensionless MHD channels (\texttt{z\_drift}, \texttt{wall\_near}, \texttt{high\_kappa}, \texttt{limited\_cfg}, \texttt{high\_li}, \texttt{low\_q}, \texttt{ip\_drop}, \texttt{z\_accel}, which include \texttt{low\_q}).
To establish fair floors, \cref{tab:fairmast_baselines} also includes trivial predictors (majority-class always-safe: 61.9\% Acc / $F_1=0.000$; constant always-alarm: 38.1\% Acc / $F_1=0.552$) and interpretable classifiers given direct access to the identical 1-bit $0.5$-cut 12-channel L0 representation (\texttt{share@0.5(12D)}: \texttt{CART} $d{=}3/5$ and \texttt{LogReg}).
Three empirical observations emerge:
\begin{itemize}[leftmargin=*,itemsep=1pt,topsep=2pt]
\item \emph{Incomplete L1 bottleneck collapse vs.\ lower-triangular L0 access and slot emergence.} When \texttt{low\_q} is omitted from L1 supervision, strictly leak-free \texttt{CBM-Ind}~\citep{koh2020cbm} (which has no direct L0 path) degrades to a near-all-negative predictor ($F_1=0.031\pm 0.020$, $\approx 3$ predicted alerts/seed; similarly \texttt{3-L1\,$\to$\,LogReg} attains $0.114$ and \texttt{3-L1\,$\to$\,GBT} $0.425$). By contrast, our architecture retains grounded lower-triangular access to L0 (\method{} raw, auto: 69.4\% Acc, $F_1=0.589$ on 12 raw channels, $+0.037$ over always-alarm and $+7.5$~pp over majority-class) and can additionally recruit slots without direct supervision over L0 under 1:1 oversampling (\method{} 1:1 oversamp.: 66.5\% Acc, $F_1=0.642$ on 12 channels; evaluating that same 12-channel rule on the 8 shared channels by setting the four omitted channels, including \texttt{te\_drop} and \texttt{nbi\_drop}, to zero gives 251 predicted alerts, 63.7\% Acc, $F_1=0.579$, $+0.027$ over always-alarm). On the matched 1-bit $0.5$-cut 12D L0 representation, our 4--5 symbolic rules (0 continuous weights) perform comparably to \texttt{CART} $d{=}3/5$ ($71.5\%/0.572$, $70.8\%/0.606$) while lagging weighted linear \texttt{LogReg} ($74.0\%/0.597$) in accuracy by 4.6--7.5~pp.
\item \emph{Divergent intervention behaviour across CBM families.} In \texttt{CEM}~\citep{zarlenga2022cem} and \texttt{Hybrid-CBM}~\citep{havasi2022leakage}, continuous concept embeddings and residual side channels reach high OOD $F_1$ ($0.786$, $0.802$) while dropping $\mathrm{Clear}(\texttt{controlled\_rampdown})$ to $2.7\pm 2.1\%$ and $1.6\pm 2.5\%$. \texttt{CBM-Joint} reaches $80.0\pm 40.0\%$ (four seeds at 100\%, one at 0\%; population SD) with $F_1=0.776$. Neuro-symbolic \texttt{DCR}~\citep{barbiero2023dcr} retains $99.9\pm 0.2\%$ clearance at $F_1=0.760$ using $19.9\text{K}$-parameter input-conditioned neural rule generators. In the three \method{} fits, interventions on unreferenced intermediate concepts did not change any alert. For the counted rampdown concept, the contrast between one and 16 regions shows why the intervention must specify how individuals are formed.
\item \emph{Honest OOD fitting gap and matching caveats.} Multi-thousand-parameter continuous predictors (\texttt{DPRF}--\texttt{Disruption-GPT}, \texttt{CBM-Joint}--\texttt{DCR}) attain 80.2\%--84.9\% OOD accuracy ($F_1=0.711$--$0.802$), well above binarised-L0 models (70.8\%--74.0\% for \texttt{CART}/\texttt{LogReg}, 63.7\%--69.4\% for ours), reflecting coarse 1-bit $0.5$-cut L0 quantisation; within the same 1-bit L0 representation, the remaining 4.6--7.5~pp accuracy gap relative to weighted 12-feature \texttt{LogReg} (74.0\%) reflects the sparsity of an unweighted 2-condition conjunction (\cref{sec:discussion}). In addition, \cref{tab:fairmast_baselines} still contains channel, sampling, and seed asymmetries (8ch raw 5-seed baselines vs.\ 12ch raw 1-seed and 12ch 1:1 1-seed \method{} runs); a fully matched 8-channel, raw-sampling, 5-seed evaluation plus a binarised-L0+L1 CBM control remains for future work.
\end{itemize}

\begin{table*}[t]
\centering
\caption{\textbf{Public \textsc{FAIR-MAST} cross-campaign diagnostic (520 held-out windows) under incomplete L1 supervision} (\texttt{low\_q} withheld from L1 while present in L0). All fusion and neural CBM baselines are re-implemented from scratch on the 1{,}030 raw training windows (early stopping on 166 validation windows, 5 seeds 42--46, 8 shared MHD channels). Model size counts all learned modules (for \method{}: 3 L1 rules + optional emerged slot + 1 L2 rule, 0 continuous weights). $^\ddagger$\texttt{CBM-Ind} predicts only $\approx 3$ alerts/seed ($F_1=0.031$). $^\S$Evaluates the 12-channel 1:1 oversampled rule on the 8 shared channels by setting the four omitted channels (\texttt{te\_drop}, \texttt{nbi\_drop}, \texttt{high\_fgw}, \texttt{p6\_high}) to zero (251 predicted alerts; intervention not separately logged). $^*$Clearance here uses 16 singleton rampdown regions, as in the archived script replay. One full-window rampdown region clears 0/288. Separately setting $s$ to one clears 288/288 (\cref{tab:fairmast_ablation}).}
\label{tab:fairmast_baselines}
\scriptsize
\setlength{\tabcolsep}{3pt}
\begin{tabular}{llccccc}
\toprule
family & model (source) & size (all modules) & input / L1 & OOD Acc (\%) & OOD F1 & $\mathrm{Clear}(\texttt{ramp})$ (\%) \\
\midrule
\multirow{2}{*}{Trivial}
  & Always-safe (majority) & 0 params & --- & 61.9 & 0.000 & --- \\
  & Always-alarm (constant) & 0 params & --- & 38.1 & 0.552 & --- \\
\midrule
\multirow{3}{*}{Interp.\ (bin.\ L0)}
  & \texttt{CART} ($d{=}3$, \texttt{share@0.5}) & tree ($d{=}3$) & 12ch bin.\ L0 & 71.5 & 0.572 & --- \\
  & \texttt{CART} ($d{=}5$, \texttt{share@0.5}) & tree ($d{=}5$) & 12ch bin.\ L0 & 70.8 & 0.606 & --- \\
  & \texttt{LogReg} ($L_2$, \texttt{share@0.5}) & linear (13 wt) & 12ch bin.\ L0 & 74.0 & 0.597 & --- \\
\midrule
\multirow{5}{*}{Fusion (re-impl.)}
  & \texttt{DPRF}~\citep{rea2019dprf} & 500 trees & 8ch cont. & $80.7\pm 0.4$ & $0.711\pm 0.008$ & --- \\
  & \texttt{FRNN}~\citep{kates2019frnn} & 241K params & 8ch cont. & $80.2\pm 0.9$ & $0.749\pm 0.011$ & --- \\
  & \texttt{HDL}~\citep{zhu2021hdl} & 274K params & 8ch cont. & $80.7\pm 0.9$ & $0.755\pm 0.008$ & --- \\
  & \texttt{CCNN}~\citep{knigge2023ccnn} & 15.7K params & 8ch cont. & $80.3\pm 0.6$ & $0.729\pm 0.010$ & --- \\
  & \texttt{Disruption-GPT}~\citep{spangher2025disruptionbench} & 152K params & 8ch cont. & $84.8\pm 0.8$ & $0.802\pm 0.010$ & --- \\
\midrule
\multirow{7}{*}{CBM / Neuro-Symb.}
  & \texttt{Std-CBM (3-L1\,$\to$\,LogReg)} & linear & 12ch / 3 L1 & 61.0 & 0.114 & --- \\
  & \texttt{Std-CBM (3-L1\,$\to$\,GBT)} & GBT & 12ch / 3 L1 & 66.7 & 0.425 & --- \\
  & \texttt{CBM-Ind}~\citep{koh2020cbm} (0 leak) & 12.7K params & 8ch / 3 L1 & $62.4\pm 0.3$ & $0.031\pm 0.020$ & $100.0\pm 0.0^\ddagger$ \\
  & \texttt{CBM-Joint}~\citep{koh2020cbm} & 12.7K params & 8ch / 3 L1 & $82.5\pm 0.7$ & $0.776\pm 0.007$ & $80.0\pm 40.0$ \\
  & \texttt{CEM}~\citep{zarlenga2022cem} & 22.0K params & 8ch / 3 L1 & $83.8\pm 0.2$ & $0.786\pm 0.013$ & $2.7\pm 2.1$ \\
  & \texttt{Hybrid-CBM}~\citep{havasi2022leakage} & 13.7K params & 8ch / 3 L1 & $84.9\pm 0.7$ & $0.802\pm 0.008$ & $1.6\pm 2.5$ \\
  & \texttt{DCR}~\citep{barbiero2023dcr} & 19.9K params & 8ch / 3 L1 & $82.0\pm 1.8$ & $0.760\pm 0.028$ & $99.9\pm 0.2$ \\
\midrule
\multirow{3}{*}{\textbf{\method{}} (symbolic)}
  & \method{} (1:1, eval on 8ch)$^\S$ & 5 rules (0 wt) & 8ch eval (0-pad) & 63.7 & 0.579 & --- \\
  & \method{} (1:1 oversamp.) & 5 rules (0 wt) & 12ch / 3 L1+slot & 66.5 & 0.642 & 100.0 (288/288)$^*$ \\
  & \method{} (raw, auto) & 4 rules (0 wt) & 12ch / 3 L1 (no slot) & 69.4 & 0.589 & \textbf{100.0} (189/189) \\
\bottomrule
\end{tabular}
\end{table*}

\FloatBarrier
\subsection{Computational checks and availability}
Regression checks compare batched CUDA operations, candidate-column compression and multi-worker anchor execution with reference computations. Coverage is limited to the checked configurations and inputs.
Code, configurations, and reproduction scripts will be made publicly available upon publication.

\end{document}